\documentclass{article}
\PassOptionsToPackage{table,dvipsnames}{xcolor}
\usepackage{iclr2027_conference,times}

\usepackage{iftex}
\ifPDFTeX
  \usepackage[utf8]{inputenc}
\fi
\usepackage[T1]{fontenc}
\usepackage{hyperref}
\hypersetup{hidelinks}
\usepackage{url}
\usepackage{booktabs}
\usepackage{amsfonts}
\usepackage{nicefrac}
\usepackage{microtype}
\usepackage{xcolor}
\usepackage{graphicx}
\usepackage{subcaption}
\usepackage{caption}
\usepackage{wrapfig}
\usepackage{adjustbox}
\usepackage{multirow}
\usepackage{makecell}
\usepackage{colortbl}
\usepackage{pifont}
\usepackage{enumitem}
\usepackage{mathtools}
\usepackage{amsmath}
\usepackage{amssymb}
\usepackage{amsthm}
\usepackage{algorithm}
\usepackage{algorithmic}
\usepackage{breqn}
\usepackage[capitalize,noabbrev]{cleveref}

\definecolor{bblue}{RGB}{0,30,95}
\definecolor{rred}{RGB}{190,0,0}
\definecolor{mygray}{gray}{0.1}
\definecolor{ggray}{RGB}{127,127,127}
\definecolor{rowgray}{RGB}{245,245,245}
\definecolor{oursbg}{RGB}{232, 240, 254}

\newcommand{\conf}[1]{{\color{gray}{\tiny{[{#1}]\!}}}}

\newcommand{\cmark}{\checkmark}
\newcommand{\xmark}{\(\times\)}

\DeclareMathOperator{\softmax}{softmax}
\DeclareMathOperator{\logsoftmax}{logsoftmax}
\DeclareMathOperator*{\argmin}{argmin}

\newcommand{\detach}[1]{\operatorname{detach}\left(#1\right)}

\providecommand{\hyp}{-}

\theoremstyle{plain}

\theoremstyle{remark}

\theoremstyle{definition}

\title{Adaptive Distillation via Online Drift\\
Projection for Exemplar-Free\\
Class-Incremental Learning}

\newcommand*{\ODPCodeLink}{\url{https://github.com/HXuSz11/ODP_ICLR2027}}
\hypersetup{pdftitle={Adaptive Distillation via Online Drift Projection for Exemplar-Free Class-Incremental Learning}}
\hypersetup{pdfauthor={Hongye Xu and Bartosz Krawczyk}}
\author{Hongye Xu \& Bartosz Krawczyk\\
Chester F. Carlson Center for Imaging Science\\
Rochester Institute of Technology, Rochester, NY 14623, USA\\
\texttt{\{hx5239,bartosz.krawczyk\}@rit.edu}}
\iclrfinalcopy

\begin{document}
\maketitle

\begin{abstract}
Exemplar-free class-incremental learning requires a model to recognize old classes without storing their images. As the encoder evolves, cached class prototypes become stale at different rates. How can we identify the classes that need more protection during training?
We propose Online Drift Projection (ODP), which estimates class-wise drift by projecting stored prototypes into the evolving feature space. We learn the projection on current-task images using bidirectional alignment and cycle consistency. The displacement of each projected prototype determines how strongly we weight its class in knowledge distillation.
On CIFAR-100, TinyImageNet, and ImageNet-100, ODP improves over AdaGauss and DPCR. Results on pretrained CUB-200 are mixed. In matched single-seed comparisons on CIFAR-100, TinyImageNet, and pretrained CUB-200, drift weighting improves final accuracy by 0.87--1.03 percentage points over uniform distillation. Diagnostic analyses show that the estimated displacements track oracle displacements and that classes with larger oracle displacements tend to suffer more forgetting.
\mbox{\textit{Code:} \ODPCodeLink.}
\end{abstract}

\section{Introduction}
\label{intro}

Modern recognition systems are often deployed under strict privacy or memory budgets, yet they must keep expanding their label space over time.
\emph{Exemplar-free class-incremental learning} (EFCIL) captures this constraint within continual learning~\citep{masana2022class,zhu2022self,shi2024prospective}: after each task, the model must recognize all seen classes without retaining raw samples from earlier tasks.
When exemplars are allowed, replay-based strategies can be highly effective~\citep{RebuffiKSL17,lopez2017gradient,prabhu2020gdumb,buzzega2020dark}, but retaining past inputs is incompatible with exemplar-free operation.
Consequently, many EFCIL methods store compact class statistics for prototype-based inference or pseudo-feature replay~\citep{zhu2021pass,petit2023fetril,toldo2022fecam,rypesc2024task}.

\begin{figure}[t]
  \centering
  \includegraphics[width=\linewidth]{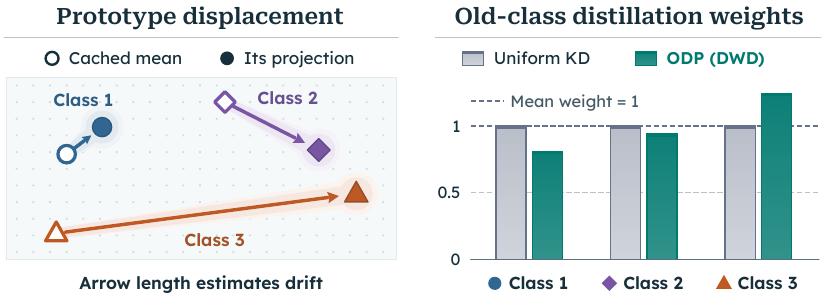}
  \caption[Old classes can drift by different amounts.]{\textbf{Old classes can drift by different amounts.}
  In this schematic, arrows connect cached means $\mu_c$ to their projections $A(\mu_c)$. Uniform KD weights all old classes equally. ODP estimates drift from these displacements without old images and assigns larger weights to classes that move farther under the projection.}
  \label{fig:motivation}
\end{figure}

The central difficulty of prototype-based EFCIL is \emph{representation drift}.
Because the encoder is updated using only current-task labels, the embedding geometry can shift between tasks, making cached old-class means and covariances stale and contributing to recency bias~\citep{0004TLHWCJ020,rypesc2024task}.
LDC, AdaGauss, and DPCR learn cross-space mappings to update stored statistics~\citep{GomezVillaGWBTW24,rypesc2024task,He_ICML2025_DPCR}; BiCyc jointly learns bidirectional alignment with cycle consistency~\citep{xu2026bicyc}, while GATF incorporates geometric transport constraints into representation learning~\citep{xu2026gatf}.
As Fig.~\ref{fig:motivation} illustrates, a single distillation coefficient need not suit all old classes.
Our diagnostics show heterogeneous old-class drift, with larger oracle drift associated with greater forgetting.
This motivates adapting preservation strength to estimated class-wise drift when balancing stability and plasticity~\citep{hadsell2020embracing,kim2023stap}.

We propose \textbf{Online Drift Projection (ODP)}, which builds on BiCyc's alignment and cycle-consistency objectives to obtain a class-wise preservation signal. For each stored old-class prototype, its projected displacement estimates drift without accessing past images. We convert these estimates into continuous distillation weights, linking prototype transport to the allocation of preservation during backbone training. The contribution is this drift-conditioned distillation rule and its validation; the underlying bidirectional alignment objectives are inherited.

\noindent\textbf{Contributions.}
\textbf{First,} we use projection-induced prototype displacement to allocate old-class distillation without retaining exemplars.
\textbf{Second,} we evaluate the drift signal against oracle measurements and test class-wise allocation through uniform and randomly permuted weight controls.
\textbf{Third,} we report benchmark results, matched single-seed accuracy gains over uniform distillation, and protocol-dependent limitations on pretrained CUB-200 and warm-start streams.

\section{Related Work}
\label{sec:related}

\noindent\textbf{Prototype-based exemplar-free class-incremental learning.}
EFCIL cannot store past inputs, so a common design is to cache compact class statistics, such as means and covariances, and perform nearest-prototype or Gaussian Bayes inference at test time.
FeTrIL~\citep{petit2023fetril} translates current-class features around stored centroids to generate pseudo-features for a linear classifier while keeping the backbone frozen.
FeCAM~\citep{toldo2022fecam} uses covariance-aware scoring; EFC~\citep{Magistri2024EFC} and AdaGauss~\citep{rypesc2024task} maintain Gaussian prototypes; DPCR~\citep{He_ICML2025_DPCR} uses calibrated class statistics to reconstruct a classifier.
However, when the encoder changes across tasks, even well-estimated statistics become stale.
ODP uses displacement under a learned projection to adapt old-class preservation during training.

\noindent\textbf{Prototype transport and drift compensation.}
Instead of freezing the representation, drift-compensation methods keep the backbone plastic and explicitly correct old-class statistics after representation updates.
SDC~\citep{0004TLHWCJ020} estimates old-prototype drift from current-task feature displacements, whereas ADC~\citep{GoswamiSLKT024} uses adversarially perturbed current inputs as pseudo-exemplars for old classes.
LDC~\citep{GomezVillaGWBTW24} and AdaGauss~\citep{rypesc2024task} learn mappings between old and new feature spaces to adapt stored statistics.
EFC~\citep{Magistri2024EFC} instead regularizes drift in important feature directions and updates Gaussian prototypes using an empirical feature metric.
DPCR~\citep{He_ICML2025_DPCR} estimates semantic shift through a dual-projection operator and reconstructs a calibrated classifier using stored statistics.
BiCyc~\citep{xu2026bicyc} jointly learns old-to-new and new-to-old maps with cycle consistency. ODP shares these alignment objectives and uses the resulting prototype displacement for class-wise distillation. GATF~\citep{xu2026gatf} instead introduces an analytic geometric anchor and a topology-aware objective to improve transport geometry. Our focus is the preservation signal supplied by projected displacement, rather than a new bidirectional alignment loss.

\noindent\textbf{Adaptive distillation under heterogeneous drift.}
Knowledge distillation~\citep{hinton2015distilling} is widely used to preserve old knowledge without past inputs~\citep{LiH16,Dhar2019LwM}.
Adaptive feature consolidation~\citep{kang2022class} also weights representation preservation by estimated importance, in an exemplar-based setting.
Concept-drift adaptation has been studied in data streams~\citep{GamaZBPB14,DitzlerRAP15}, although changing data distributions differ from the encoder-induced representation drift considered here.
ODP obtains a class-wise drift estimate from projected prototype displacement and uses it to reweight distillation, assigning larger loss coefficients to classes with larger estimated drift.

\noindent\textbf{Pretrained adapter tuning.}
SSIAT~\citep{tan2024ssiat} estimates semantic shifts of stored prototypes while incrementally updating a shared adapter.
RSIAT~\citep{zhao2026rsait} combines representation steering with a residual projector for cross-task alignment.
These methods motivate extending drift-conditioned preservation to changing adapter representations; our pretrained ResNet-18 experiments do not evaluate this setting (Appendix~\ref{sec:vit_scope}).

\section{Problem Setup and Background}

\subsection{Problem Definition}
\label{sec:problem_def}
We study \textbf{class-incremental} continual learning with a sequence of tasks
$t\in\{1,\dots,T\}$.
Each task introduces a disjoint label set $\mathcal{C}_t$, and after finishing task $t$, the model must classify examples from any class in
$\mathcal{C}_{1:t}:=\bigcup_{i=1}^{t}\mathcal{C}_i$
\emph{without} being given a task identifier at test time.
Let $f_t:\mathcal{X}\!\to\!\mathbb{R}^d$ denote the encoder, including the projection into the prototype space, after training task $t$.
In the \textbf{exemplar-free} setting, training task $t$ only provides the current dataset
$\mathcal{D}_t=\{(x_i,y_i)\mid y_i\in\mathcal{C}_t\}$, and no raw data from
$\{\mathcal{D}_1,\dots,\mathcal{D}_{t-1}\}$ can be stored or replayed.

\subsection{Prototype-Based Exemplar-Free CIL}
\label{sec:efcil}
Prototype-based EFCIL compresses past classes into simple statistics.
For a class $c$ introduced at task $t(c)$, we initially store its empirical mean and covariance in that task's feature space:
\begin{equation}
\label{eq:proto_def_new}
\boldsymbol{\mu}_c^{\,t(c)}
= \frac{1}{|\mathcal{D}_c|}\sum_{x\in\mathcal{D}_c} f_{t(c)}(x),
\end{equation}
where $\mathcal{D}_c$ contains the training samples of class $c$.
At later tasks, the maintained statistics $(\boldsymbol\mu_c^t,\Sigma_c^t)$ are transported estimates, not means and covariances recomputed from unavailable old images.

\noindent\textbf{Representation drift.}
After learning task $t$, the encoder changes from $f_{t-1}$ to $f_t$, but old images are unavailable.
Define the oracle mean and adjacent-encoder drift by
\begin{equation}
\boldsymbol{\mu}_{c,\mathrm{ora}}^{\,t}
=\frac{1}{|\mathcal{D}_c|}\sum_{x\in\mathcal{D}_c} f_t(x),\quad
\delta_c^{\mathrm{true}}(t):=\big\|\boldsymbol{\mu}_{c,\mathrm{ora}}^{\,t}-\boldsymbol{\mu}_{c,\mathrm{ora}}^{\,t-1}\big\|_2 .
\end{equation}
These oracle means are unavailable during subsequent-task training.
Large drift can degrade decisions made with stale prototypes, motivating mechanisms that constrain or compensate for it without accessing old inputs.

\section{Methodology}
\label{Method}

\begin{figure*}[t]
  \centering
  \includegraphics[width=0.98\textwidth]{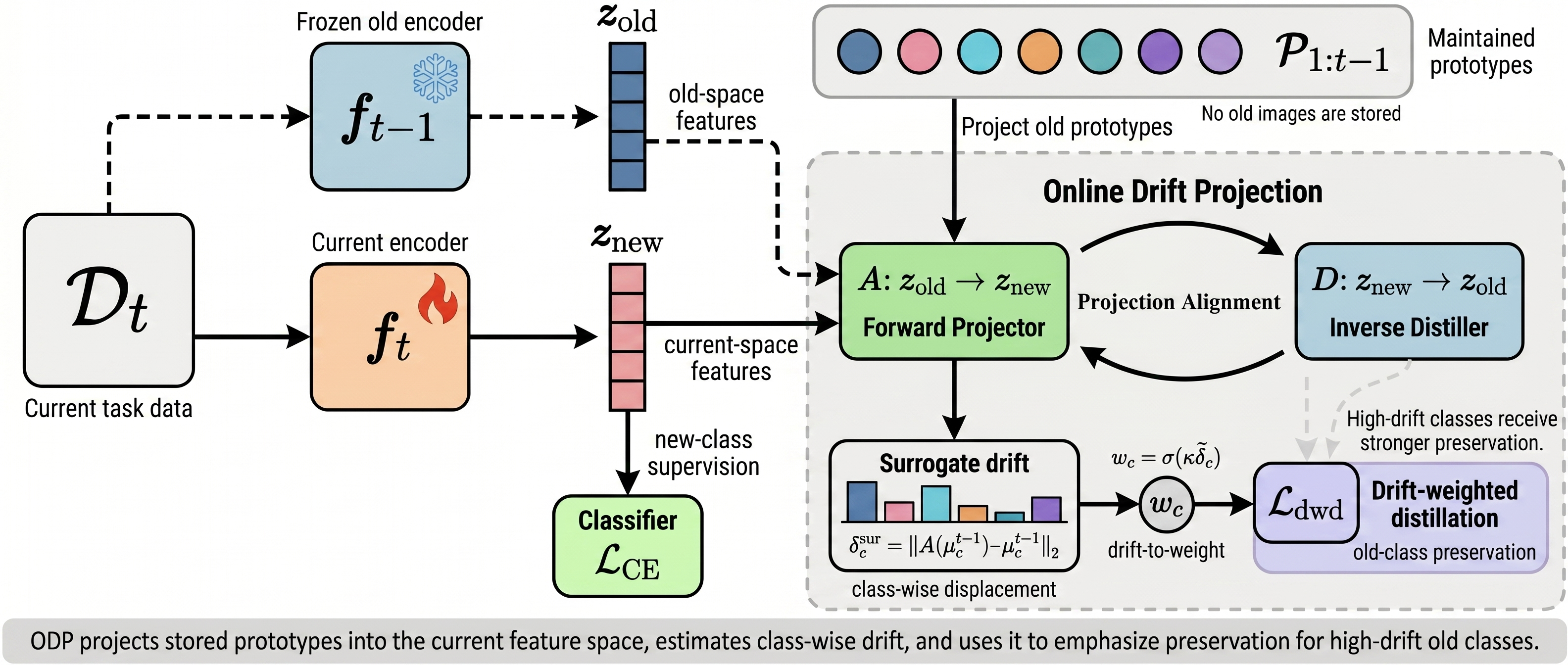}
  \caption[Overview of Online Drift Projection (ODP).]{\textbf{Overview of Online Drift Projection (ODP).}
The current encoder $f_t$ trains on $\mathcal{D}_t$ while frozen $f_{t-1}$ provides old-space features.
Lightweight maps $A:z_{\mathrm{old}}\!\to\!z_{\mathrm{new}}$ and $D:z_{\mathrm{new}}\!\to\!z_{\mathrm{old}}$ are co-trained to align the spaces.
Stored old-class prototypes $\mathcal{P}_{1:t-1}$ require no raw old images; their displacement under $A$ supplies class-wise surrogate drift estimates.
Drift-weighted distillation assigns larger loss coefficients to classes with larger estimated drift.
Arrows are schematic and do not specify gradient routing; the depicted sigmoid scores are subsequently normalized to unit mean.}
  \label{fig:main_pipline}
\end{figure*}

\subsection{Setup}
Let $f_{t-1}$ be the frozen encoder from task $t{-}1$ and $f_t$ the encoder trained on task $t$.
For an input $x$, define
\begin{equation}
z_{\text{old}} := f_{t-1}(x)\in\mathbb{R}^d,\qquad
z_{\text{new}} := f_t(x)\in\mathbb{R}^d .
\end{equation}
We evaluate the \emph{new} feature space with a prototype-based classifier:
statistics for new classes are estimated from $\mathcal{D}_t$, while old-class prototypes cached at step $t{-}1$ are mapped into the current feature space by the forward projector.
We instantiate two lightweight maps: an auxiliary inverse distiller $D:\mathbb{R}^d\!\to\!\mathbb{R}^d$ (new$\!\to$old) and a forward projector $A:\mathbb{R}^d\!\to\!\mathbb{R}^d$ (old$\!\to$new), implemented as linear layers or shallow MLPs.
We use $\operatorname{sg}(\cdot)$ for stop-gradient.

\subsection{Online Drift Projection Module}
\label{sec:odp_module}
Old-class statistics are available as maintained estimates in the previous feature space.
Our \emph{online drift projection} module jointly trains $f_t$, $A$, and $D$ on $\mathcal{D}_t$, with $D$ stabilizing cross-space alignment.
Without old raw samples, $A$ learns from paired old/new features of current-task samples and extrapolates to stored old-class prototypes.
We do not assume exact extrapolation: our mechanistic analysis compares the surrogate with oracle-referenced measurements computed only for analysis.

\subsubsection{Projection Alignment.}
Learnable prototype transport and dual projection have been developed in LDC~\citep{GomezVillaGWBTW24} and DPCR~\citep{He_ICML2025_DPCR}.
We reuse BiCyc's bidirectional alignment and cycle-consistency formulation~\citep{xu2026bicyc}; the contribution in Section~\ref{sec:dwd} is how projected displacement determines class-wise distillation.
The forward projector $A$ and inverse distiller $D$ in Fig.~\ref{fig:main_pipline} couple new$\!\to$old feature preservation with old$\!\to$new projection tracking:
\begin{equation}
\label{eq:l_proj_new}
\mathcal{L}_{\text{proj}}
=\|\,D(z_{\text{new}})-z_{\text{old}}\,\|_2^2
+\|\,A(z_{\text{old}})-\operatorname{sg}(z_{\text{new}})\,\|_2^2 .
\end{equation}
The first term updates $f_t$ and $D$ through feature-level preservation, while the second updates $A$ only, allowing the projector to follow the evolving new space without directly constraining $f_t$.
To encourage round-trip reconstruction on the observed data support, we add a projection-consistency constraint:
\begin{equation}
\label{eq:l_cons_new}
\begin{aligned}
\mathcal{L}_{\mathrm{cons}}
&= \|\,A(D(z_{\text{new}})) - \operatorname{sg}(z_{\text{new}})\,\|_2^2 \\
&\quad + \|\,D(A(z_{\text{old}})) - \operatorname{sg}(z_{\text{old}})\,\|_2^2 .
\end{aligned}
\end{equation}
The first term updates $(f_t,A,D)$ through its prediction branch, while the second updates $(A,D)$ only. Detached targets do not block gradients through $A(D(z_{\mathrm{new}}))$; see Appendix~\ref{sec:grad_routing}.

\subsubsection{Drift-Weighted Distillation (DWD)}
\label{sec:dwd}
Even with projection, drift is highly heterogeneous across old classes, while the distillation signal used during incremental training is typically class-agnostic.
We address this mismatch by extracting an exemplar-free, per-class drift estimate from the co-trained projector and using it to weight distillation.
For visual clarity, Fig.~\ref{fig:main_pipline} summarizes this term as drift-weighted old-class preservation and omits the standard teacher--student logit paths.

\paragraph{Prototype displacement as an exemplar-free drift proxy.}
Let $(\boldsymbol{\mu}_c,\Sigma_c)$ denote the cached prototype of an old class $c\in\mathcal{C}_{1:t-1}$ at the end of task $t{-}1$ in the old feature space.
We project its mean by $\widehat{\boldsymbol{\mu}}_c := A(\boldsymbol{\mu}_c)$ and define the displacement magnitude
\begin{equation}
\label{eq:drift_new}
\delta_c := \big\| \widehat{\boldsymbol{\mu}}_c - \boldsymbol{\mu}_c \big\|_2 .
\end{equation}
Because $A$ is trained on current-task paired features rather than old raw samples, $\delta_c$ should be understood as a surrogate drift signal induced by the learned old-to-new projection, rather than as directly observed old-class drift.
For nonlinear $A$, $A(\boldsymbol\mu_c)$ need not equal the mean of projected Gaussian samples used for task-end transport; here it serves only as a drift proxy.

\paragraph{From drift to weights.}
We normalize drift magnitudes within each step and map them to continuous weights:
\begin{equation}
\label{eq:weights_new}
\tilde{\delta}_c = \delta_c / (\max_j \delta_j+\epsilon),\qquad
w_c = \sigma(\kappa\,\operatorname{sg}(\tilde{\delta}_c)),
\end{equation}
where $\sigma(\cdot)$ is the sigmoid, $\kappa\geq0$ controls sharpness, and $\epsilon>0$ avoids division by zero.
In practice, the sigmoid output in Eq.~\eqref{eq:weights_new} is treated as an unnormalized preservation score; before applying the distillation loss, we rescale it to have unit mean over old classes:
\begin{equation}
\label{eq:weight_norm_new}
w_c \leftarrow
\frac{|\mathcal{C}_{1:t-1}|\,w_c}
{\sum_{j\in\mathcal{C}_{1:t-1}} w_j}.
\end{equation}
The positive sigmoid scores make this denominator nonzero. Normalization fixes the sum of class coefficients, but not the loss magnitude or gradient norm.
We stop gradients through $w_c$ so that $A$ is optimized for projection, not for manipulating the weights.
The following bound states when this surrogate can preserve the ordering of cache-relative displacement.
Ranking quality and endpoint reconstruction are evaluated separately in Fig.~\ref{fig:drift_signal_validity} and Appendix~\ref{sec:endpoint_error}.

\noindent \textbf{Theorem 1: Cache-relative surrogate error.}
Fix a task $t$ and an old class $c\in \mathcal C_{1:t-1}$.
Let $\mu_c^{t-1}$ be the cached mean after task $t\!-\!1$ and let $\mu_{c,\mathrm{ora}}^{t}$ be the oracle mean under $f_t$.
Define the cache-relative oracle displacement $\delta_c^{\mathrm{ora}}(t):=\|\mu_{c,\mathrm{ora}}^{t}-\mu_c^{t-1}\|_2$
and the surrogate drift $\delta_c^{\mathrm{sur}}(t):=\|A(\mu_c^{t-1})-\mu_c^{t-1}\|_2$.
Assume the projector maps the old mean to the current mean with bounded projection error:
\begin{equation}
\varepsilon_c(t)\;:=\;\|A(\mu_c^{t-1})-\mu_{c,\mathrm{ora}}^{t}\|_2 \le \varepsilon(t)\quad \forall c.
\end{equation}
Then, for every class $c$,
\begin{equation}
\big|\delta_c^{\mathrm{sur}}(t)-\delta_c^{\mathrm{ora}}(t)\big|\;\le\;\varepsilon_c(t)\;\le\;\varepsilon(t).
\end{equation}
Moreover, if two classes $i,j$ satisfy $|\delta_i^{\mathrm{ora}}(t)-\delta_j^{\mathrm{ora}}(t)|>2\varepsilon(t)$,
then the surrogate preserves their ordering:
$\delta_i^{\mathrm{ora}}(t)>\delta_j^{\mathrm{ora}}(t)\Rightarrow
\delta_i^{\mathrm{sur}}(t)>\delta_j^{\mathrm{sur}}(t)$.
[Proof in Appendix~\ref{sec:proof_theorem1}.]
This is a conditional bound, not a guarantee that projection error is small.
For true adjacent-encoder drift, the bound also includes cache error
$b_c(t-1):=\|\mu_c^{t-1}-\mu_{c,\mathrm{ora}}^{t-1}\|_2$:
$|\delta_c^{\mathrm{sur}}(t)-\delta_c^{\mathrm{true}}(t)|\leq\varepsilon_c(t)+b_c(t-1)$.

\paragraph{Drift-weighted distillation on old classes.}
Let $s^T(x)$ and $s^S(x)$ be the frozen teacher and current student logits, respectively, both restricted to old classes.
With temperature $\tau>0$, define
\begin{subequations}\label{eq:softmax_defs}
\begin{align}
p^T(x) &:= \softmax\!\big(s^T(x)/\tau\big),\\
\log q^S(x) &:= \logsoftmax\!\big(s^S(x)/\tau\big).
\end{align}
\end{subequations}
DWD applies class-wise weighting over old classes:
\begin{equation}
\label{eq:dkd_new}
\mathcal{L}_{\text{dwd}}
=-\mathbb{E}_{x\sim\mathcal{D}_t}\Big[\sum_{c\in\mathcal{C}_{1:t-1}} w_c\, p^T_c(x)\,\log q^S_c(x)\Big].
\end{equation}
Larger estimated drift gives a no smaller coefficient to the corresponding teacher-weighted log-probability term.
This weighted cross-entropy tilts the teacher distribution: for fixed $x$, its optimum is $q_c^S=w_cp_c^T/\sum_jw_jp_j^T$, generally not $p_c^T$.
Thus DWD is a heuristic reweighting, not independent contraction of every class toward its original teacher output.

Theorem~2 in Appendix~\ref{sec:proof_theorem2} considers an independent quadratic minimax model with a fixed total weight.
If mismatch magnitude is nondecreasing in drift, so are the optimal weights.
This motivates their ordering, without deriving Eq.~\eqref{eq:dkd_new}, establishing sigmoid optimality, or guaranteeing reduced forgetting.
\paragraph{Overall objective.}
The full training objective combines new-class supervision, online projection, and drift-aware preservation:
\begin{equation}
\label{eq:total_new}
\mathcal{L}_{\text{total}}
=\mathcal{L}_{\text{CE}}
+\lambda_{\text{proj}}\mathcal{L}_{\text{proj}}
+\lambda_{\text{cons}}\mathcal{L}_{\text{cons}}
+\lambda_{\text{dwd}}\,\mathcal{L}_{\text{dwd}}.
\end{equation}
At the initial task there are no old classes or teacher, so only $\mathcal L_{\mathrm{CE}}$ is used. Appendix~\ref{sec:dwd_sens} specifies the DWD coefficient ramp-up used in the reported configuration.

\subsection{Prototype Transport and Task-Agnostic Inference}
\label{sec:transport}
The forward map $A$ serves two purposes. During training, evaluating $A(\mu_c^{t-1})$ once per old class gives a drift estimate. At the end of task $t$, we freeze $A$ and use it to update both moments of each old class. For a nonlinear map, projecting the mean alone can give a different result from averaging projected features.

For each old class $c$, we draw $M$ features $u_m\sim\mathcal{N}(\mu_c^{t-1},\Sigma_c^{t-1})$ and project them as $v_m=A(u_m)$. We store their sample mean $\mu_c^t$ and covariance $\Sigma_c^t$ and discard the samples. This step requires no further gradient updates. For new classes we estimate both moments directly from current training images. Algorithm~\ref{alg:odp} gives the full update.

At test time, we compare $f_t(x)$ with all seen classes in the same feature space. Let $r_c(x)$ be the difference between the $\ell_2$-normalized feature and class mean, and let $Q_c^t$ denote the regularized covariance used for scoring. We predict
\begin{equation}
\label{eq:maha_score}
\hat y(x)=\argmin_{c\in\mathcal{C}_{1:t}} r_c(x)^\top (Q_c^t)^{-1} r_c(x).
\end{equation}
The classifier requires no task identifier. Appendix~\ref{sec:bayes_classifier} details the covariance regularization.

\begin{table}[t]
\caption[CIFAR-100 and TinyImageNet results.]{\textbf{CIFAR-100 \& TinyImageNet (from scratch).}
Average incremental ($A_{\text{inc}}$) and final all-seen-class ($A_{\text{last}}$) accuracy (\%, mean$\pm$std over five runs).
Best in \textbf{bold}.}
\label{tab:main_results}
\centering
\setlength{\tabcolsep}{4pt}
\renewcommand{\arraystretch}{1.15}
\resizebox{\linewidth}{!}{%
\begin{tabular}{lcccccccc}
\toprule
\multirow{2}{*}{\textbf{Method}} &
\multicolumn{4}{c}{\textbf{CIFAR-100}} &
\multicolumn{4}{c}{\textbf{TinyImageNet}} \\
\cmidrule(lr){2-5}\cmidrule(lr){6-9}
& \multicolumn{2}{c}{$T{=}10$} & \multicolumn{2}{c}{$T{=}20$} &
  \multicolumn{2}{c}{$T{=}10$} & \multicolumn{2}{c}{$T{=}20$} \\
\cmidrule(lr){2-3}\cmidrule(lr){4-5}\cmidrule(lr){6-7}\cmidrule(lr){8-9}
& $A_{\text{last}}$ & $A_{\text{inc}}$ &
  $A_{\text{last}}$ & $A_{\text{inc}}$ &
  $A_{\text{last}}$ & $A_{\text{inc}}$ &
  $A_{\text{last}}$ & $A_{\text{inc}}$ \\
\midrule
EWC &
  30.9$\pm$1.9 & 50.4$\pm$1.7 &
  17.0$\pm$1.6 & 34.2$\pm$2.1 &
  18.5$\pm$1.8 & 34.3$\pm$2.3 &
  11.3$\pm$1.9 & 26.8$\pm$2.5 \\
LwF\conf{ECCV16} &
  31.9$\pm$1.1 & 51.8$\pm$1.5 &
  17.6$\pm$1.2 & 39.2$\pm$1.7 &
  27.1$\pm$1.5 & 39.6$\pm$2.0 &
  15.2$\pm$1.6 & 31.5$\pm$2.1 \\
SDC\conf{CVPR20} &
  40.6$\pm$0.9 & 56.2$\pm$1.3 &
  32.3$\pm$1.0 & 46.6$\pm$1.4 &
  29.5$\pm$1.1 & 43.8$\pm$1.5 &
  26.3$\pm$1.2 & 40.6$\pm$1.7 \\
PASS\conf{CVPR21} &
  30.8$\pm$1.2 & 48.3$\pm$1.1 &
  17.6$\pm$0.8 & 31.1$\pm$1.3 &
  24.5$\pm$0.6 & 39.5$\pm$1.0 &
  18.5$\pm$1.4 & 30.4$\pm$1.9 \\
FeTrIL\conf{WACV23} &
  34.9$\pm$0.5 & 51.2$\pm$1.1 &
  23.3$\pm$1.4 & 37.9$\pm$1.2 &
  31.0$\pm$0.9 & 45.3$\pm$1.8 &
  25.9$\pm$1.2 & 39.9$\pm$1.2 \\
FeCAM\conf{NeurIPS23} &
  32.4$\pm$0.5 & 48.7$\pm$0.9 &
  21.1$\pm$1.0 & 34.5$\pm$1.3 &
  30.9$\pm$0.9 & 44.9$\pm$1.4 &
  24.9$\pm$0.8 & 37.9$\pm$1.4 \\
EFC\conf{ICLR24} &
  43.5$\pm$0.8 & 58.1$\pm$1.2 &
  32.4$\pm$0.9 & 47.0$\pm$1.3 &
  34.5$\pm$1.1 & 47.9$\pm$1.5 &
  28.4$\pm$1.2 & 42.1$\pm$1.6 \\
ADC\conf{CVPR24} &
  46.5$\pm$1.2 & 61.4$\pm$1.6 &
  35.1$\pm$1.4 & 51.7$\pm$1.8 &
  32.3$\pm$1.5 & 43.0$\pm$1.9 &
  18.1$\pm$1.6 & 36.0$\pm$2.1 \\
LDC\conf{ECCV24} &
  45.4$\pm$1.6 & 59.5$\pm$1.9 &
  35.5$\pm$1.9 & 51.9$\pm$2.3 &
  34.2$\pm$1.1 & 46.8$\pm$1.6 &
  24.9$\pm$2.2 & 38.2$\pm$2.7 \\
AdaGauss\conf{NeurIPS24} &
  46.8$\pm$1.2 & 60.9$\pm$1.0 &
  37.9$\pm$1.0 & 54.4$\pm$0.8 &
  32.9$\pm$0.9 & 45.8$\pm$1.3 &
  27.5$\pm$1.2 & 39.5$\pm$1.1 \\
DPCR\conf{ICML25} &
  50.2$\pm$0.7 & 62.8$\pm$1.1 &
  39.8$\pm$1.2 & 54.8$\pm$0.9 &
  34.3$\pm$1.8 & 46.9$\pm$0.9 &
  25.6$\pm$0.7 & 39.3$\pm$0.6 \\
\textbf{ODP} &
  \textbf{51.7$\pm$0.7} & \textbf{64.4$\pm$0.6} &
  \textbf{42.3$\pm$1.1} & \textbf{56.8$\pm$1.3} &
  \textbf{38.0$\pm$0.9} & \textbf{50.8$\pm$1.1} &
  \textbf{32.5$\pm$0.8} & \textbf{45.0$\pm$1.2} \\
\bottomrule
\end{tabular}%
}
\end{table}

\begin{table}[t]
\caption[ImageNet-100 and CUB-200 results.]{\textbf{ImageNet-100 (from scratch) \& CUB-200 (pretrained).}
Average incremental ($A_{\text{inc}}$) and final all-seen-class ($A_{\text{last}}$) accuracy (\%, mean$\pm$std). Best in \textbf{bold}.
\textsuperscript{\dag}: results as reported by~\citep{GomezVillaGWBTW24}.
DPCR results on CUB-200 are omitted due to numerical instability in the released implementation under the pretrained protocol.}
\label{tab:main_results2}
\centering
\setlength{\tabcolsep}{4pt}
\renewcommand{\arraystretch}{1.15}
\resizebox{\linewidth}{!}{%
\begin{tabular}{lcccccccc}
\toprule
\multirow{2}{*}{\textbf{Method}} &
\multicolumn{4}{c}{\textbf{ImageNet-100}} &
\multicolumn{4}{c}{\textbf{CUB-200}} \\
\cmidrule(lr){2-5}\cmidrule(lr){6-9}
& \multicolumn{2}{c}{$T{=}10$} & \multicolumn{2}{c}{$T{=}20$} &
  \multicolumn{2}{c}{$T{=}10$} & \multicolumn{2}{c}{$T{=}20$} \\
\cmidrule(lr){2-3}\cmidrule(lr){4-5}\cmidrule(lr){6-7}\cmidrule(lr){8-9}
& $A_{\text{last}}$ & $A_{\text{inc}}$ &
  $A_{\text{last}}$ & $A_{\text{inc}}$ &
  $A_{\text{last}}$ & $A_{\text{inc}}$ &
  $A_{\text{last}}$ & $A_{\text{inc}}$ \\
\midrule
EWC &
  25.1$\pm$2.8 & 40.6$\pm$3.3 &
  13.7$\pm$2.1 & 29.2$\pm$2.5 &
  15.8$\pm$0.7 & 32.6$\pm$0.5 &
  12.3$\pm$0.8 & 27.2$\pm$0.6 \\
LwF\conf{ECCV16} &
  33.4$\pm$2.2 & 51.5$\pm$1.6 &
  18.6$\pm$1.6 & 41.3$\pm$1.9 &
  30.4$\pm$1.1 & 46.1$\pm$1.0 &
  19.4$\pm$1.6 & 34.7$\pm$1.8 \\
SDC\conf{CVPR20} &
  35.4$\pm$1.9 & 50.1$\pm$1.6 &
  19.4$\pm$1.0 & 36.5$\pm$1.4 &
  50.3$\pm$1.3 & 60.5$\pm$1.2 &
  27.9$\pm$1.4 & 40.1$\pm$1.6 \\
PASS\conf{CVPR21} &
  26.4$\pm$1.3 & 45.7$\pm$0.2 &
  14.4$\pm$1.2 & 31.7$\pm$0.4 &
  27.0$\pm$0.9 & 42.3$\pm$0.9 &
  18.1$\pm$1.2 & 36.9$\pm$1.1 \\
FeTrIL\conf{WACV23} &
  36.2$\pm$1.2 & 52.6$\pm$0.6 &
  26.6$\pm$1.5 & 42.4$\pm$2.1 &
  36.9$\pm$0.7 & 48.2$\pm$0.6 &
  34.6$\pm$1.0 & 45.3$\pm$0.9 \\
FeCAM\conf{NeurIPS23} &
  38.7$\pm$1.0 & 54.8$\pm$0.5 &
  29.0$\pm$1.3 & 44.6$\pm$2.0 &
  40.2$\pm$0.8 & 54.9$\pm$1.0 &
  36.2$\pm$1.1 & 48.9$\pm$1.3 \\
EFC\conf{ICLR24} &
  50.9$\pm$1.1 & 61.3$\pm$1.2 &
  38.6$\pm$1.2 & 50.5$\pm$1.5 &
  51.0$\pm$0.6 & 63.3$\pm$0.7 &
  \textbf{46.1$\pm$1.0} & \textbf{59.3$\pm$1.3} \\
ADC\conf{CVPR24} &
  38.3$\pm$1.2 & 55.5$\pm$1.5 &
  25.1$\pm$1.3 & 43.4$\pm$1.7 &
  49.5$\pm$0.9 & 58.8$\pm$1.1 &
  35.4$\pm$1.4 & 48.3$\pm$1.4 \\
LDC\conf{ECCV24} &
  $51.4\pm1.2$\textsuperscript{\dag} &
  \textbf{$69.4\pm0.6$\textsuperscript{\dag}} &
  28.5$\pm$1.7 & 46.5$\pm$2.7 &
  47.5$\pm$0.7 & 55.7$\pm$1.3 &
  27.2$\pm$1.1 & 39.8$\pm$2.1 \\
AdaGauss\conf{NeurIPS24} &
  51.1$\pm$1.2 & 65.0$\pm$1.4 &
  42.6$\pm$1.6 & 57.4$\pm$1.9 &
  52.9$\pm$0.8 & 63.4$\pm$1.3 &
  45.0$\pm$1.3 & 57.0$\pm$1.0 \\
DPCR\conf{ICML25} &
  49.9$\pm$0.8 & 64.8$\pm$1.1 &
  37.3$\pm$1.6 & 54.7$\pm$0.7 &
  -- & -- &
  -- & -- \\
\textbf{ODP} &
  \textbf{53.5$\pm$0.7} & 67.6$\pm$0.9 &
  \textbf{44.9$\pm$0.8} & \textbf{59.4$\pm$1.1} &
  \textbf{53.4$\pm$0.9} & \textbf{63.7$\pm$1.0} &
  43.1$\pm$1.1 & 55.4$\pm$1.2 \\
\bottomrule
\end{tabular}%
}
\end{table}

\section{Experiments}

\textbf{Baselines, protocol, and metrics.}
For classic regularization, we include EWC~\citep{kirkpatrick2017ewc} and LwF~\citep{LiH16} using the \textsc{OCL} reference~\citep{MAI202228}.
We also compare against recent strong baselines spanning prototype translation, drift compensation, and covariance-aware scoring:
SDC~\citep{0004TLHWCJ020}, PASS~\citep{zhu2021pass}, FeTrIL~\citep{petit2023fetril}, FeCAM~\citep{toldo2022fecam}, EFC~\citep{Magistri2024EFC}, ADC~\citep{GoswamiSLKT024}, LDC~\citep{GomezVillaGWBTW24}, AdaGauss~\citep{rypesc2024task}, and DPCR~\citep{He_ICML2025_DPCR}.
Unless stated otherwise, we reproduce results from public implementations (FACIL~\citep{masana2022class}, PyCIL~\citep{zhou2023pycil}, or official repositories) with the authors' reported augmentations and hyper-parameters.
On CIFAR-100, TinyImageNet, and ImageNet-100 we train all methods from scratch with $T\in\{10,20\}$ equally sized tasks. This \textbf{cold-start} protocol also applies to PASS, FeCAM, and FeTrIL, which often use an enlarged first task in their original evaluations.
For CUB-200-2011 (abbreviated CUB-200), we follow the \textbf{pretrained} protocol and report results separately from the from-scratch benchmarks.
We report final accuracy over all seen classes $A_{\text{last}}$ and average incremental accuracy $A_{\text{inc}}$. Diagnostic figures use zero-based task indices; their oracle drift is the cache-relative displacement defined in Appendix~\ref{sec:drift_measure}.
We additionally compare published BiCyc and GATF results in Appendix~\ref{sec:recent_methods}, separately from the reproduced benchmarks.
DPCR results on CUB-200 are omitted because our runs of the released implementation repeatedly failed numerically under the chosen pretrained protocol; this does not establish instability under other configurations.

\noindent \textbf{Implementation and reproducibility.}
We build on AdaGauss~\citep{rypesc2024task} using ResNet-18~\citep{he2016deep}, batch size 256, and a 64-D prototype space projected from the 512-D backbone features for Mahalanobis inference.
Appendix~\ref{sec:setup} provides the reported optimization settings, loss weights, and prototype handling.
We evaluate TinyImageNet on all 200 classes; the AdaGauss script version used in our experiments selected the first 100 classes before this adjustment.

\subsection{Main Results}

Tables~\ref{tab:main_results}--\ref{tab:main_results2} report five-run means and standard deviations unless marked by \textsuperscript{\dag}; no paired significance test is reported.
ODP improves over AdaGauss and DPCR on the from-scratch benchmarks.
Gain pairs below denote $A_{\text{last}}/A_{\text{inc}}$ in percentage points.
Gains over AdaGauss are +4.9/+3.5 and +4.4/+2.4 on CIFAR-100, +5.1/+5.0 and +5.0/+5.5 on TinyImageNet, and +2.4/+2.6 and +2.3/+2.0 on ImageNet-100 at $T{=}10$ and $20$, respectively.
On ImageNet-100 at $T{=}10$, ODP leads the reproduced methods in final accuracy, while its incremental accuracy trails the published LDC\textsuperscript{\dag} value by 1.8 points. Our LDC reproduction obtains $41.7\pm1.5/58.7\pm1.7$.

\noindent\textbf{Recent methods.}
Appendix~\ref{sec:recent_methods}, Table~\ref{tab:recent_methods}, adds BiCyc~\citep{xu2026bicyc} and GATF~\citep{xu2026gatf}.
ODP exceeds BiCyc on both metrics in the six from-scratch settings, whereas BiCyc remains stronger on CUB-200.
GATF has higher final accuracy on CIFAR-100; ODP has higher final accuracy on TinyImageNet and ImageNet-100.
These complete-method comparisons use the same training recipe; Table~\ref{tab:uniform_kd} separately isolates the contribution of drift weighting within ODP.

\noindent\textbf{Pretrained CUB-200.}
Within Table~\ref{tab:main_results2}, ODP leads at $T{=}10$, but trails AdaGauss by 1.9/1.6 and EFC by 3.0/3.9 at $T{=}20$.
The matched control in Table~\ref{tab:uniform_kd} still shows a +1.03/+0.34 benefit from weighting; it does not close the full-method gap.
Appendix~\ref{sec:weight_mapping} tests alternative mappings on CIFAR-100 and TinyImageNet, without establishing a CUB-specific optimum.

\noindent\textbf{Additional protocols.}
Appendix~\ref{sec:1k_limit}, Table~\ref{tab:imagenet1k_single_seed}, reports 36.16/54.62 on full ImageNet-1K under a 10-task single-seed check with public baseline configurations.
Appendix~\ref{sec:warm_start}, Table~\ref{tab:warm_start}, evaluates a half-class initial task followed by ten increments.
DWD improves the matched Uniform pipeline by 0.9/1.1 on CIFAR-100 and 0.5/0.4 on TinyImageNet, while FeCAM and EFC remain stronger.

\subsection{Ablation Study and Mechanistic Analysis}
\label{sec:ablation}

\begin{table}[t]
  \caption[Component ablation.]{\textbf{Component ablation.}
We isolate the effects of projection alignment $\mathcal{L}_{\text{proj}}$,
projection consistency $\mathcal{L}_{\text{cons}}$, drift-weighted distillation
$\mathcal{L}_{\text{dwd}}$, and optional post-training projector refinement (PTR)
on CIFAR-100 and TinyImageNet.
PTR is included only as a diagnostic variant; the default ODP setting is without PTR.}
  \label{tab:abl_components}
  \centering
  \setlength{\tabcolsep}{2pt}
  \renewcommand{\arraystretch}{0.98}
  \begin{adjustbox}{max width=\linewidth}
  \begin{tabular}{@{}cccc|cccc|cccc@{}}
    \toprule
    \multicolumn{4}{c|}{\textbf{Components}} &
    \multicolumn{4}{c|}{\textbf{CIFAR-100}} &
    \multicolumn{4}{c}{\textbf{TinyImageNet}} \\
    \cmidrule(lr){5-8}\cmidrule(lr){9-12}
    \multicolumn{4}{c|}{} &
    \multicolumn{2}{c}{\textit{$T{=}10$}} &
    \multicolumn{2}{c|}{\textit{$T{=}20$}} &
    \multicolumn{2}{c}{\textit{$T{=}10$}} &
    \multicolumn{2}{c}{\textit{$T{=}20$}} \\
    \cmidrule(lr){1-4}
    \cmidrule(lr){5-6}\cmidrule(lr){7-8}
    \cmidrule(lr){9-10}\cmidrule(lr){11-12}
    $\mathcal{L}_{\text{proj}}$ &
    $\mathcal{L}_{\text{cons}}$ &
    $\mathcal{L}_{\text{dwd}}$ &
    PTR &
    $A_{\text{last}}$ & $A_{\text{inc}}$ &
    $A_{\text{last}}$ & $A_{\text{inc}}$ &
    $A_{\text{last}}$ & $A_{\text{inc}}$ &
    $A_{\text{last}}$ & $A_{\text{inc}}$ \\
    \midrule
    \xmark & \xmark & \xmark & \cmark &
      46.8 & 60.9 & 37.9 & 54.4 & 32.9 & 45.8 & 27.5 & 39.5 \\
    \cmark & \xmark & \xmark & \cmark &
      49.4 & 63.1 & 40.2 & 55.8 & 34.0 & 47.8 & 29.0 & 43.5 \\
    \xmark & \cmark & \xmark & \cmark &
      47.8 & 61.8 & 39.0 & 54.9 & 33.2 & 47.0 & 28.2 & 42.8 \\
    \xmark & \xmark & \cmark & \cmark &
      48.3 & 61.9 & 39.5 & 55.2 & 37.1 & 49.9 & 31.5 & \textbf{45.0} \\
    \cmark & \cmark & \xmark & \xmark &
      49.9 & 62.2 & 38.9 & 54.7 & 34.5 & 48.5 & 29.5 & 43.2 \\
    \cmark & \cmark & \xmark & \cmark &
      50.6 & 63.2 & 41.5 & 56.5 & 35.4 & 49.1 & 30.2 & 44.2 \\
    \xmark & \cmark & \cmark & \xmark &
      48.0 & 62.5 & 39.5 & 54.4 & 35.5 & 49.5 & 30.0 & 44.3 \\
    \xmark & \cmark & \cmark & \cmark &
      48.8 & 63.3 & 40.0 & 54.7 & 36.3 & 49.9 & 30.8 & 44.6 \\
    \cmark & \xmark & \cmark & \xmark &
      49.9 & 63.0 & 40.2 & 55.3 & 36.8 & 49.6 & 31.1 & 43.9 \\
    \cmark & \xmark & \cmark & \cmark &
      50.7 & 64.0 & 41.1 & 56.3 & 37.3 & 50.2 & 31.7 & 44.6 \\
    \cmark & \cmark & \cmark & \cmark &
      51.3 & 64.3 & \textbf{42.5} & \textbf{56.9} & \textbf{38.2} & \textbf{51.2} & 32.4 & 44.7 \\
    \cmark & \cmark & \cmark & \xmark &
      \textbf{51.7} & \textbf{64.4} & 42.3 & 56.8 & 38.0 & 50.8 & \textbf{32.5} & \textbf{45.0} \\
    \bottomrule
  \end{tabular}%
  \end{adjustbox}
\end{table}
\begin{table}[t]
\centering
\caption[Matched Uniform KD control.]{\textbf{Matched Uniform KD control.}
Differences are DWD minus Uniform KD in percentage points. Each paired comparison
uses one fixed seed and the same class order, with PTR disabled. These controls
are separate from the five-run benchmark means in Tables~\ref{tab:main_results}--\ref{tab:main_results2}.}
\label{tab:uniform_kd}
\setlength{\tabcolsep}{6pt}
\renewcommand{\arraystretch}{1.13}
\begin{tabular*}{\linewidth}{@{}l@{\extracolsep{\fill}}r@{\hspace{2.5em}}r@{}}
\toprule
\textbf{Setting} & $\boldsymbol{\Delta A_{\mathrm{last}}}$ & $\boldsymbol{\Delta A_{\mathrm{inc}}}$ \\
\midrule
CIFAR-100, $T=10$, from scratch & +0.87 & +0.42 \\
TinyImageNet, $T=20$, from scratch & +1.03 & +0.56 \\
CUB-200, $T=20$, pretrained & +1.03 & +0.34 \\
\bottomrule
\end{tabular*}
\end{table}

\textbf{Overview.} We examine component contributions, matched Uniform KD, and drift magnitude and dispersion, then assess surrogate ranking and its association with forgetting. Held-out old data are used only for diagnostics.

\noindent \textbf{Model Component Ablation.}
Table~\ref{tab:abl_components} varies the projection, consistency, and DWD losses and optional PTR. Adding either projection or consistency to the AdaGauss-style baseline improves performance. To assess DWD, we compare rows with both projection losses enabled and PTR disabled.
Adding $\mathcal{L}_{\text{dwd}}$ improves CIFAR-100 by \textbf{+1.8}/\textbf{+2.2} pp at $T{=}10$ and \textbf{+3.4}/\textbf{+2.1} pp at $T{=}20$, and improves TinyImageNet by \textbf{+3.5}/\textbf{+2.3} pp at $T{=}10$ and \textbf{+3.0}/\textbf{+1.8} pp at $T{=}20$.
These differences measure adding the entire DWD term. On TinyImageNet with 20 tasks, the no-DWD pipeline already obtains 29.5/43.2 versus DPCR's 25.6/39.3 (Table~\ref{tab:main_results}); the full-method gap also involves the alignment and transport pipeline.
PTR adds a separate fitting stage with modest or inconsistent gains, so the default uses the co-trained projector directly.

\begin{figure*}[t]
  \centering
  \begin{subfigure}[t]{0.31\linewidth}
    \centering
    \includegraphics[width=\linewidth]{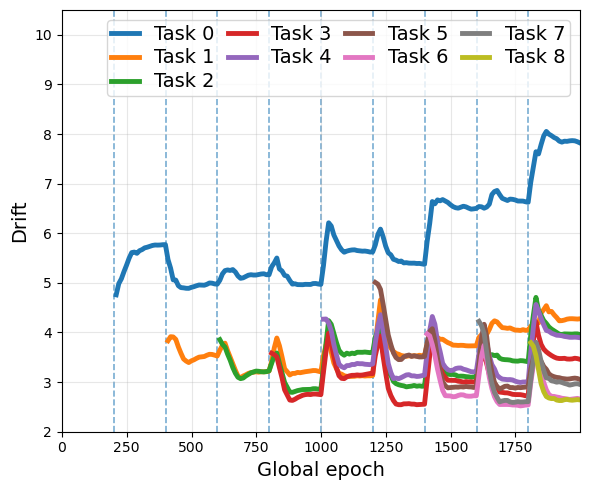}
    \caption{\textbf{DWD}}
    \label{fig:drift_with_dwd}
  \end{subfigure}
  \hfill
  \begin{subfigure}[t]{0.31\linewidth}
    \centering
    \includegraphics[width=\linewidth]{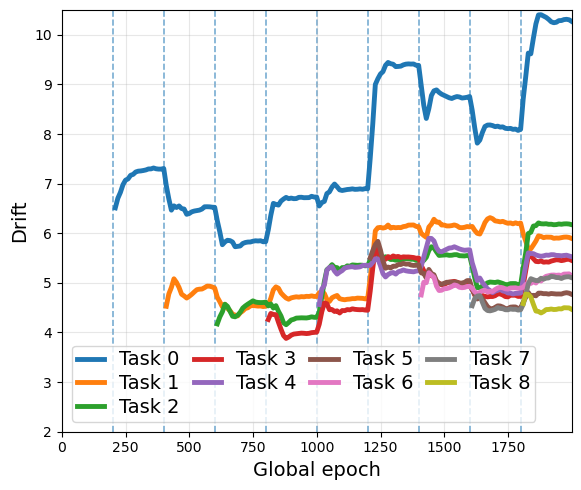}
    \caption{\textbf{Uniform KD}}
    \label{fig:drift_uniform_kd}
  \end{subfigure}
  \hfill
  \begin{subfigure}[t]{0.31\linewidth}
    \centering
    \includegraphics[width=\linewidth]{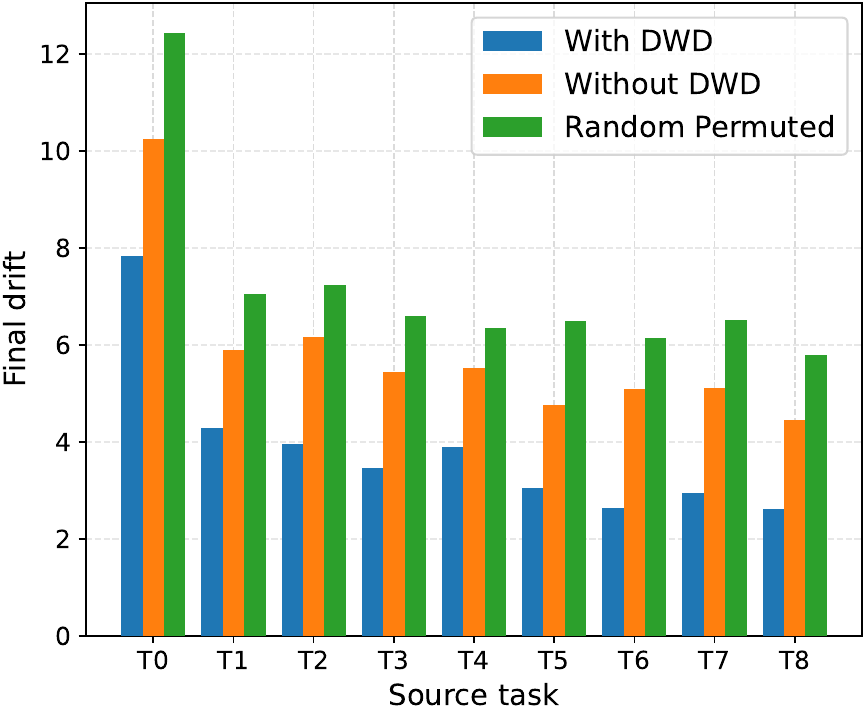}
    \caption{\textbf{Final drift}}
    \label{fig:drift_final_bar}
  \end{subfigure}
  \caption[DWD reduces prototype drift on TinyImageNet.]{\textbf{DWD reduces prototype drift} on TinyImageNet ($T{=}10$).
  (a,b) Drift trajectories grouped by source task, measured as displacement from the \emph{initial} prototypes; blue dashed lines denote task boundaries.
  Compared with uniform KD, DWD produces smaller and less persistent drift, with noticeable within-stage correction.
  (c) Final drift after the last task follows \emph{DWD} $<$ \emph{uniform KD} $<$ \emph{random-permute},
  supporting the relevance of class-wise weight assignment. Matching the mean class weight does not fix the KD loss or gradient magnitude.
  The legend \emph{Without DWD} in (c) denotes Uniform KD with the distillation term retained, unlike the no-DWD rows of Table~\ref{tab:abl_components}.}
  \label{fig:dwd_drift_timeseries}
\end{figure*}

\noindent\textbf{Matched Uniform KD control.}
Table~\ref{tab:uniform_kd} retains the projection and consistency losses, teacher--student logit construction, KD coefficient, temperature, and training schedule, with PTR disabled. Only the old-class coefficients in Eq.~\eqref{eq:dkd_new} change to $w_c=1$; the KD term remains present.
Each comparison uses one fixed seed and the same class order.
DWD improves both accuracy metrics in all three settings, complementing the drift controls in Fig.~\ref{fig:dwd_drift_timeseries}.
These single-seed differences are reported separately from the five-run benchmark means.
Appendix~\ref{sec:cross_dataset_surrogate}, Table~\ref{tab:task1_uniform_kd}, additionally replaces DWD by Uniform KD only at the first old-class stage; this timing control does not replace the full-course comparison.

\begin{figure*}[t]
  \centering
  \begin{subfigure}[t]{0.31\linewidth}
    \centering
    \includegraphics[width=\linewidth]{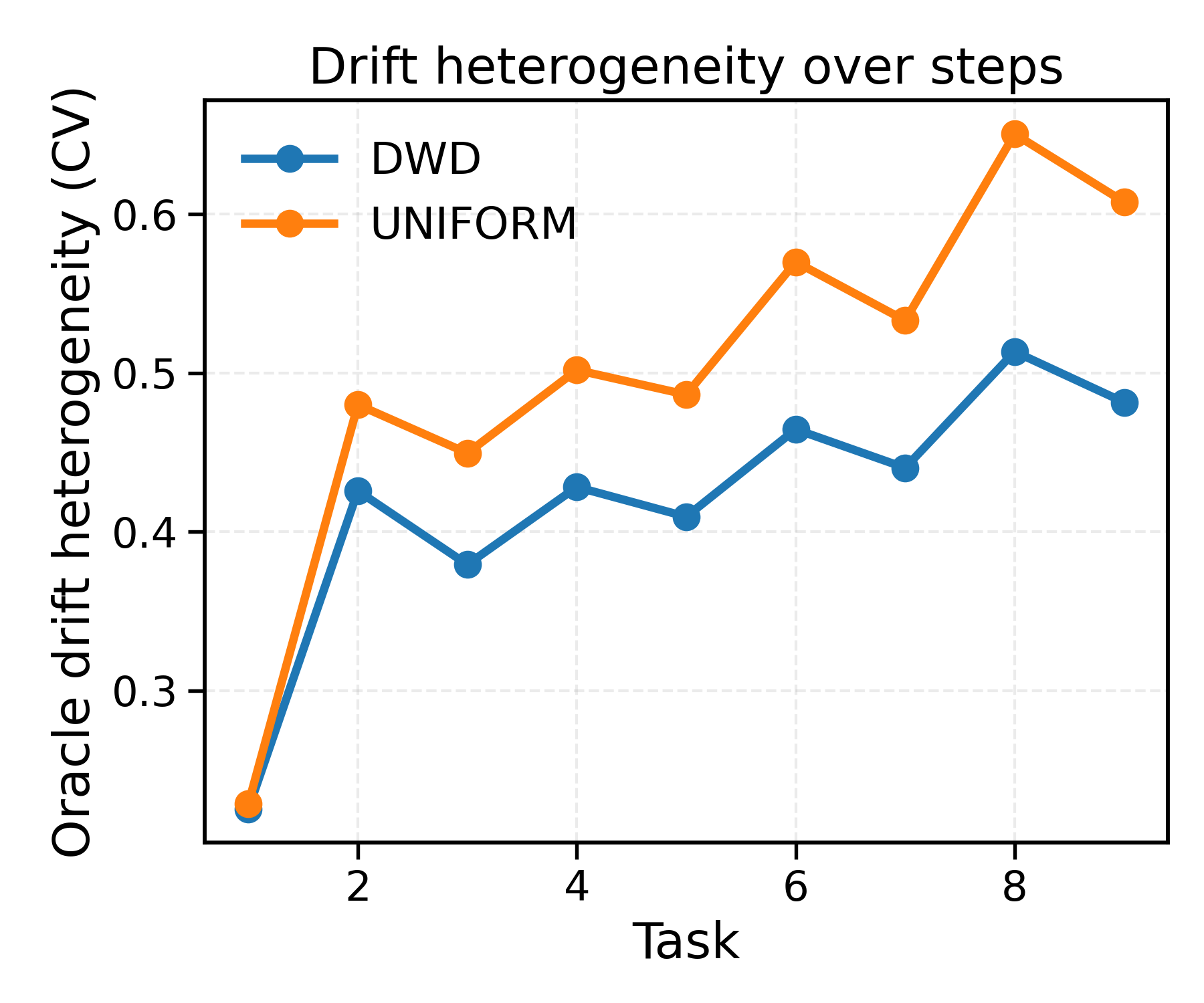}
    \caption{\textbf{Drift heterogeneity (CV)}}
    \label{fig:dhi_cv_over_steps}
  \end{subfigure}
  \hfill
  \begin{subfigure}[t]{0.31\linewidth}
    \centering
    \includegraphics[width=\linewidth]{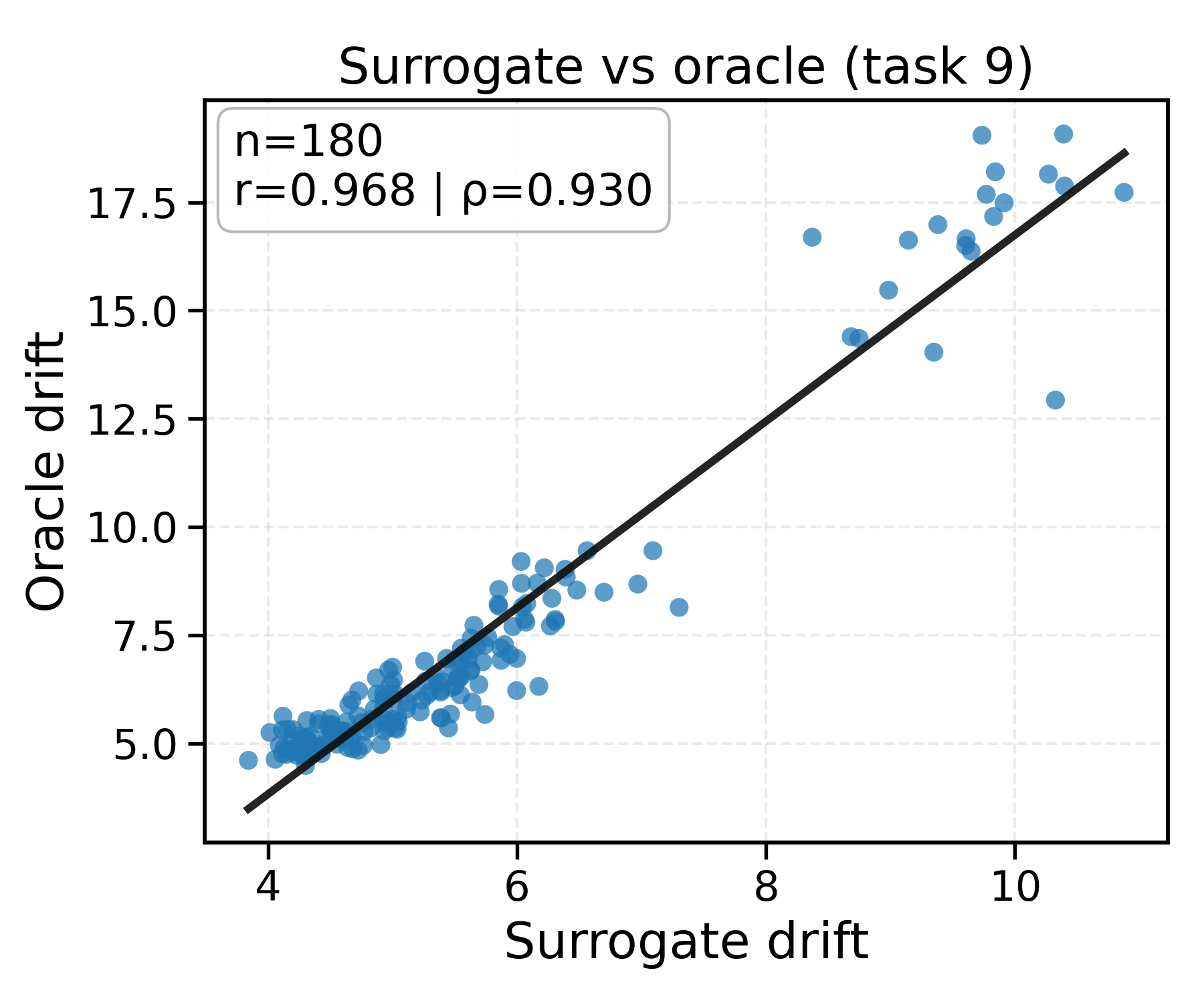}
    \caption{\textbf{Surrogate vs. oracle (task 9)}}
    \label{fig:scatter_sur_oracle_task9}
  \end{subfigure}
  \hfill
  \begin{subfigure}[t]{0.31\linewidth}
    \centering
    \includegraphics[width=\linewidth]{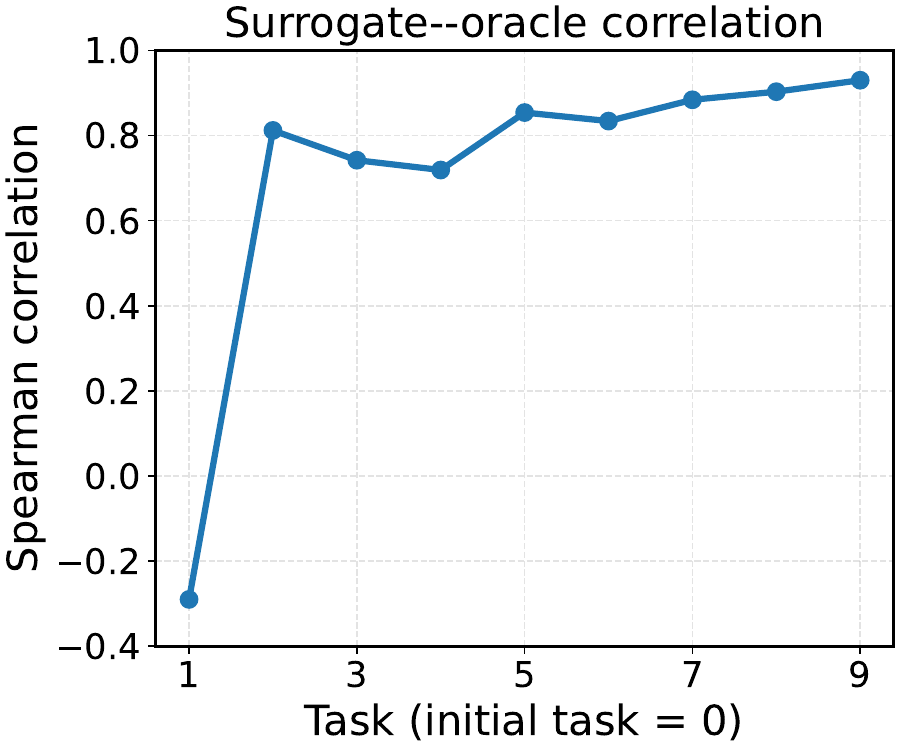}
    \caption{\textbf{Surrogate--oracle correlation}}
    \label{fig:spearman_sur_oracle_over_steps}
  \end{subfigure}
  \caption{\textbf{Drift heterogeneity and drift-signal validity} on TinyImageNet ($T{=}10$).
  (a) DWD reduces drift heterogeneity measured by the coefficient of variation (CV) of per-class \emph{oracle drift} across old classes.
  (b) At the last step (task 9), per-class surrogate drift strongly matches oracle drift.
  (c) Spearman coefficients reported in the corresponding scatter panels; no across-run uncertainty is estimated.
  After an initial negative correlation, agreement remains positive in the reported panels, supporting the surrogate as a drift-ranking signal.}
  \label{fig:drift_signal_validity}
\end{figure*}

\noindent \textbf{DWD Reduces Drift Magnitude.}
Figure~\ref{fig:dwd_drift_timeseries}(a,b) measures displacement from each class's fixed initial prototype (Appendix~\ref{sec:drift_measure}). DWD reduces this displacement relative to Uniform KD on TinyImageNet ($T{=}10$). At the final checkpoint, DWD has the lowest drift and random permutation the highest. Appendix~\ref{sec:permute_control} specifies how permutation preserves the computed weight multiset while breaking class assignment, without fixing loss or gradient magnitude. These diagnostics complement the accuracy control in Table~\ref{tab:uniform_kd}.

\noindent \textbf{DWD Also Reduces Drift Heterogeneity.}
Figure~\ref{fig:drift_signal_validity}(a) reports the coefficient of variation of per-class cache-relative oracle drift. DWD reduces this relative dispersion compared with Uniform KD, especially at later steps.

\begin{figure}[t]
  \centering
  \begin{subfigure}[t]{0.40\linewidth}
    \centering
    \includegraphics[width=\linewidth]{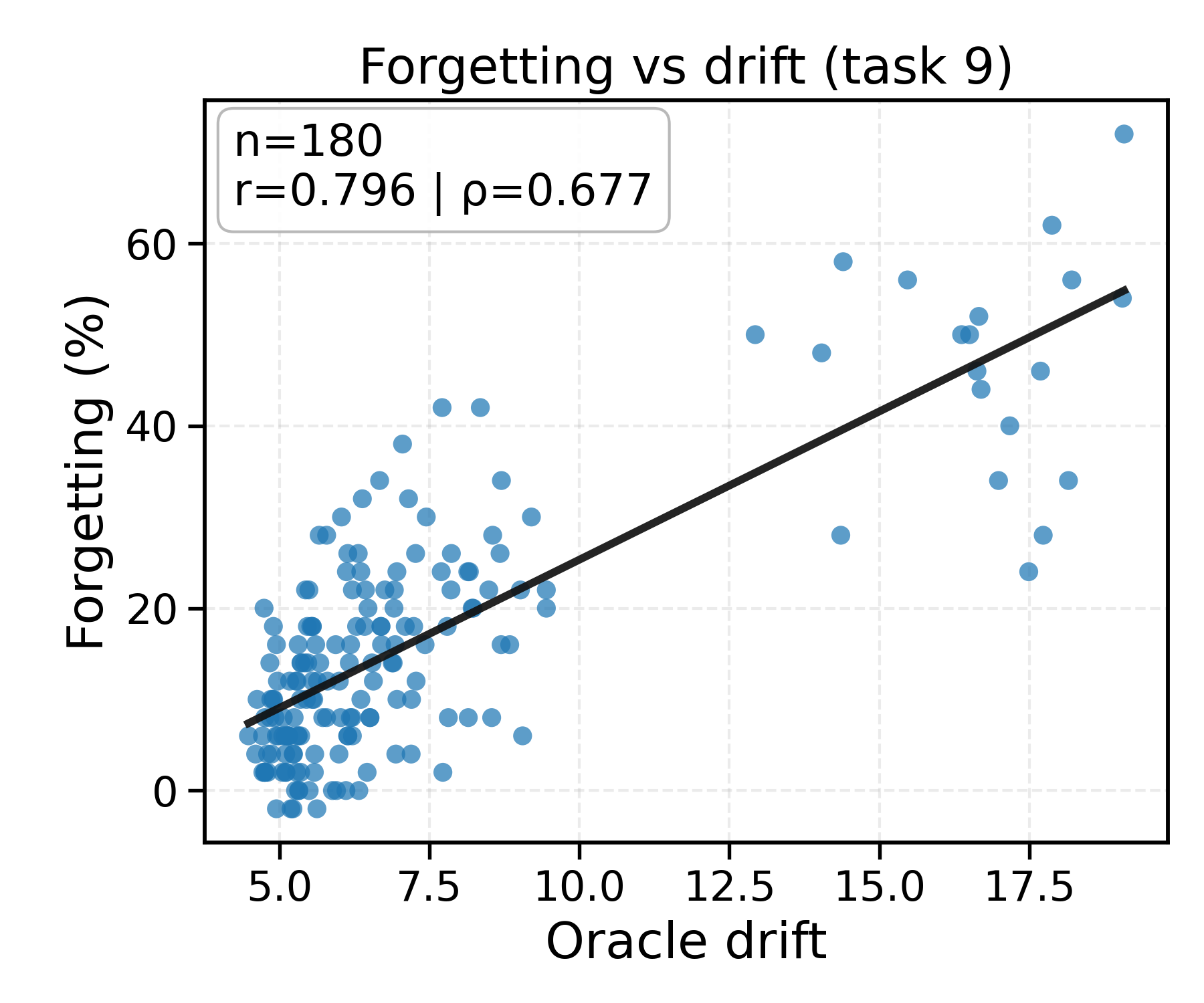}
    \caption{\textbf{Forgetting vs. drift (task 9)}}
    \label{fig:scatter_forgetting_drift_task9}
  \end{subfigure}\hspace{0.05\linewidth}
  \begin{subfigure}[t]{0.40\linewidth}
    \centering
    \includegraphics[width=\linewidth]{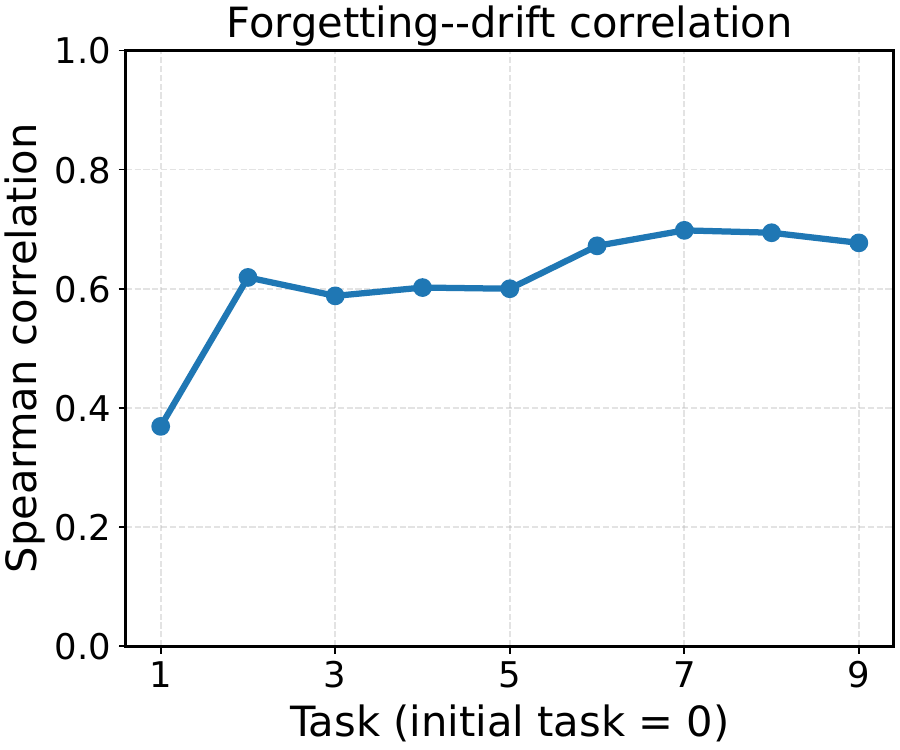}
    \caption{\textbf{Correlation over steps}}
    \label{fig:spearman_forgetting_drift_over_steps}
  \end{subfigure}
  \caption{\textbf{Prototype drift is strongly correlated with forgetting} on TinyImageNet ($T{=}10$).
  (a) At the last step (task 9), per-class forgetting increases with oracle drift (n=180, $r{=}0.796$, $\rho{=}0.677$).
  (b) Spearman coefficients reported in the corresponding scatter panels remain positive; no across-run uncertainty is estimated. These are associations, not evidence of causality.}
  \label{fig:forgetting_vs_drift}
\end{figure}
\noindent \textbf{Is the Drift Signal Reliable? Surrogate vs. Oracle Drift.}
We compare the exemplar-free surrogate with oracle drift estimated from held-out old-task data for analysis only.
At the final step (TinyImageNet task 9; $n{=}180$ old classes), agreement is strong (Pearson $r{=}0.968$, Spearman $\rho{=}0.930$; Fig.~\ref{fig:drift_signal_validity}(b)).
The first step has negative rank correlation, while subsequent reported coefficients range from $0.719$ to $0.930$ (Fig.~\ref{fig:drift_signal_validity}(c)), supporting the surrogate as a practical signal for class-wise weighting after the initial stage.

\noindent \textbf{Drift Is Associated with Forgetting.}
At task 9, oracle drift correlates with forgetting ($n{=}180$, $r{=}0.796$, $\rho{=}0.677$; Fig.~\ref{fig:forgetting_vs_drift}(a)); rank correlations remain positive across steps. Appendix~\ref{sec:additional_drift_accuracy} also relates drift to Top-1 accuracy on a fixed class set. These associations support the motivation for DWD without establishing causality or reliable ranking at every training epoch.

\subsection{What a Drift Ranking Can Tell Us}
\label{sec:ranking_limits}
\noindent\textbf{How accurate are projected means?}
A projector can rank two displacements correctly while predicting the wrong directions. To isolate one-step error from accumulated cache error, we project the previous oracle mean and measure its distance to the current oracle mean. We estimate both means from held-out images. After normalization by oracle displacement, the task-averaged errors are $0.470$ on CIFAR-100, $0.600$ on TinyImageNet, and $0.696$ on pretrained CUB-200 ($T{=}20$ for CUB-200, Table~\ref{tab:endpoint_error}).

\noindent\textbf{Which classes are likely to be forgotten?}
On pretrained CUB-200, surrogate and oracle drift have a mean rank correlation of $0.679$ over tasks 2--19 (Table~\ref{tab:cub20_surrogate}). Yet drift is less informative about forgetting here. For this comparison, we measure displacement from each class's initial prototype, whereas Fig.~\ref{fig:forgetting_vs_drift} uses the previous cache. Final cumulative displacement and forgetting have rank correlations of $0.462$ on CUB-200, $0.580$ on CIFAR-100, and $0.727$ on TinyImageNet (Table~\ref{tab:drift_regime_diagnostics}). A reliable drift ranking can therefore give limited guidance about which classes need protection.

\par\filbreak
\begin{samepage}
\section{Conclusion}
\label{sec:conclusion}
Online Drift Projection uses one learned map to estimate class-wise drift during training and update Gaussian prototypes at task boundaries. This lets an exemplar-free learner allocate more distillation weight to old classes whose projected means move farther. In matched single-seed comparisons, drift weighting improves final accuracy over uniform distillation on all three tested datasets. The full method improves over AdaGauss and DPCR on the from-scratch benchmarks, with mixed results against BiCyc and GATF. The pretrained CUB-200 and warm-start results motivate studying when other class-level signals could complement drift.

\par
\end{samepage}

\clearpage
\subsection*{AI use statement}
AI assistance was used to polish the manuscript text and assist with writing code for this work. All AI-assisted text and code were reviewed and verified by the authors.

\subsection*{Ethics statement}
This work studies exemplar-free class-incremental learning. It does not collect new human-subject data. The methods inherit the capabilities and limitations of the underlying models and datasets; the reported benchmark improvements concern image-classification accuracy and do not establish suitability for safety-critical decisions.

\subsection*{Reproducibility statement}
We implemented ODP in PyTorch~\citep{NEURIPS2019_9015} and ran the experiments on NVIDIA RTX 6000 Ada GPUs with 48\,GB of memory. Section~\ref{Method} describes the training objective and inference rule. Algorithm~\ref{alg:odp} details the task updates, and Appendix~\ref{sec:bayes_classifier} gives the numerical settings for inference.

\clearpage
\appendix
\section*{Appendix}
\noindent
This appendix complements the main paper with extra analyses, implementation details,
proofs, metric definitions, and additional plots. For easier navigation, we summarize the
contents below:

\begin{itemize}
    \item \S\ref{sec:proof_theorem1}. Proof of Theorem~1.
    \item \S\ref{sec:proof_theorem2}. Statement and proof of Theorem~2.
    \item \S\ref{sec:positioning}. Additional details of Online Drift Projection.
    \item \S\ref{sec:grad_routing}. Gradient routing and stop-gradient design in ODP.
    \item \S\ref{sec:pseudo}. Pseudocode of our algorithm.
    \item \S\ref{sec:bayes_classifier}. Covariance regularization for Mahalanobis inference.
    \item \S\ref{sec:gaussian_scope}. Scope of the Gaussian prototype assumption.
    \item \S\ref{sec:drift_measure}. Metric definitions for drift, heterogeneity, and correlation analyses.
    \item \S\ref{sec:setup}. Experimental setup.
    \item \S\ref{sec:overhead_table}. Computation overhead and wall-clock time.
    \item \S\ref{sec:acc_metrics}. Accuracy and forgetting metrics.
    \item \S\ref{sec:dwd_sens}. Sensitivity to regularization hyperparameters.
    \item \S\ref{sec:weight_mapping}. Choice of drift-to-weight mapping.
    \item \S\ref{sec:permute_control}. Random-permutation control for drift weights.
    \item \S\ref{sec:cross_dataset_surrogate}. Cross-dataset surrogate--oracle agreement.
    \item \S\ref{sec:Surrogate_oracle}. Surrogate--oracle agreement over time.
    \item \S\ref{sec:Oracle_drift}. Oracle drift is associated with class-wise forgetting.
    \item \S\ref{sec:cub_limit}. Regime dependence on CUB-200 under pretrained fine-tuning.
    \item \S\ref{sec:1k_limit}. ImageNet-1K experiment.
    \item \S\ref{sec:vit_scope}. Scope of ViT experiments under the current protocol.
    \item \S\ref{sec:im_future}. Limitations and future work.
    \item \S\ref{sec:additional_drift_accuracy}. Additional drift--accuracy analysis.
    \item \S\ref{sec:warm_start}. Warm-start evaluation.
    \item \S\ref{sec:endpoint_error}. One-step projection endpoint error.
    \item \S\ref{sec:recent_methods}. Comparison with BiCyc and GATF.
\end{itemize}

\section{Proof of Theorem 1}
\label{sec:proof_theorem1}

Let $a:=A(\mu_c^{t-1})$, $b:=\mu_{c,\mathrm{ora}}^{t}$, and $u:=\mu_c^{t-1}$.
By the triangle inequality,
\begin{equation}
\|a-u\|_2 \le \|a-b\|_2+\|b-u\|_2
\quad\Rightarrow\quad
\delta_c^{\mathrm{sur}}(t)\le \varepsilon_c(t)+\delta_c^{\mathrm{ora}}(t).
\end{equation}
Similarly,
\begin{equation}
\|b-u\|_2 \le \|b-a\|_2+\|a-u\|_2
\quad\Rightarrow\quad
\delta_c^{\mathrm{ora}}(t)\le \varepsilon_c(t)+\delta_c^{\mathrm{sur}}(t).
\end{equation}
Combining both inequalities gives $|\delta_c^{\mathrm{sur}}(t)-\delta_c^{\mathrm{ora}}(t)|\le \varepsilon_c(t)$.
For ordering, apply the bound to two classes $i,j$:
$\delta_i^{\mathrm{sur}}\ge \delta_i^{\mathrm{ora}}-\varepsilon$ and
$\delta_j^{\mathrm{sur}}\le \delta_j^{\mathrm{ora}}+\varepsilon$.
If $\delta_i^{\mathrm{ora}}-\varepsilon > \delta_j^{\mathrm{ora}}+\varepsilon$, i.e., the gap is larger than $2\varepsilon$,
then $\delta_i^{\mathrm{sur}}>\delta_j^{\mathrm{sur}}$.
For the true adjacent-encoder drift, the reverse triangle inequality also gives
\[
|\delta_c^{\mathrm{ora}}(t)-\delta_c^{\mathrm{true}}(t)|
\leq\|\mu_c^{t-1}-\mu_{c,\mathrm{ora}}^{t-1}\|_2=b_c(t-1).
\]
Combining the two bounds yields
$|\delta_c^{\mathrm{sur}}(t)-\delta_c^{\mathrm{true}}(t)|\leq\varepsilon_c(t)+b_c(t-1)$.
Thus ranking guarantees for true drift require gaps exceeding the sum of both classes' projection and cache-error bounds. $\qed$

\section{Proof of Theorem 2}
\label{sec:proof_theorem2}

\noindent \textbf{Theorem 2: Monotone allocation in a separable quadratic model.}
As a stylized allocation model, consider $n$ independent scalar mismatches with magnitudes $a_c:=|u_c|>0$ and one-step dynamics $u_c^+=(1-\eta w_c)u_c$, $\eta>0$.
For $0<W<n/\eta$, consider
\begin{equation}
    \min_{\{0\le w_c\le 1/\eta\}}
    \max_c |u_c^+|
    \quad \text{s.t.} \quad
    \sum_{c=1}^{n} w_c = W .
\end{equation}
The unique optimum is $w_c^\star=\eta^{-1}(1-\xi/a_c)_+$, where $\xi\in(0,\max_c a_c)$ satisfies $\sum_c w_c^\star=W$ and $(v)_+:=\max(v,0)$.
Consequently, if $a_c$ is nondecreasing in $\delta_c$, then
\begin{equation}
    \delta_i \ge \delta_j
    \quad \Longrightarrow \quad
    w_i^\star \ge w_j^\star .
\end{equation}
This result motivates monotone allocation under the stated independent dynamics; it does not derive Eq.~\eqref{eq:dkd_new}, prove sigmoid optimality, or guarantee reduced forgetting.

\noindent\textbf{Proof.}
For the independent quadratic objective $\frac12\sum_c w_cu_c^2$, one gradient step gives $u_c^+=(1-\eta w_c)u_c$.
The box constraints $0\leq w_c\leq1/\eta$ ensure
$|u_c^+|=a_c(1-\eta w_c)$.
To attain a maximum residual of at most $\xi\geq0$, each class requires
\[
w_c\geq h_c(\xi):=\frac1\eta\left(1-\frac{\xi}{a_c}\right)_+.
\]
The function $H(\xi):=\sum_c h_c(\xi)$ is continuous and strictly decreasing on $[0,\max_c a_c]$, with $H(0)=n/\eta$ and $H(\max_c a_c)=0$.
Because $0<W<n/\eta$, there is a unique $\xi^\star\in(0,\max_c a_c)$ such that $H(\xi^\star)=W$.
Any smaller residual threshold would require total weight greater than $W$ and is infeasible.
The weights $w_c^\star=h_c(\xi^\star)$ meet the budget and attain threshold $\xi^\star$.
Every optimal allocation must satisfy $w_c\geq h_c(\xi^\star)$; because these lower bounds already sum to $W$, equality holds for every class, proving uniqueness.
For fixed $\xi^\star\geq0$, $h_c(\xi^\star)$ is nondecreasing in $a_c$, so
$a_i\geq a_j\Rightarrow w_i^\star\geq w_j^\star$.
If $a_c$ is nondecreasing in drift, the same ordering holds for drift. $\qed$

\paragraph{Scope relative to DWD.}
The independent quadratic dynamics are a stylized assumption, not a local derivation of the weighted softmax cross-entropy in Eq.~\eqref{eq:dkd_new}.
For one input, let $Z(x):=\sum_c w_cp_c^T(x)$ and $\bar p_c(x):=w_cp_c^T(x)/Z(x)$.
Then its DWD loss is $Z(x)\,\mathrm{CE}(\bar p(x),q^S(x))$, with logit gradient
\[
\frac{\partial\ell_{\mathrm{dwd}}(x)}{\partial s_j^S(x)}
=\frac{Z(x)q_j^S(x)-w_jp_j^T(x)}{\tau}.
\]
At $q^S=p^T$ this gradient generally does not vanish unless weights are uniform.
Softmax also couples the class coordinates, and gradients through a shared encoder couple their parameter updates.
Unit-mean class coefficients do not fix $Z(x)$, the loss magnitude, or the gradient norm.
Theorem~2 therefore motivates an ordering in an idealized allocation problem; it does not establish optimality of the sigmoid rule or a performance guarantee for the implemented objective.

\section{Additional details of Online Drift Projection}
\label{sec:positioning}

ODP builds on learned prototype transport and reuses the bidirectional alignment and cycle-consistency formulation of BiCyc~\citep{xu2026bicyc}.
The proposed use of this mechanism is to measure class-wise prototype displacement and use that signal to allocate distillation during backbone training.
This appendix details the construction, its assumptions, and the supporting analyses.

The method is designed for prototype-based exemplar-free class-incremental learning, where old classes are represented only by compact feature statistics rather than stored images.
The projection module plays two roles.
First, it maps cached old-class statistics into the current feature space, allowing old and new classes to be compared by the same Mahalanobis classifier.
Second, the induced prototype displacement provides an online, exemplar-free estimate of class-wise drift.
DWD uses this estimate to allocate preservation strength non-uniformly across old classes.

DWD's contribution concerns the source and use of the weighting signal: projection-induced displacement of each stored old-class mean determines its distillation coefficient while the backbone is being updated.
This extends the use of the shared alignment mechanism beyond prototype transport; neither the alignment objectives nor co-training alone are claimed as new.

\paragraph{Why shared updates can produce heterogeneous drift.}
Let $\theta\in\mathbb R^p$ parameterize a $d$-dimensional encoder and let
$\mu_c(\theta)=\mathbb E_{x\sim\mathcal D_c}[f_\theta(x)]$.
For a small update $\Delta\theta=-\eta g_t$ with $\eta>0$, a first-order
expansion gives
\begin{equation}
\Delta\mu_c\approx J_c\Delta\theta=-\eta J_cg_t,
\qquad
\|\Delta\mu_c\|_2\approx\eta\|J_cg_t\|_2,
\label{eq:class_conditional_drift}
\end{equation}
where $J_c=\partial\mu_c/\partial\theta\in\mathbb R^{d\times p}$.
When differentiation and expectation can be interchanged,
$J_c=\mathbb E_{x\sim\mathcal D_c}[\partial f_\theta(x)/\partial\theta]$.
The update is shared, but its effect depends on the class-conditional Jacobian
and its alignment with $g_t$. This provides a local explanation for unequal
class-wise drift, not a guarantee of heterogeneity under every architecture
or training regime. Figure~\ref{fig:dhi_cv_over_steps} reports the measured
dispersion for the TinyImageNet diagnostic.

\paragraph{Adjacent-space transport and scope of the evidence.}
At task $t$, the forward projector approximates the transformation from
$f_{t-1}$ to $f_t$ using paired features of current-task inputs. Applying this
map to old-class prototypes is an extrapolation across classes, rather than
supervision by unavailable old examples. After the task, transported statistics
are stored in the current space, and the next task learns the next adjacent-space
map. The projector is therefore not required to retain every historical map;
nevertheless, errors in transported statistics can accumulate across tasks.
Theorem~1 gives a conditional error bound, not a guarantee that cross-class
projection error is always small.

The component study in Table~\ref{tab:abl_components} measures the benefit of adding the full DWD term within ODP.
The matched uniform-KD control in Table~\ref{tab:uniform_kd} separately measures the effect of the implemented class weights.
Neither comparison isolates a universally superior projector architecture or decomposes the full-method gap to DPCR into independent effects.
Similarly, PTR evaluates extra task-end refitting for prototype
transport; it does not test alternative drift signals under an online or
two-pass training protocol.

\section{Gradient routing and stop-gradient design in ODP}
\label{sec:grad_routing}

A common concern with co-trained projection is stability during early training and potential circular dependency between the drift signal and the projector itself.
The stated losses use \textbf{explicit gradient routing} via stop-gradient targets; this routing alone does not guarantee nondegenerate projections.

\paragraph{Which terms update which modules?}
Let $z_{\mathrm{old}}=f_{t-1}(x)$ (frozen, no grad) and $z_{\mathrm{new}}=f_t(x)$.
The projection alignment loss is
\[
\mathcal{L}_{\mathrm{proj}}
=
\|D(z_{\mathrm{new}})-z_{\mathrm{old}}\|_2^2
+
\|A(z_{\mathrm{old}})-\detach{z_{\mathrm{new}}}\|_2^2.
\]
The first term updates $(f_t,D)$ and acts as feature-level preservation in the new$\to$old direction.
The second term updates only $A$ because the target $\detach{z_{\mathrm{new}}}$ stops gradients to $f_t$; hence $A$ tracks the evolving feature space without pulling $f_t$ backward.

The projection consistency loss is
\[
\mathcal{L}_{\mathrm{cons}}
=
\|A(D(z_{\mathrm{new}}))-\detach{z_{\mathrm{new}}}\|_2^2
+
\|D(A(z_{\mathrm{old}}))-\detach{z_{\mathrm{old}}}\|_2^2,
\]
whose first term updates $(f_t,A,D)$ through $A(D(z_{\mathrm{new}}))$ and whose second term updates $(A,D)$ only because $z_{\mathrm{old}}$ is frozen.
In particular, detaching the target does not detach the input to the prediction branch.
This loss encourages round-trip reconstruction on observed features, but does not establish global invertibility or prevent collapse outside the observed support.
Blocking its gradient to $f_t$ would additionally require detaching the input $z_{\mathrm{new}}$; that would be a different objective from the one written here.

\paragraph{Drift weights do not backpropagate.}
In the drift-weighted distillation objective, the class weights $w_c$ are treated as a \emph{measured signal} rather than an optimizable variable.
We stop gradients through $w_c$ to prevent the model from trivially shaping the projector to manipulate the weights.

\section{Pseudocode of our algorithm}
\label{sec:pseudo}

Algorithm~\ref{alg:odp} separates minibatch optimization on current images from the task-end update of Gaussian statistics. Only the latter step draws samples from old-class distributions.

\renewcommand{\algorithmicrequire}{\textbf{Inputs:}}
\renewcommand{\algorithmicensure}{\textbf{Outputs:}}
\renewcommand{\detach}[1]{#1^{(\mathrm{detach})}} 

\begin{algorithm}[!ht]
\caption{Online Drift Projection (ODP) for EFCIL}
\label{alg:odp}
\small
\begin{algorithmic}
\REQUIRE
Task stream $\{\mathcal{D}_t\}_{t=1}^{T}$; encoder initialization for the chosen protocol;\\
classifier $g$; projector $A:\mathbb{R}^d\!\to\!\mathbb{R}^d$ (old$\to$new); inverse distiller $D:\mathbb{R}^d\!\to\!\mathbb{R}^d$ (new$\to$old);\\
initially empty prototype store; \\
hyperparameters $\lambda_{\mathrm{proj}},\lambda_{\mathrm{cons}},\lambda_{\mathrm{dwd}}$, temperature $\tau$, sharpness $\kappa$, $\varepsilon$, ramp fraction $r$, epoch count $E$, and sample count $M\geq2$.
\ENSURE
Trained $f_t$ for each task and $(A,D)$ for $t>1$; updated prototypes for inference.

\vspace{2pt}
\FOR{$t=1,\dots,T$}
  \IF{$t=1$}
    \STATE Initialize $f_1$ and classifier $g$ for the chosen protocol.
  \ELSE
    \STATE Freeze a copy of the previous encoder and old classifier as the teacher.
    \STATE Initialize $f_t \leftarrow f_{t-1}$; expand $g$ for new classes; initialize $A,D$.
  \ENDIF

  \STATE \textit{\# Online training on $\mathcal{D}_t$}
  \FOR{each minibatch $(x,y)$ during epochs $e=0,\ldots,E-1$}
    \STATE $z_{\mathrm{new}}\gets f_t(x)$
    \STATE $\mathcal{L}_{\mathrm{CE}}\gets \mathrm{CE}(g(z_{\mathrm{new}}),y)$

    \IF{$t>1$}
    \STATE $z_{\mathrm{old}}\gets f_{t-1}(x)$ \hfill {\footnotesize\textit{no grad}}
    \STATE $\mathcal{L}_{\mathrm{proj}} \gets \|D(z_{\mathrm{new}})-z_{\mathrm{old}}\|_2^2
           +\|A(z_{\mathrm{old}})-\detach{z_{\mathrm{new}}}\|_2^2$

    \STATE $\mathcal{L}_{\mathrm{cons}} \gets \|A(D(z_{\mathrm{new}}))-\detach{z_{\mathrm{new}}}\|_2^2
           +\|D(A(z_{\mathrm{old}}))-\detach{z_{\mathrm{old}}}\|_2^2$
    \ELSE
      \STATE $\mathcal{L}_{\mathrm{proj}},\mathcal{L}_{\mathrm{cons}}\gets 0$
    \ENDIF

    \STATE \textbf{DWD (only if $t>1$): drift $\rightarrow$ class weights}
    \IF{$t>1$}
      \FOR{each old class $c\in\mathcal{C}_{1:t-1}$}
        \STATE $\delta_c \gets \|A(\mu_c^{t-1})-\mu_c^{t-1}\|_2$
      \ENDFOR
      \STATE $\tilde{\delta}_c \gets \delta_c / (\max_j \delta_j + \varepsilon)$
      \STATE $a_c \gets \sigma\!\big(\kappa\,\detach{\tilde{\delta}_c}\big)$ \hfill {\footnotesize(raw preservation score)}
      \STATE $w_c \gets \dfrac{|\mathcal{C}_{1:t-1}|\,a_c}
      {\sum_{j\in\mathcal{C}_{1:t-1}} a_j}$ \hfill {\footnotesize(unit-mean normalization)}

      \STATE \textbf{DWD loss on old classes}
      \STATE Obtain teacher/student logits using their respective classifiers; restrict both to old classes.
      \STATE $p_T \gets \mathrm{softmax}(s_T(x)/\tau)$;\quad $\log q_S \gets \mathrm{logsoftmax}(s_S(x)/\tau)$
      \STATE $\mathcal{L}_{\mathrm{dwd}} \gets
      -\frac{1}{B}\sum_{b=1}^{B}\sum_{c\in\mathcal{C}_{1:t-1}}
      w_c \, p_{T,b,c}\, \log q_{S,b,c}$
    \ELSE
      \STATE $\mathcal{L}_{\mathrm{dwd}}\gets 0$
    \ENDIF

    \STATE \textbf{Total objective} (current epoch $e$; $\gamma(e;r)$ from Appendix~\ref{sec:dwd_sens})
    \STATE $\mathcal{L}\gets \mathcal{L}_{\mathrm{CE}}
      +\lambda_{\mathrm{proj}}\mathcal{L}_{\mathrm{proj}}
      +\lambda_{\mathrm{cons}}\mathcal{L}_{\mathrm{cons}}
      +\lambda_{\mathrm{dwd}}\gamma(e;r)\mathcal{L}_{\mathrm{dwd}}$
    \STATE Update $(f_t,g)$ and, if $t>1$, $(A,D)$ by SGD.
  \ENDFOR

  \STATE \textit{\# Prototype projection (no training)}
  \FOR{each old class $c \in \mathcal{C}_{1:t-1}$}
      \STATE Load stored stats $(\mu_c^{\,t-1}, \Sigma_c^{\,t-1})$.
      \STATE \textbf{Sample old features:} draw $U=\{u_m\}_{m=1}^{M} \sim \mathcal{N}(\mu_c^{\,t-1}, \Sigma_c^{\,t-1})$.
      \STATE \textbf{Push-forward to new space:} $V = \{v_m\}_{m=1}^{M}$ with $v_m \gets A(u_m)$.
      \STATE \textbf{Re-estimate in new space:}
      \STATE \hspace{0.8em}$\tilde{\mu}_c^{\,t} \gets \frac{1}{M}\sum_{m=1}^{M} v_m$,
      \quad
      $\tilde{\Sigma}_c^{\,t} \gets \frac{1}{M-1}\sum_{m=1}^{M} (v_m-\tilde{\mu}_c^{\,t})(v_m-\tilde{\mu}_c^{\,t})^\top$.
  \ENDFOR

  \STATE \textbf{Estimate new-class stats} under $f_t$ from $\mathcal{D}_t$:
  $(\mu_c^{\,t}, \Sigma_c^{\,t})$ for all $c\in\mathcal{C}_t$.
  \STATE Build a new prototype collection using
  $\{(\tilde{\mu}_c^{\,t},\tilde{\Sigma}_c^{\,t})\}_{c\in \mathcal{C}_{1:t-1}}$
  and $\{(\mu_c^{\,t},\Sigma_c^{\,t})\}_{c\in \mathcal{C}_t}$.
  \STATE For old classes set $(\mu_c^t,\Sigma_c^t)\gets(\tilde\mu_c^t,\tilde\Sigma_c^t)$; store all seen-class statistics for the next task.
\ENDFOR
\end{algorithmic}
\end{algorithm}
\clearpage

\section{Covariance regularization for Mahalanobis inference}
\label{sec:bayes_classifier}

For Eq.~\eqref{eq:maha_score}, we first add a diagonal term proportional to the average feature variance. For a stored covariance $\Sigma=\Sigma_c^t$ of dimension $d$, the evaluation copy is
\[
 B=\Sigma+3\,\frac{\operatorname{tr}(\Sigma)}{d}I,\qquad
 Q_c^t=H^{-1/2}B H^{-1/2},\qquad H=\operatorname{diag}(B_{11},\ldots,B_{dd}).
\]
We add $10^{-12}$ inside the square roots and to the denominator in the elementwise implementation of the rescaling. We cache the inverse once per class. If inversion fails or produces non-finite entries, we symmetrize the affected matrix and floor its eigenvalues at $10^{-6}$ before inversion. These operations leave the statistics stored for the next task unchanged.

The score in Eq.~\eqref{eq:maha_score} uses only the quadratic distance. A full Gaussian discriminant would also include $\log\det Q_c^t-2\log\pi_c$ for class prior $\pi_c$. Those terms cancel only when they are constant across classes.

\section{Scope of the Gaussian prototype assumption}
\label{sec:gaussian_scope}

ODP follows the common prototype-based EFCIL practice of representing each class by compact feature-space statistics.
Each class is summarized by a mean and covariance and evaluated with the Mahalanobis rule above in the current feature space.
This Gaussian parameterization is not a new assumption introduced by ODP; rather, it is the standard compact descriptor used by many prototype-based exemplar-free methods that cannot retain raw old samples.

The role of ODP is therefore not to argue that a single Gaussian is the most expressive possible class model.
Instead, ODP improves how these compact statistics are aligned and regularized as the encoder changes over tasks.
The forward projector maps stored old-class statistics into the current feature space, while the induced displacement provides an online drift signal for class-wise preservation.

A more expressive density model, such as a mixture of Gaussians or a learned latent-variable representation, could be incorporated in future work.
However, such extensions would introduce a different modeling problem and additional optimization cost.
Our analyses examine representation drift; they do not directly test whether the single-Gaussian approximation adequately captures each class distribution.
That said, strongly multi-modal, noisy-label, open-set, or highly imbalanced settings may require richer class descriptors, and we view covariance-, margin-, or mixture-aware drift signals as promising directions beyond the compact Gaussian prototype setting considered in this work.

\section{Metric definitions for drift, heterogeneity, and correlation analyses}
\label{sec:drift_measure}

\noindent\textbf{Oracle drift and surrogate drift.}
Let $\mu_c^{t-1}$ denote the maintained cached old-class mean after task $t\!-\!1$.
For the correlation and CV diagnostics, the quantity referred to as \emph{oracle drift} is the following cache-relative oracle displacement of an old class $c \in \mathcal{C}_{1:t-1}$:
\begin{equation}
\delta^{\mathrm{ora}}_c(t) := \left\lVert \hat{\mu}_c^{t} - \mu_c^{t-1} \right\rVert_2,
\end{equation}
where $\hat{\mu}_c^{t}$ is estimated from the historical validation data of class $c$ embedded by $f_t$.
It includes accumulated cache error and differences between training and validation estimates; it is not pure adjacent-encoder drift unless the cached origin equals the previous oracle mean.
These held-out data and oracle statistics are used only for analysis, never for training, weights, or prototype updates.
Our method uses the projector $A$ as a measurement device and defines the \emph{surrogate drift}
\begin{equation}
\delta^{\mathrm{sur}}_c(t) := \left\lVert A(\mu_c^{t-1}) - \mu_c^{t-1} \right\rVert_2,
\end{equation}
which is mapped to drift weights $w_c$ via per-step normalization, sigmoid scoring, and unit-mean normalization.

\noindent\textbf{Drift heterogeneity index (DHI).}
To quantify drift non-uniformity, we compute dispersion statistics over $\{\delta^{\mathrm{ora}}_c(t)\}_{c \in \mathcal{C}_{1:t-1}}$ using the coefficient of variation (CV).
Dispersion measures heterogeneity of this cache-relative quantity; it does not by itself establish an optimal weighting rule.

\noindent\textbf{Coefficient of variation (CV).}
For a fixed step $t$, let $\{\delta^{\mathrm{ora}}_c(t)\}_{c\in \mathcal{C}_{1:t-1}}$ be the oracle drift values over old classes.
We compute drift heterogeneity in Fig.~\ref{fig:dhi_cv_over_steps} of the main paper using the coefficient of variation
\begin{equation}
\mathrm{CV}(t) := 
\frac{\operatorname{Std}_{c\in \mathcal{C}_{1:t-1}}\!\big[\delta^{\mathrm{ora}}_c(t)\big]}
{\operatorname{Mean}_{c\in \mathcal{C}_{1:t-1}}\!\big[\delta^{\mathrm{ora}}_c(t)\big] + \varepsilon},
\end{equation}
where $\varepsilon$ is a small constant to avoid division by zero.

\noindent\textbf{Correlations in Fig.~\ref{fig:drift_signal_validity} and Fig.~\ref{fig:forgetting_vs_drift} of the main paper.}
For Fig.~\ref{fig:scatter_sur_oracle_task9} and Fig.~\ref{fig:spearman_sur_oracle_over_steps}, at each step $t$ we compute Pearson correlation $r$ and Spearman rank correlation $\rho$ between the vectors
$\big(\delta^{\mathrm{sur}}_c(t)\big)_{c\in \mathcal{C}_{1:t-1}}$ and $\big(\delta^{\mathrm{ora}}_c(t)\big)_{c\in \mathcal{C}_{1:t-1}}$.
For Fig.~\ref{fig:spearman_forgetting_drift_over_steps}, we compute Spearman $\rho$ between per-class oracle drift $\{\delta^{\mathrm{ora}}_c(t)\}$ and per-class forgetting $\{f_c(t)\}$, defined in Appendix~\ref{app:acc_metrics}, over the same old-class set.

\noindent\textbf{Cumulative displacement and forgetting.}
The cumulative diagnostic uses the initial-prototype reference of
Fig.~\ref{fig:dwd_drift_timeseries}.
Let $t(c)$ be the task at which class $c$ first appears and let
$\mu_c^{\mathrm{init}}$ be its prototype saved at that task.
We measure cumulative displacement by
\begin{equation}
\Delta_c^{\mathrm{cum}}(t)
:=\left\|\hat\mu_c^t-\mu_c^{\mathrm{init}}\right\|_2.
\label{eq:cumulative_drift_diagnostic}
\end{equation}
The initial prototype is held fixed for this analysis; it is not the cached
prototype after repeated transport, and this displacement is not a sum of
step-wise distances. Table~\ref{tab:drift_regime_diagnostics} reports the
Spearman correlation of final cumulative displacement with per-class
forgetting $f_c(t)=a_c^{t(c)}-a_c^t$ over old classes.
This differs from the step-wise drift--forgetting statistic in
Fig.~\ref{fig:forgetting_vs_drift}.
Appendix~\ref{sec:endpoint_error} separately evaluates one-step projection
error with both endpoint means recomputed from held-out data.

\section{Experimental setup}
\label{sec:setup}

All experiments are run on a workstation with an NVIDIA RTX~6000 Ada GPU and an Intel Xeon Gold 6448Y CPU.

\textbf{Datasets and task streams.}
We benchmark on CIFAR-100, TinyImageNet, ImageNet-100, and CUB-200.
For each dataset, we create class-incremental streams by splitting the class set into disjoint groups with different granularities.
Each class appears in exactly one task, and no raw samples from previous tasks are stored or replayed.
Within each task, the model is trained for multiple epochs over the current-task data following the protocol and schedules used in the main experiments.
We always use the official training and validation/test splits.

\begin{itemize}
  \item \textbf{CIFAR-100}~\citep{krizhevsky2009learning}: 50,000 train and 10,000 test images of size $32\times32$ from 100 classes.
  \item \textbf{TinyImageNet}~\citep{le2015tiny}: 100,000 train and 10,000 validation images of size $64\times64$ from 200 classes.
  \item \textbf{ImageNet-100 (ImageNet-Subset)}~\citep{deng2009imagenet}: approximately 130,000 train and 5,000 validation images at $224\times224$ from 100 classes.
  \item \textbf{CUB-200-2011}~\citep{wah2011caltech}: 11,788 images (5,994 train / 5,794 test) across 200 bird species; images are center-cropped and resized to $224\times224$ to match ImageNet-style preprocessing.
\end{itemize}

\textbf{Evaluation.}
Unless stated otherwise, we evaluate with a batch size of 512 and without test-time augmentation.

\subsection{Detailed training configuration}
\noindent \textbf{Implementation and reproducibility.}
We build on the public AdaGauss~\citep{rypesc2024task} implementation and integrate our projection module and DWD on top of it.
Unless noted, we train a ResNet-18~\citep{he2016deep} with batch size 256 from scratch; its 512-D backbone features are linearly projected to a 64-D prototype space where we maintain per-class Gaussians and perform Mahalanobis inference.
For CIFAR-100, TinyImageNet, and ImageNet-100, we run SGD for 200 epochs with lr $1\!\times\!10^{-1}$ and wd $5\!\times\!10^{-4}$.
For CUB-200, we follow the pretrained setting and use lr $1\!\times\!10^{-2}$ for the backbone and lr $1\!\times\!10^{-1}$ for the task heads.
The inverse projector and forward projector are optimized jointly with lr $5\!\times\!10^{-2}$ and wd $1\!\times\!10^{-4}$.
The TinyImageNet schedule study uses a default DWD ramp-up fraction $r=0.05$ as specified in Appendix~\ref{sec:dwd_sens}. We set $\lambda_{\text{proj}}{=}5$, $\lambda_{\text{cons}}{=}1$, $\lambda_{\text{dwd}}{=}5$, temperature $\tau{=}2$, and decay the learning rate by $\times 0.1$ at epochs $\{60,120,180\}$.
All remaining details, including prototype storage/sampling and covariance handling, are inherited from AdaGauss.
Finally, the public AdaGauss TinyImageNet script averages over splits from the first 100 classes; we instead evaluate on all 200 classes and report the corrected numbers in our tables.

\section{Computation overhead and wall-clock time}
\label{sec:overhead_table}

For completeness, we provide an explicit breakdown of training and inference costs on CIFAR-100 under a unified FLOPs accounting.
Table~\ref{tab:flops_summary} reports per-epoch FLOPs, trainable parameters, inference FLOPs, and additional compute beyond standard incremental training.

\begin{table*}[t]
 \caption{\textbf{Computation overhead} comparison on CIFAR-100 ($32{\times}32$).
 Train FLOPs/epoch are measured under a unified FLOPs accounting; inference FLOPs/epoch count backbone evaluation only and exclude class-dependent statistical scoring.
 ``Extra FLOPs'' denotes post-training or auxiliary-stage optimization beyond standard incremental training, not lightweight operations inside the ordinary training loop.}
  \label{tab:flops_summary}
  \centering
  \setlength{\tabcolsep}{6pt}
  \renewcommand{\arraystretch}{1.02}
  \resizebox{\linewidth}{!}{%
  \begin{tabular}{@{}lcccc@{}}
    \toprule
    \textbf{Method} &
    \textbf{Train FLOPs / epoch} &
    \textbf{Trainable Params} &
    \textbf{Inference FLOPs / epoch} &
    \textbf{Extra FLOPs} \\
    \midrule
    ODP &
    33.48 TFLOPs &
    11.73 M &
    1.11 TFLOPs &
    None \\[2pt]
    AdaGauss &
    33.42 TFLOPs &
    11.47 M &
    1.11 TFLOPs &
    0.12 GFLOPs / epoch \;(9.7 TF one-off caching) \\[2pt]
    EFC &
    33.80 TFLOPs &
    11.20 M &
    1.11 TFLOPs &
    27.9 TF one-off post-processing \\[2pt]
    LDC &
    34.20 TFLOPs &
    11.18 M &
    1.11 TFLOPs &
    11.40 TFLOPs / epoch projector training \\[2pt]
    ADC &
    34.20 TFLOPs &
    11.18 M &
    1.11 TFLOPs &
    26.70 TFLOPs one-off attack stage \\
    \bottomrule
  \end{tabular}%
  }
\end{table*}

The ``Extra FLOPs'' column refers specifically to post-training or auxiliary-stage optimization beyond the standard incremental training loop.
Under this definition, ODP has no additional post-hoc fitting stage by default: the projection alignment losses and DWD are optimized jointly with the backbone during ordinary task training.
This does not mean that the in-loop overhead is exactly zero.
ODP still includes lightweight projection losses, a 64-D projector/distiller pair, and a task-end prototype/statistics update.
However, these operations are small relative to the ResNet-18 backbone and are absorbed into the standard training phase.

We also report end-to-end wall-clock time on CIFAR-100 with 10 splits in Table~\ref{tab:wall_clock_time}.
All methods are run in the same environment using a single NVIDIA RTX~6000 Ada GPU and PyTorch 2.7.
ODP remains practically efficient: it is faster than AdaGauss, ADC, and EFC, and remains close to LDC and DPCR.

\begin{table}[t]
\centering
\caption{\textbf{Wall-clock training time} on CIFAR-100 with 10 splits.
All numbers are measured in the same environment with a single RTX~6000 Ada GPU.}
\label{tab:wall_clock_time}
\setlength{\tabcolsep}{8pt}
\renewcommand{\arraystretch}{1.05}
\begin{tabular}{lc}
\toprule
\textbf{Method} & \textbf{Training time (min)} \\
\midrule
EFC      & 42.1$\pm$2.2 \\
LDC      & 35.0$\pm$1.8 \\
ADC      & 37.0$\pm$1.9 \\
AdaGauss & 36.4$\pm$2.0 \\
DPCR     & \textbf{32.0$\pm$1.6} \\
ODP      & 34.8$\pm$1.7 \\
\bottomrule
\end{tabular}
\end{table}

Wall-clock time does not always follow the exact ordering suggested by FLOPs.
For example, EFC includes empirical feature-matrix construction, matrix decomposition, and prototype refresh. Such operations may contribute to its measured runtime, but the table does not provide an operation-level timing profile.

\section{Accuracy metrics}
\label{sec:acc_metrics}\label{app:acc_metrics}

We summarize continual-learning performance using aggregate recognition accuracy over all classes observed so far.
Let $a_i^{(K)}$ denote the accuracy on task $i$ after training through step $K$, and let $|\mathcal{C}_i|$ be the number of classes introduced at step $i$.
We report the \textbf{last-step class-count weighted accuracy} $A_{\text{last}}$ and its \textbf{running mean across steps} $A_{\text{inc}}$:
\begin{equation}
\label{eq:app_metrics_acc}
A_{\text{last}}=\frac{\sum_{i=1}^{K} |\mathcal{C}_i|\,a_i^{(K)}}{\sum_{i=1}^{K} |\mathcal{C}_i|},
\qquad
A_{\text{inc}}=\frac{1}{K}\sum_{j=1}^{K} A_{\text{last}}^{(j)},
\end{equation}
where $A_{\text{last}}^{(j)}$ denotes $A_{\text{last}}$ evaluated at step $j$.
This class-count weighting agrees with pooled sample accuracy when task sample proportions match class proportions; in general they differ. It it equals macro-class accuracy when the task accuracies are themselves class-balanced. Intuitively, $A_{\text{last}}$ captures a snapshot of performance at the current step over all seen classes with class-count weighting, while $A_{\text{inc}}$ averages these snapshots across steps to reflect stability over the full stream.

\noindent\textbf{Forgetting (per-class, used in Fig.~\ref{fig:forgetting_vs_drift} of the main paper).}
For correlation analyses between drift and forgetting, we compute forgetting at the \emph{class level}.
Let $a_c^{(t)}$ denote the Top-1 accuracy restricted to class $c$ after training through step $t$, evaluated on the standard validation/test split.
Let $t(c)$ be the step when class $c$ is first introduced.
We define per-class forgetting at step $t$ as
\begin{equation}
\label{eq:app_per_class_forgetting}
f_c(t) := a_c^{(t(c))} - a_c^{(t)} .
\end{equation}
This quantity can be negative if the model improves on class $c$ after its introduction; we keep the signed value in Fig.~\ref{fig:forgetting_vs_drift} of the main paper since our goal is to study association trends rather than to construct a nonnegative forgetting score.

\noindent\textbf{Averaged forgetting over old classes.}
When a single scalar summary is needed, we average per-class forgetting over the old-class set at step $t$:
\begin{equation}
\label{eq:app_avg_forgetting}
\bar{F}(t) := \frac{1}{|\mathcal{C}_{1:t-1}|}\sum_{c\in \mathcal{C}_{1:t-1}} f_c(t).
\end{equation}

\newcommand{\numc}[2]{\makebox[#1][c]{#2}} 

\begin{table}[t]
  \caption[DWD parameter sensitivity on TinyImageNet.]{\textbf{Parameter sensitivity} of DWD on TinyImageNet under $T{=}10$ and $T{=}20$.
  We vary the DWD loss weight $\lambda_{\text{dwd}}$ and the ramp-up fraction $r$.
  $A_{\text{last}}$ denotes final accuracy after the last task, and $A_{\text{inc}}$ denotes average incremental accuracy across steps.}
  \label{tab:params_tiny_dwd_rampup}
  \centering
  \small
  \setlength{\tabcolsep}{4pt}
  \renewcommand{\arraystretch}{0.95}
  \newcommand{\wL}{2.0em}
  \newcommand{\wR}{1.8em}
  \newcommand{\wA}{1.9em}

  \begin{tabular}{@{}cc|cccc@{}}
    \toprule
    \multicolumn{2}{c|}{\textbf{Hyper-parameters}} &
    \multicolumn{4}{c}{\textbf{TinyImageNet}} \\
    \cmidrule(lr){1-2}\cmidrule(lr){3-6}
     &  &
    \multicolumn{2}{c}{\textit{$T{=}10$}} &
    \multicolumn{2}{c}{\textit{$T{=}20$}} \\
    \cmidrule(lr){3-4}\cmidrule(lr){5-6}
    $\lambda_{\text{dwd}}$& $r$ &
    $A_{\text{last}}$ & $A_{\text{inc}}$ &
    $A_{\text{last}}$ & $A_{\text{inc}}$ \\
    \midrule
    \numc{\wL}{5}   & \numc{\wR}{0.05} &
      \numc{\wA}{38.0} & \numc{\wA}{50.8} &
      \numc{\wA}{\textbf{32.5}} & \numc{\wA}{\textbf{45.0}} \\
    \numc{\wL}{0.5} & \numc{\wR}{0.05} &
      \numc{\wA}{37.1} & \numc{\wA}{50.2} &
      \numc{\wA}{30.7} & \numc{\wA}{44.1} \\
    \numc{\wL}{1}   & \numc{\wR}{0.05} &
      \numc{\wA}{37.4} & \numc{\wA}{50.6} &
      \numc{\wA}{31.7} & \numc{\wA}{44.5} \\
    \numc{\wL}{10}  & \numc{\wR}{0.05} &
      \numc{\wA}{\textbf{38.1}} & \numc{\wA}{\textbf{51.1}} &
      \numc{\wA}{32.3} & \numc{\wA}{44.8} \\
    \midrule
    \numc{\wL}{5}   & \numc{\wR}{0.00} &
      \numc{\wA}{37.9} & \numc{\wA}{50.7} &
      \numc{\wA}{\textbf{32.5}} & \numc{\wA}{\textbf{45.0}} \\
    \numc{\wL}{5}   & \numc{\wR}{0.10} &
      \numc{\wA}{37.7} & \numc{\wA}{50.6} &
      \numc{\wA}{32.2} & \numc{\wA}{44.7} \\
    \numc{\wL}{5}   & \numc{\wR}{0.30} &
      \numc{\wA}{37.5} & \numc{\wA}{50.4} &
      \numc{\wA}{32.0} & \numc{\wA}{44.6} \\
    \bottomrule
  \end{tabular}
\end{table}

\section{Sensitivity to regularization hyperparameters}
\label{sec:dwd_sens}

\noindent\textbf{Ramp-up schedule.}
Our full objective combines new-class supervision, online projection, and drift-aware preservation.
In practice, we optionally apply a simple linear warm-up on the DWD coefficient to mitigate potential feature instability in the early stage of training, where the newly updated encoder $f_t$ may deviate rapidly from the frozen teacher $f_{t-1}$.
Concretely, for an optimization epoch index $e \in \{0,\dots,E-1\}$ with a total number of epochs $E$, we define
\begin{equation}
\gamma(e; r) \;=\; \min\!\left(1,\; \frac{e+1}{\max(1,\lfloor rE \rfloor)}\right),
\end{equation}
where $r \in [0,1]$ is the ramp-up fraction.
We then replace the constant DWD weight with a time-dependent coefficient $\lambda_{\text{dwd}}\gamma(e;r)$:
\begin{equation}
\mathcal{L}
=
\mathcal{L}_{\mathrm{CE}}
+ \lambda_{\mathrm{proj}}\mathcal{L}_{\mathrm{proj}}
+ \lambda_{\mathrm{cons}}\mathcal{L}_{\mathrm{cons}}
+ \lambda_{\text{dwd}}\gamma(e;r)\mathcal{L}_{\text{dwd}}.
\end{equation}
This schedule down-weights DWD in the first $rE$ epochs and gradually increases its influence as features stabilize.

\noindent\textbf{Sensitivity to ramp-up.}
Table~\ref{tab:params_tiny_dwd_rampup} suggests that DWD is not sensitive to the ramp-up fraction $r$ on TinyImageNet.
Removing warm-up ($r{=}0$) yields performance comparable to the default setting ($r{=}0.05$), and increasing the warm-up duration ($r{=}0.1,0.3$) induces only small changes in both $A_{\text{last}}$ and $A_{\text{inc}}$.
These point estimates show limited sensitivity to the tested scheduling choices; they do not quantify run-to-run variability.

\noindent\textbf{Sensitivity to $\lambda_{\text{dwd}}$.}
Table~\ref{tab:params_tiny_dwd_rampup} also evaluates the DWD loss weight under a fixed schedule ($r{=}0.05$).
Small values such as $\lambda_{\text{dwd}}\in\{0.5,1\}$ yield lower reported values of both $A_{\text{last}}$ and $A_{\text{inc}}$.
Increasing $\lambda_{\text{dwd}}$ to $5$ provides a strong operating point across task schedules, while $\lambda_{\text{dwd}}{=}10$ yields marginal gains on $T{=}10$ but slightly degrades $T{=}20$.
We therefore use $\lambda_{\text{dwd}}{=}5$ as the default to balance stability and plasticity.

\subsection{Projection and consistency coefficients}
\label{sec:alignment_sensitivity}

We additionally examine the projection-alignment coefficient $\lambda_{\mathrm{proj}}$ and consistency coefficient $\lambda_{\mathrm{cons}}$ on TinyImageNet under the $T{=}10$ and $T{=}20$ cold-start protocols.
The DWD coefficient remains fixed at $\lambda_{\mathrm{dwd}}{=}5$, and PTR is disabled throughout.
Both the forward projector $A$ and inverse distiller $D$ are retained when a loss coefficient is zero; zero removes that loss contribution without removing the corresponding module.

\begin{table}[t]
\centering
\caption[Projection and consistency coefficient sensitivity.]{\textbf{Projection and consistency coefficient sensitivity} on TinyImageNet.
Accuracy is reported in percent.
Rows marked \textsuperscript{\dag} reuse the corresponding non-PTR results from Table~\ref{tab:abl_components}; other rows were obtained with an additional analysis implementation.
All rows retain DWD with coefficient $5$.}
\label{tab:alignment_sensitivity}
\setlength{\tabcolsep}{7pt}
\renewcommand{\arraystretch}{1.05}
\begin{tabular}{@{}ccrrrr@{}}
\toprule
\multirow{2}{*}{$\lambda_{\mathrm{proj}}$} &
\multirow{2}{*}{$\lambda_{\mathrm{cons}}$} &
\multicolumn{2}{c}{$T{=}10$} &
\multicolumn{2}{c}{$T{=}20$} \\
\cmidrule(lr){3-4}\cmidrule(lr){5-6}
& & $A_{\mathrm{last}}$ & $A_{\mathrm{inc}}$ &
$A_{\mathrm{last}}$ & $A_{\mathrm{inc}}$ \\
\midrule
0\textsuperscript{\dag} & 1 & 35.5 & 49.5 & 30.0 & 44.3 \\
0.5 & 1 & 34.9 & 48.9 & 30.0 & 43.5 \\
1 & 1 & 37.8 & \textbf{50.8} & 30.2 & 44.6 \\
5\textsuperscript{\dag} & 1 & \textbf{38.0} & \textbf{50.8} & \textbf{32.5} & \textbf{45.0} \\
10 & 1 & 34.4 & 48.1 & 29.2 & 42.5 \\
5\textsuperscript{\dag} & 0 & 36.8 & 49.6 & 31.1 & 43.9 \\
5 & 0.5 & 36.6 & 50.6 & 30.9 & 44.0 \\
5 & 2 & 36.8 & 50.7 & 31.5 & 44.8 \\
0 & 0 & 34.2 & 47.7 & 28.7 & 42.7 \\
\bottomrule
\end{tabular}
\end{table}

The three marked rows provide reference values from the main component ablation, including the default $(5,1)$ and the two individual loss-removal settings.
The remaining values come from additional experiments run with an analysis implementation whose added diagnostics changed the execution path relative to the main experiments.
Consequently, the table combines reference results with additional analysis results and does not constitute a comparison generated entirely by one implementation.
Run counts and standard deviations for these additional settings are not available; the reported point estimates do not quantify statistical uncertainty or establish significance.

The reported values favor the default region over very weak or strong projection regularization.
At fixed $\lambda_{\mathrm{proj}}{=}5$, changing $\lambda_{\mathrm{cons}}$ from $1$ to the other reported values changes $A_{\mathrm{inc}}$ by at most $1.2$ pp for $T{=}10$ and $1.1$ pp for $T{=}20$.
Jointly removing both losses gives low accuracies, although it is not the lowest setting on every metric: $(10,1)$ has lower $T{=}20$ $A_{\mathrm{inc}}$.

These observations provide a descriptive complement to the DWD-strength and ramp-up analyses above.
The shared coefficient configuration used in the main benchmarks is an experimental choice; this single-dataset study does not establish unique or universal optimality across datasets, initializations, or representation regimes.

\section{Choice of drift-to-weight mapping}
\label{sec:weight_mapping}

DWD converts normalized surrogate drift scores into old-class preservation weights.
The main experiments use a sigmoid mapping to obtain a raw preservation score,
\[
a_c=\sigma(\kappa\tilde{\delta}_c),
\]
followed by unit-mean normalization over old classes,
\[
w_c =
\frac{|\mathcal{C}_{1:t-1}|\,a_c}
{\sum_{j\in\mathcal{C}_{1:t-1}} a_j}.
\]
This normalization keeps the average class coefficient equal to one. It does not fix the teacher-weighted sum $Z(x)$ or the overall loss and gradient magnitudes, as shown in Appendix~\ref{sec:proof_theorem2}.
The sigmoid score provides a smooth and bounded transition from low-drift to high-drift classes.
High-drift classes receive no smaller coefficients, while all classes retain positive coefficients.

We also evaluate alternative mappings, including a linear mapping and temperature-scaled softmax.
Table~\ref{tab:weight_mapping} shows that multiple drift-aware mappings are effective, supporting the main claim that class-wise drift reallocation is beneficial.
Sigmoid and linear weighting perform similarly on CIFAR-100, while sigmoid is more consistent on TinyImageNet.
Temperature-scaled softmax gives lower point estimates, especially at lower temperature; without repeated-run uncertainty these values do not establish training instability.

\begin{table}[t]
\centering
\caption{\textbf{Alternative drift-to-weight mappings} on CIFAR-100 and TinyImageNet under the 10-task setting.
All variants use the same projection module and differ only in how normalized surrogate drift is mapped to old-class weights.}
\label{tab:weight_mapping}
\setlength{\tabcolsep}{5pt}
\renewcommand{\arraystretch}{1.05}
\resizebox{0.85\linewidth}{!}{%
\begin{tabular}{lcccc}
\toprule
\textbf{Weighting} &
\multicolumn{2}{c}{\textbf{CIFAR-100}} &
\multicolumn{2}{c}{\textbf{TinyImageNet}} \\
\cmidrule(lr){2-3}\cmidrule(lr){4-5}
& $A_{\text{last}}$ & $A_{\text{inc}}$
& $A_{\text{last}}$ & $A_{\text{inc}}$ \\
\midrule
Sigmoid &
\textbf{51.7} & \textbf{64.4} &
\textbf{38.0} & \textbf{50.8} \\
Linear &
51.6 & 64.3 &
37.1 & 50.3 \\
Temperature-scaled softmax ($T{=}1$) &
51.2 & 64.1 &
37.3 & 50.4 \\
Temperature-scaled softmax ($T{=}0.5$) &
50.5 & 63.8 &
36.7 & 49.9 \\
\bottomrule
\end{tabular}%
}
\end{table}

Overall, sigmoid is not the only viable choice, but it provides the most consistent trade-off across datasets in our experiments.
These comparisons support evaluating online class-wise drift signals, while the effect of weighting sharpness in noisy early stages remains an empirical question.

\subsection{Bounded soft weighting and sigmoid sharpness}
\label{sec:sigmoid_sharpness}
For normalized drift $\tilde{\delta}_c\in[0,1]$ and finite $\kappa\geq0$,
the raw score $a_c=\sigma(\kappa\tilde{\delta}_c)$ satisfies
\[
\tfrac12\leq a_c\leq\sigma(\kappa),\qquad
\frac{\max_c w_c}{\min_c w_c}
=\frac{\max_c a_c}{\min_c a_c}
\leq2\sigma(\kappa)<2.
\]
The equality follows because normalization multiplies every score by the same
factor. Thus, this mapping provides bounded soft reweighting rather than hard
class selection. At $\kappa=0$, all weights are equal. As $\kappa$ increases,
scores for classes with strictly positive normalized drift saturate toward one, so larger sharpness
does not imply indefinitely increasing contrast or hard top-class selection.
The coefficient and mapping studies above do not constitute a direct sweep of
$\kappa$; its numerical sensitivity remains a separate calibration question.

\section{Random-permutation control for drift weights}
\label{sec:permute_control}

To examine whether the assignment of drift-derived weights to classes matters, we include a random-permutation control in Fig.~\ref{fig:drift_final_bar} of the main paper.
At each task $t>1$, we sample a fixed random permutation $\pi$ over the old-class set $\mathcal{C}_{1:t-1}$ once at the beginning of the task.
During training, we compute drift weights $\{w_c(t)\}$ from surrogate drift in the same way as the full method and update these values using the same schedule as DWD, but apply them to mismatched classes via $\tilde{w}_c(t)=w_{\pi(c)}(t)$ inside the KD loss.
At each update, permutation preserves the computed weight multiset and its unit mean while breaking its alignment with class identity.
It does not preserve the teacher-weighted sum $Z(x)$, gradients, or subsequent training trajectory.
The comparison tests the importance of class assignment, but does not isolate that effect from changes in effective loss magnitude.

\section{Cross-dataset surrogate--oracle agreement}
\label{sec:cross_dataset_surrogate}

The main text provides detailed surrogate--oracle drift analysis on TinyImageNet.
To verify that this behavior is not dataset-specific, Table~\ref{tab:cross_dataset_spearman} reports the Spearman rank correlation between surrogate drift and oracle drift across incremental steps on CIFAR-100, TinyImageNet, ImageNet-100, and pretrained CUB-200 under the ten-task protocol.
Since DWD uses drift primarily as a ranking signal for class-wise reweighting, Spearman correlation is the most relevant measure.

\begin{table}[t]
\centering
\caption{\textbf{Spearman correlation between surrogate and oracle drift} across incremental steps.
Task 1 is the earliest old-class stage and is comparatively noisy. CUB-200 uses the pretrained protocol; its Task-1 measurement is not available and is marked by a dash. Diagnostic task indices start at 0 for the initial task.}
\label{tab:cross_dataset_spearman}
\setlength{\tabcolsep}{4pt}
\renewcommand{\arraystretch}{1.05}
\resizebox{\linewidth}{!}{%
\begin{tabular}{lccccccccc}
\toprule
\textbf{Dataset} & T1 & T2 & T3 & T4 & T5 & T6 & T7 & T8 & T9 \\
\midrule
CIFAR-100      &  0.03 & 0.78 & 0.71 & 0.89 & 0.80 & 0.85 & 0.89 & 0.91 & 0.90 \\
TinyImageNet   & -0.29 & 0.81 & 0.74 & 0.72 & 0.85 & 0.83 & 0.88 & 0.90 & 0.93 \\
ImageNet-100   &  0.03 & 0.83 & 0.69 & 0.87 & 0.79 & 0.85 & 0.89 & 0.92 & 0.89 \\
CUB-200       & --    & 0.65 & 0.74 & 0.71 & 0.68 & 0.71 & 0.73 & 0.73 & 0.76 \\
\bottomrule
\end{tabular}%
}
\end{table}

The first reported old-class stage has near-zero or negative correlation; the smaller old-class set and limited accumulated displacement are possible explanations.
From Task 2 onward, the rank correlation remains positive across all four datasets.
For pretrained CUB-200, the mean over Tasks 2--9 is $0.714$ and the final value is $0.76$, indicating useful ranking beyond the from-scratch setting.
Appendix~\ref{sec:cub_limit} extends this evaluation to the more demanding 20-task CUB-200 stream.
This supports the use of projection-induced displacement as a practical online drift signal for DWD, even though the theoretical bound itself is not intended as a tight per-epoch empirical equality.

We additionally test whether the noisy first stage is critical by replacing DWD with uniform KD only at Task 1.
Table~\ref{tab:task1_uniform_kd} shows that this variant performs similarly to the default method, and in some cases slightly better.
This is consistent with a low-signal initial stage; the later reported correlations are higher, without establishing reliability at every training epoch.
This variant retains DWD at later stages.
It tests the timing of drift weighting and is distinct from the full-course uniform-KD control in Table~\ref{tab:uniform_kd}.

\begin{table}[t]
\centering
\caption{\textbf{Uniform KD at Task 1.}
Replacing DWD by uniform KD only at the first old-class stage produces similar results, suggesting that the overall gains do not require drift weighting at the earliest old-class stage.}
\label{tab:task1_uniform_kd}
\setlength{\tabcolsep}{5pt}
\renewcommand{\arraystretch}{1.05}
\resizebox{\linewidth}{!}{%
\begin{tabular}{lcccccc}
\toprule
\textbf{Variant} &
\multicolumn{2}{c}{\textbf{CIFAR-100}} &
\multicolumn{2}{c}{\textbf{TinyImageNet}} &
\multicolumn{2}{c}{\textbf{ImageNet-100}} \\
\cmidrule(lr){2-3}\cmidrule(lr){4-5}\cmidrule(lr){6-7}
& $A_{\text{last}}$ & $A_{\text{inc}}$
& $A_{\text{last}}$ & $A_{\text{inc}}$
& $A_{\text{last}}$ & $A_{\text{inc}}$ \\
\midrule
ODP & 51.7 & 64.4 & 38.0 & 50.8 & 53.5 & 67.6 \\
ODP-Task1UniKD & 51.8 & 64.4 & 38.4 & 51.0 & 53.7 & 67.9 \\
\bottomrule
\end{tabular}%
}
\end{table}

\begin{figure*}[t]
    \centering
    \includegraphics[width=0.32\textwidth]{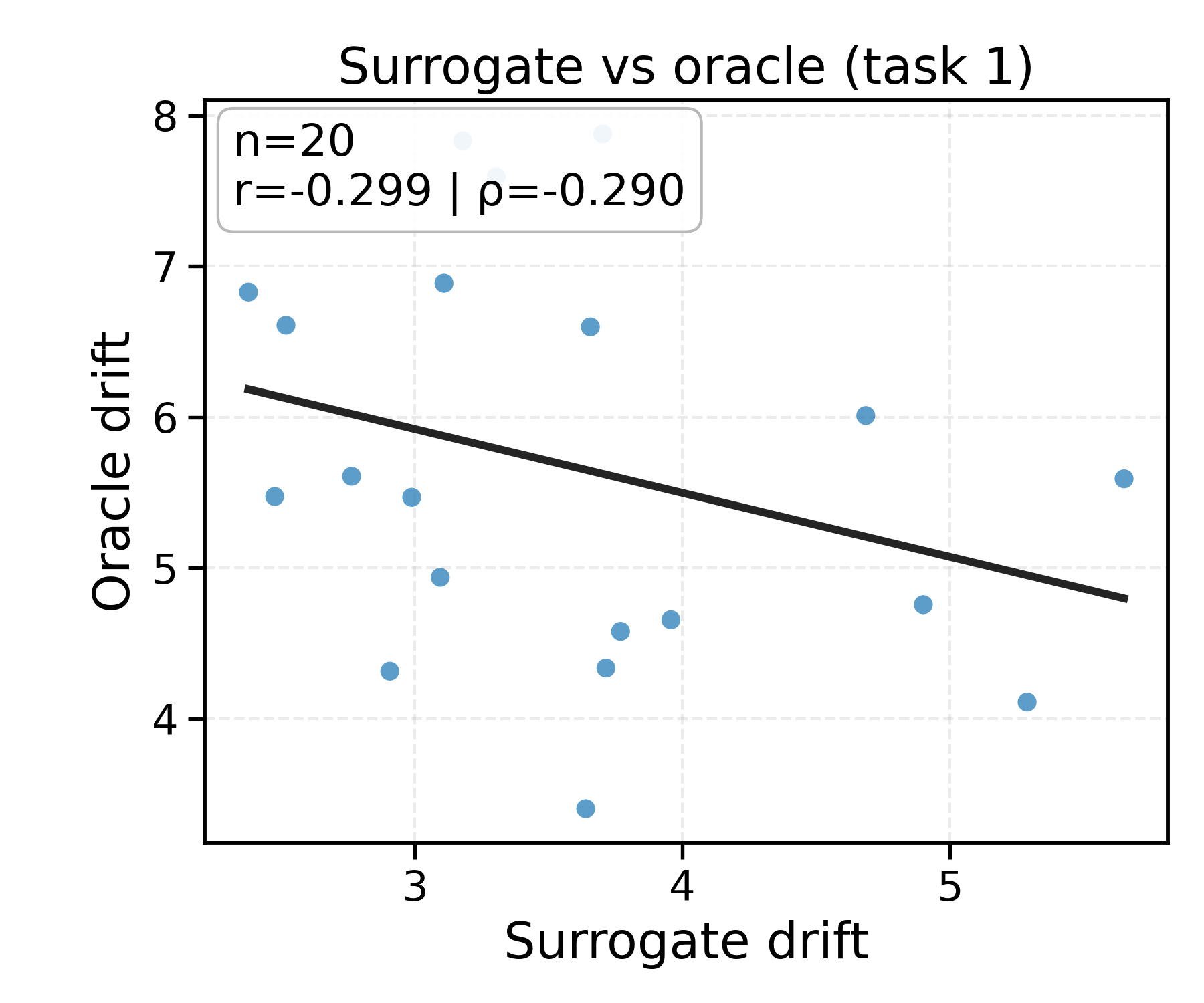}\hfill
    \includegraphics[width=0.32\textwidth]{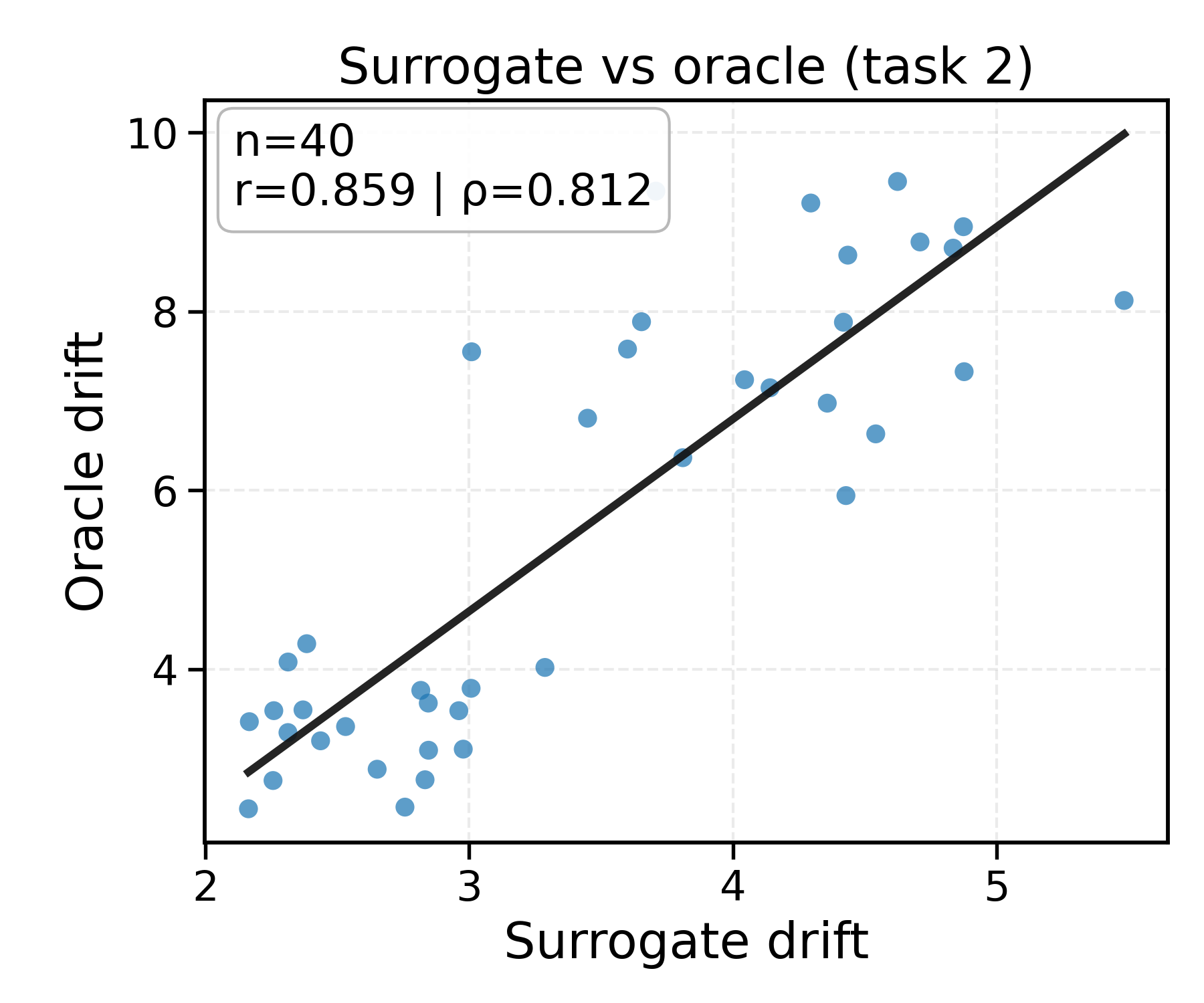}\hfill
    \includegraphics[width=0.32\textwidth]{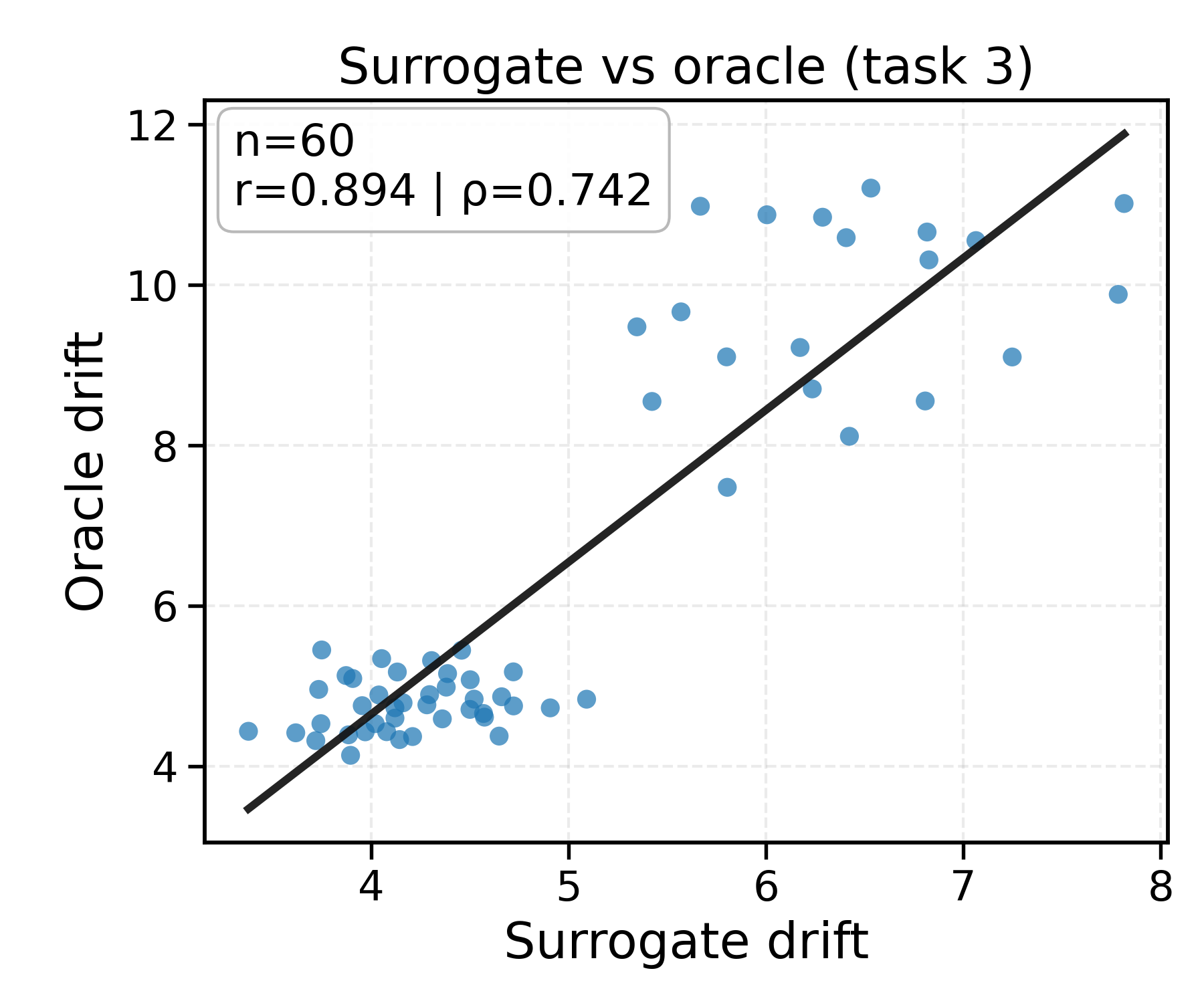}\\[-0.6ex]
    \includegraphics[width=0.32\textwidth]{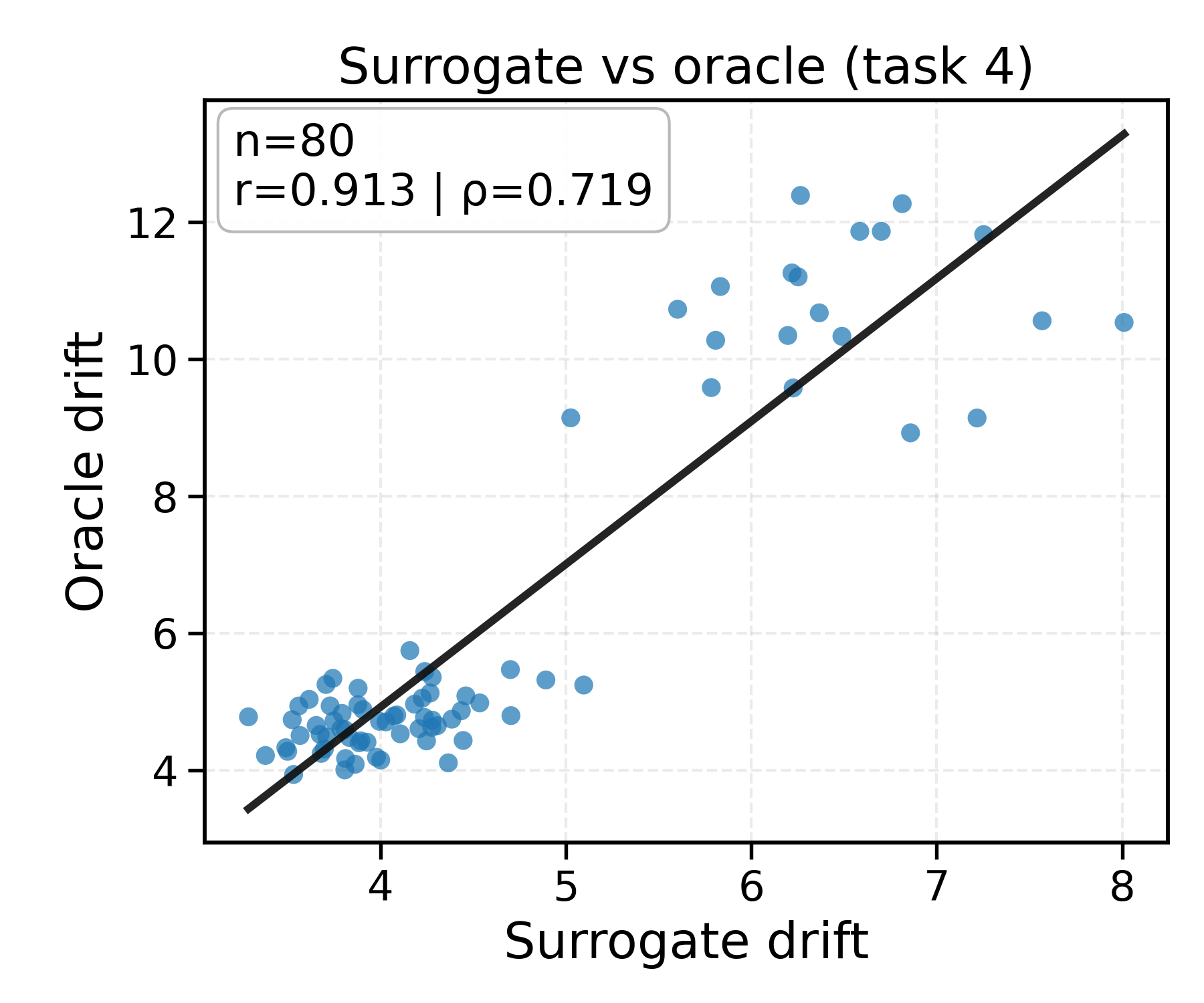}\hfill
    \includegraphics[width=0.32\textwidth]{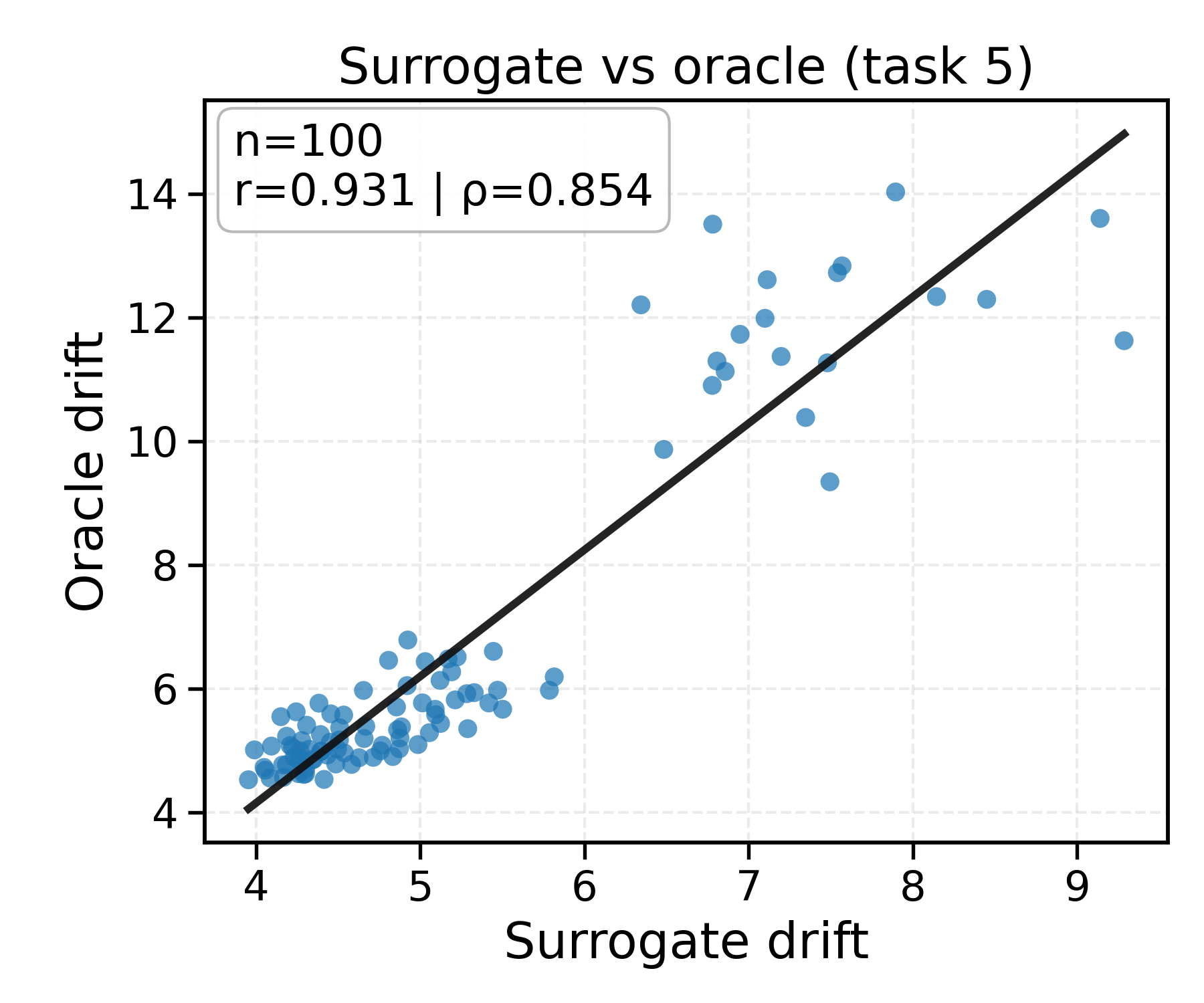}\hfill
    \includegraphics[width=0.32\textwidth]{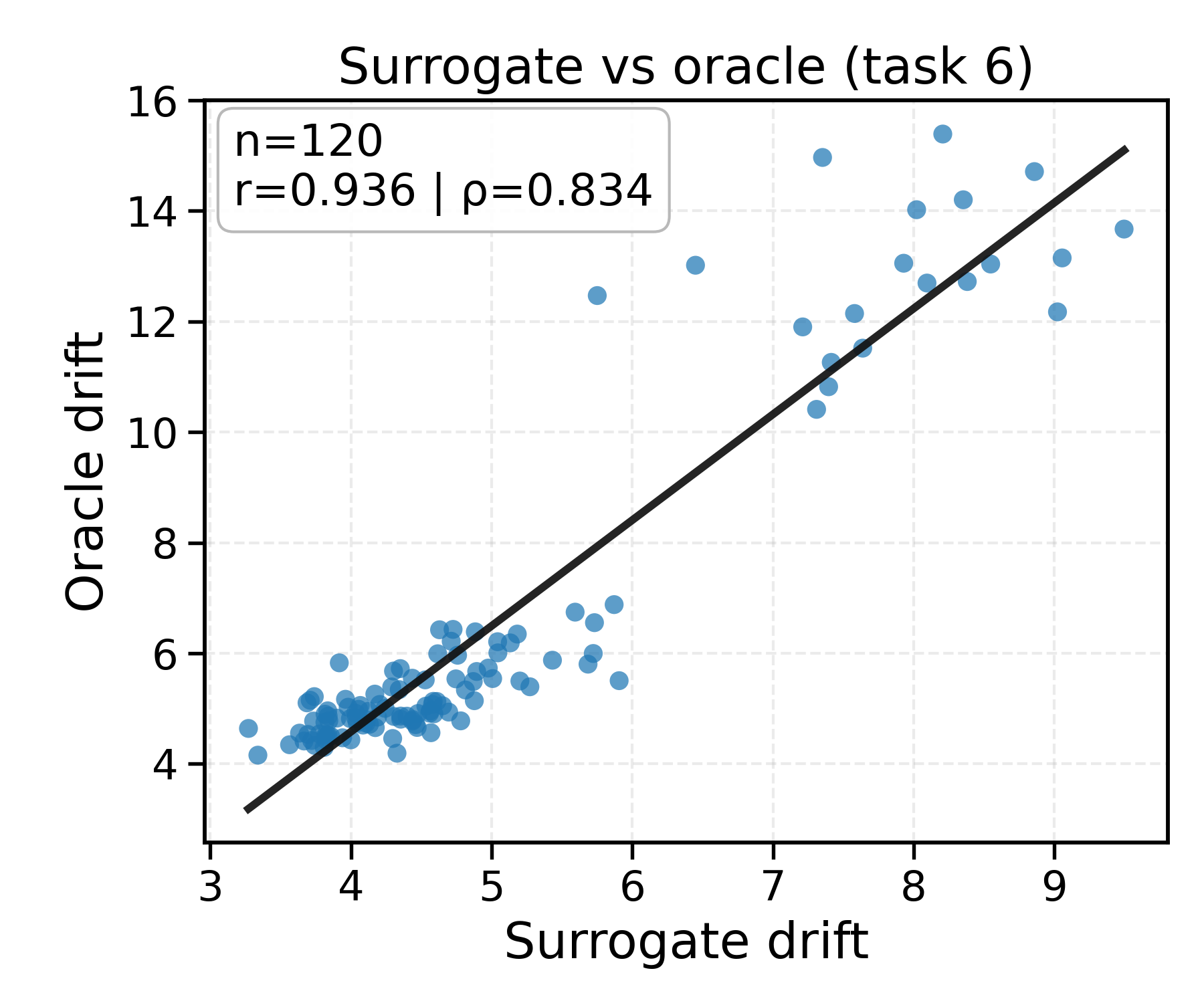}\\[-0.6ex]
    \includegraphics[width=0.32\textwidth]{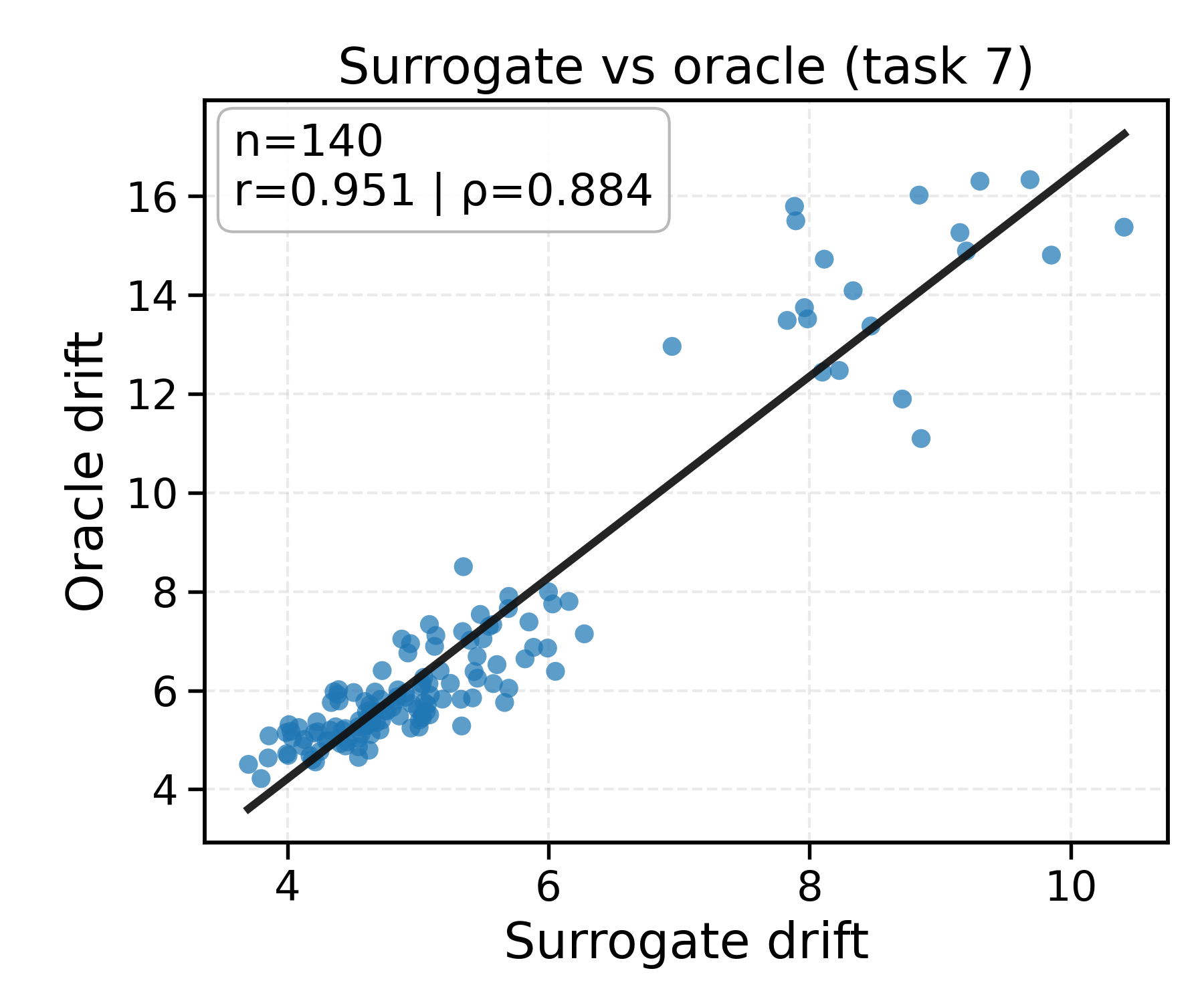}\hfill
    \includegraphics[width=0.32\textwidth]{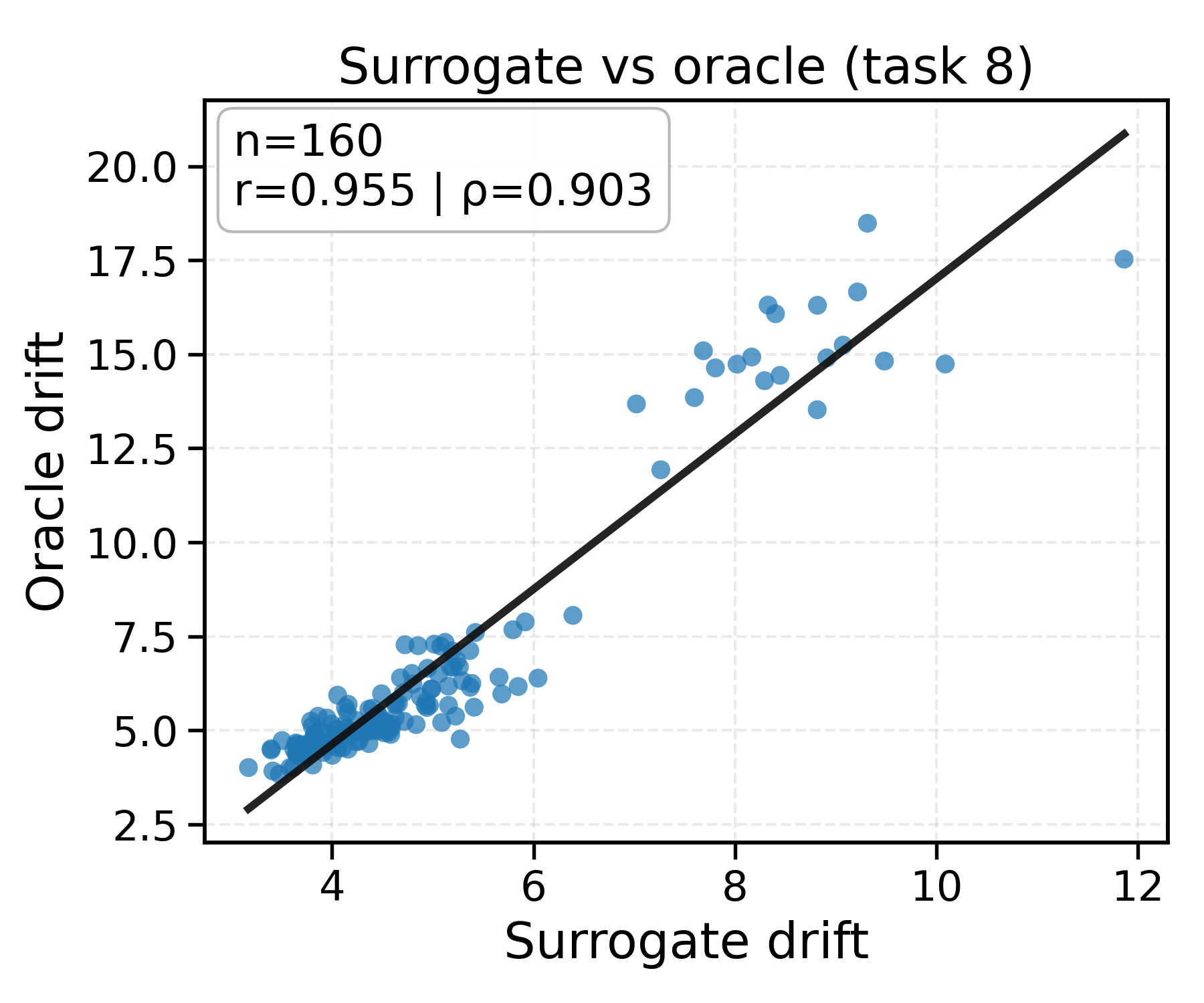}\hfill
    \includegraphics[width=0.32\textwidth]{figs/figs_sec3_tiny_v3/fig3_2_scatter_sur_oracle_task9.png}

    \caption[Surrogate drift versus oracle drift across incremental steps.]{\textbf{Surrogate drift vs.\ oracle drift across incremental steps (TinyImageNet, $T{=}10$).}
    Each panel plots per-class surrogate drift against the corresponding oracle drift for previously seen classes after learning task $t$.
    The number of points $n$ equals the number of old classes at that step, and each plot reports Pearson $r$ and Spearman $\rho$.
    The task-9 panel reproduces the main-paper snapshot in Fig.~\ref{fig:scatter_sur_oracle_task9}; tasks 1--8 are provided here for completeness and to visualize how the surrogate--oracle agreement evolves over the stream, complementing Fig.~\ref{fig:spearman_sur_oracle_over_steps}.}
    \label{fig:app_sur_oracle_all}
\end{figure*}

\section{Surrogate--oracle agreement over time}
\label{sec:Surrogate_oracle}

In the main paper, Fig.~\ref{fig:scatter_sur_oracle_task9} visualizes the surrogate--oracle relationship at the last step, and Fig.~\ref{fig:spearman_sur_oracle_over_steps} summarizes the Spearman correlation across steps.
For completeness, Fig.~\ref{fig:app_sur_oracle_all} reports the underlying per-step scatter plots for tasks 1--9 on the same TinyImageNet $T{=}10$ stream.
Each point corresponds to one previously learned class; hence, $n$ increases from 20 to 180 as the stream progresses.
The first step is comparatively noisy, but from task 2 onward the surrogate drift becomes strongly predictive of oracle drift, matching the trend highlighted in Fig.~\ref{fig:spearman_sur_oracle_over_steps}.
This supports using surrogate drift as a reliable drift signal for class-aware weighting without requiring access to oracle drift during training.

\begin{figure*}[t]
    \centering
    \includegraphics[width=0.32\textwidth]{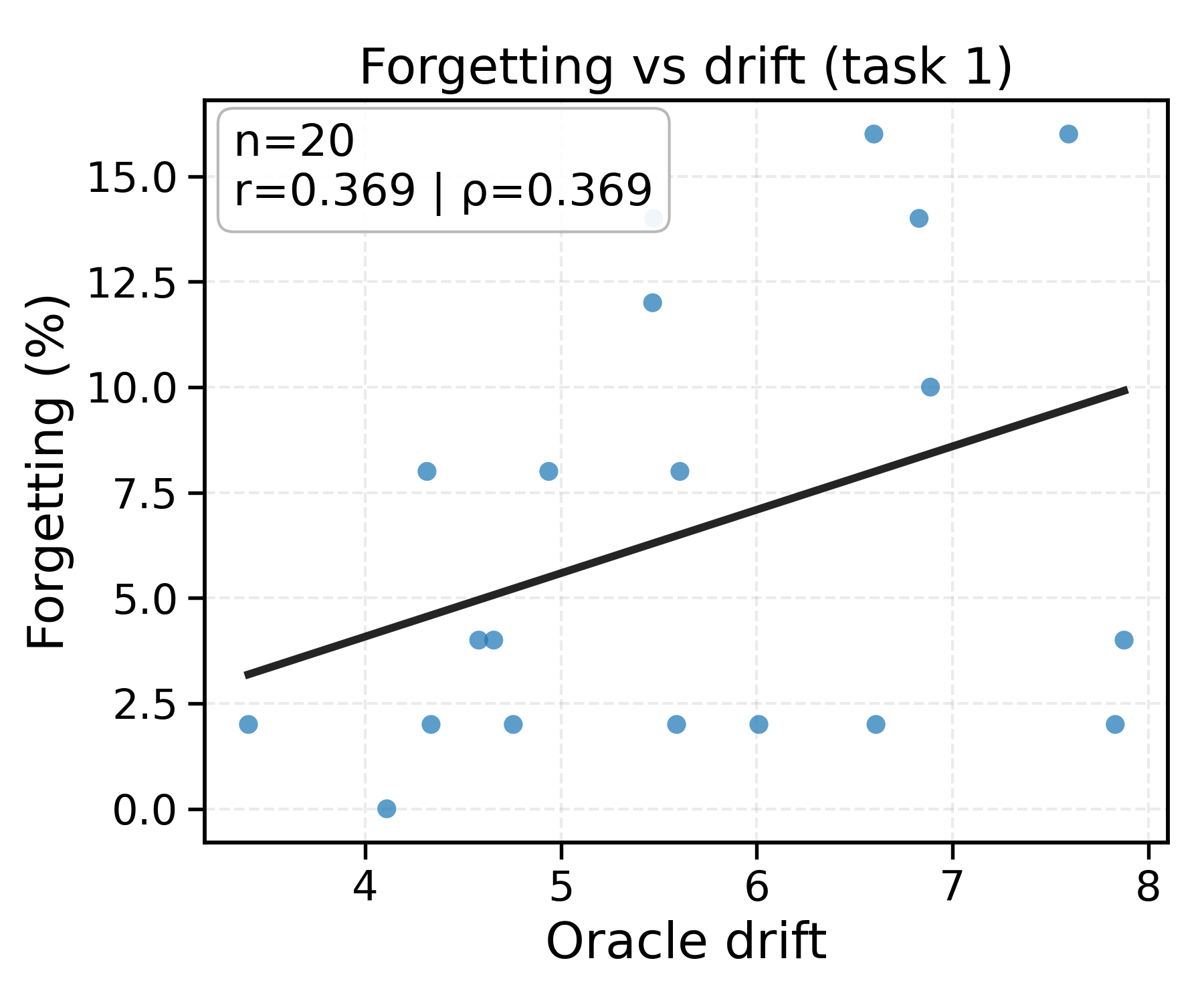}\hfill
    \includegraphics[width=0.32\textwidth]{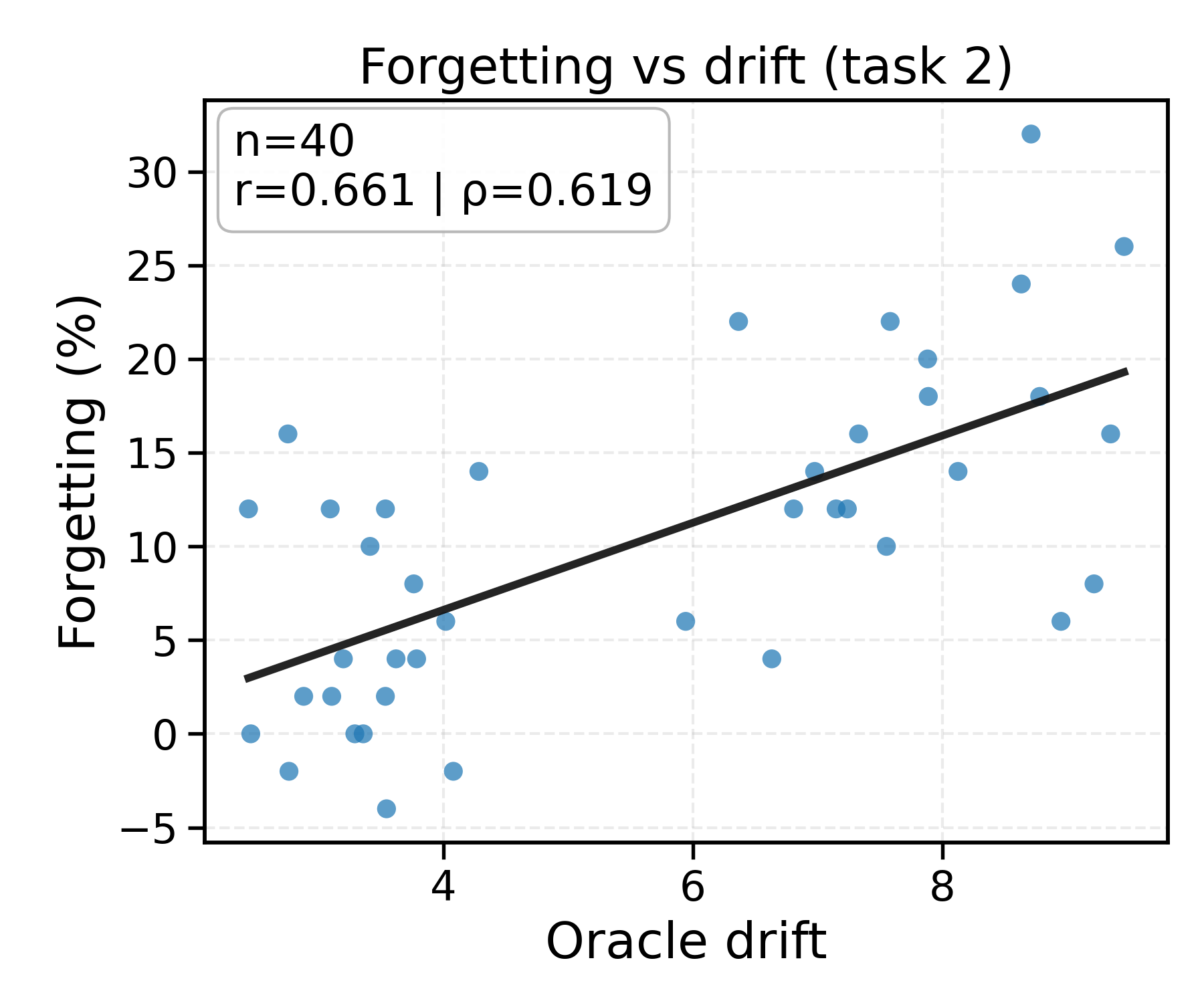}\hfill
    \includegraphics[width=0.32\textwidth]{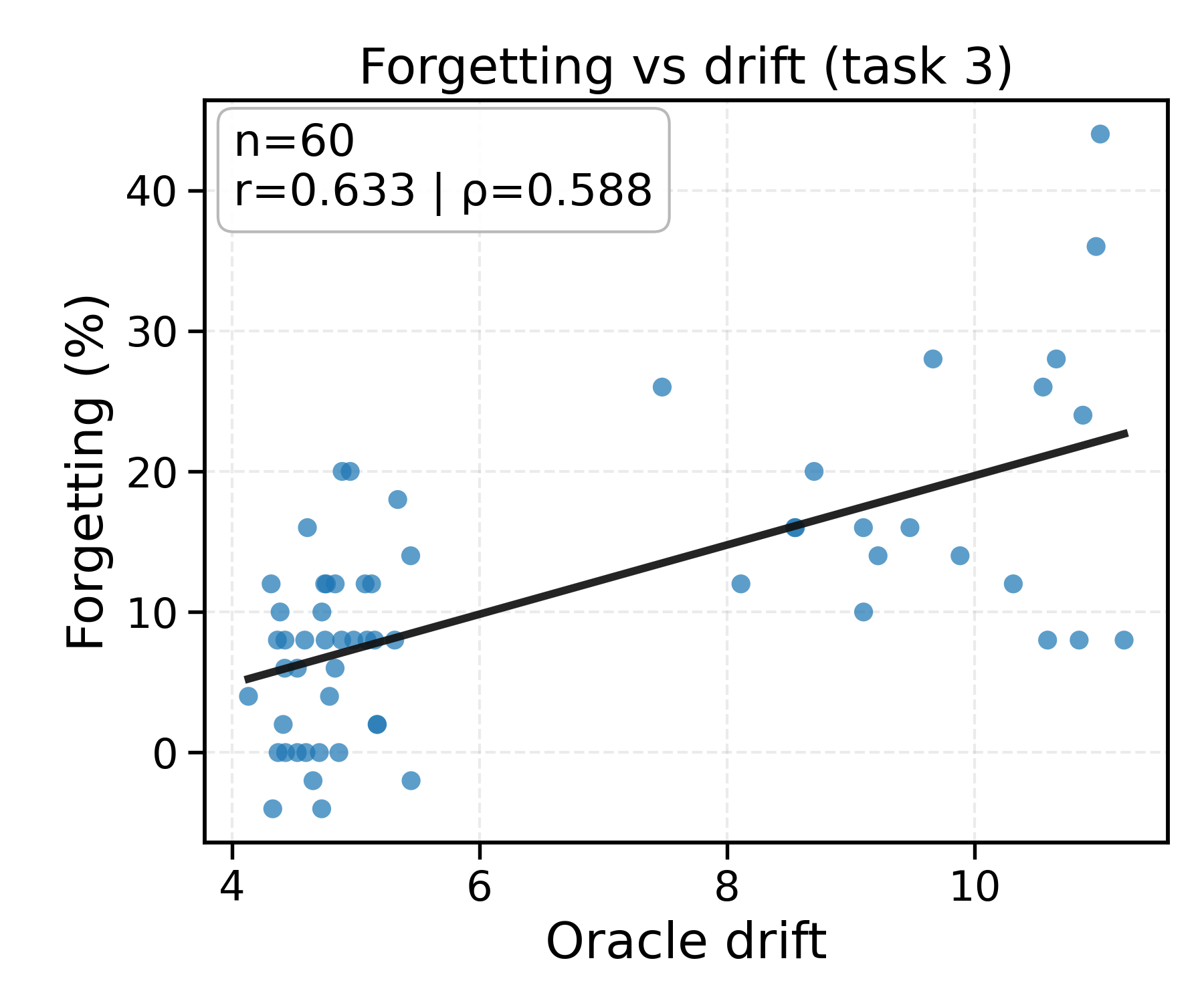}\\[-0.6ex]
    \includegraphics[width=0.32\textwidth]{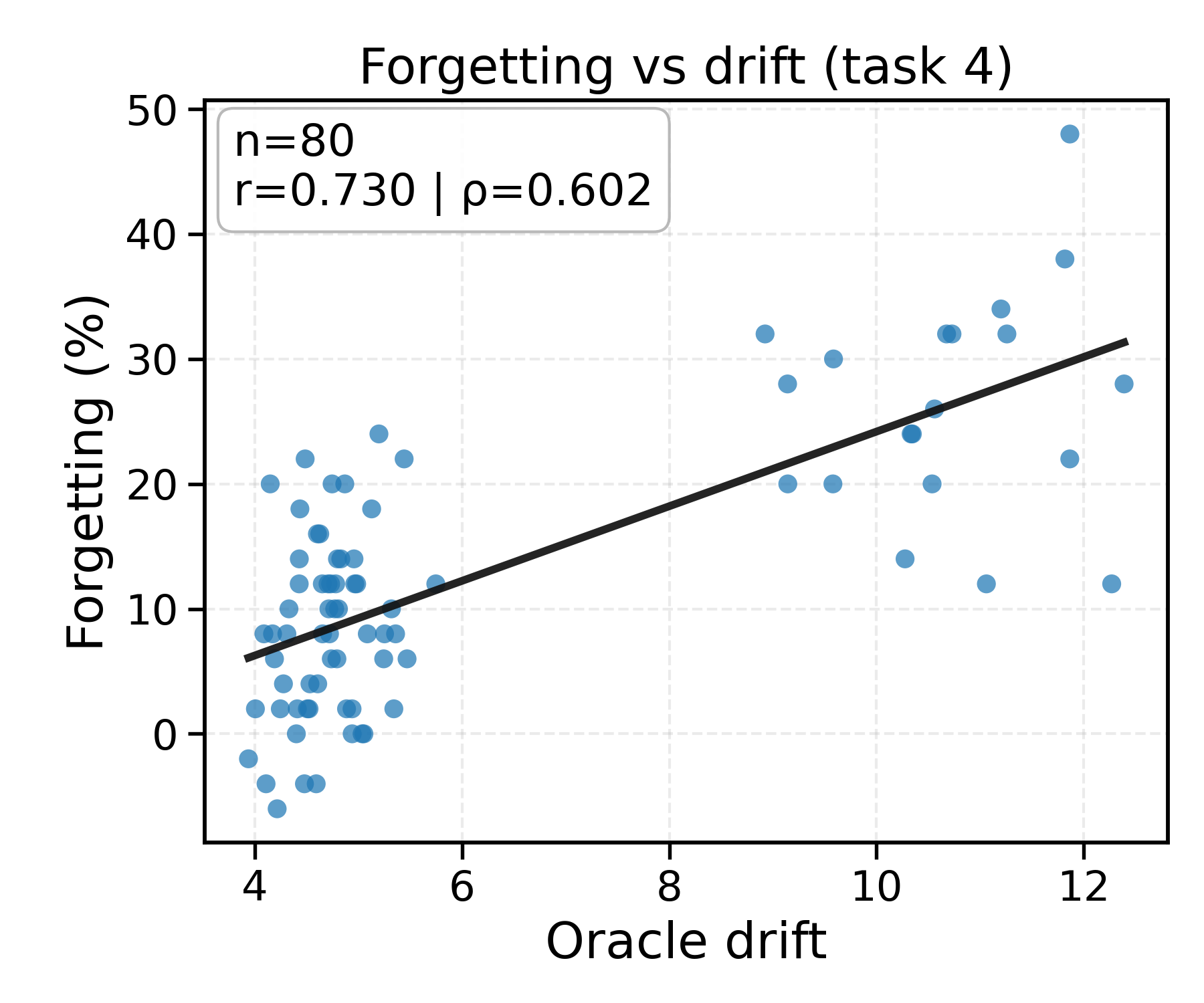}\hfill
    \includegraphics[width=0.32\textwidth]{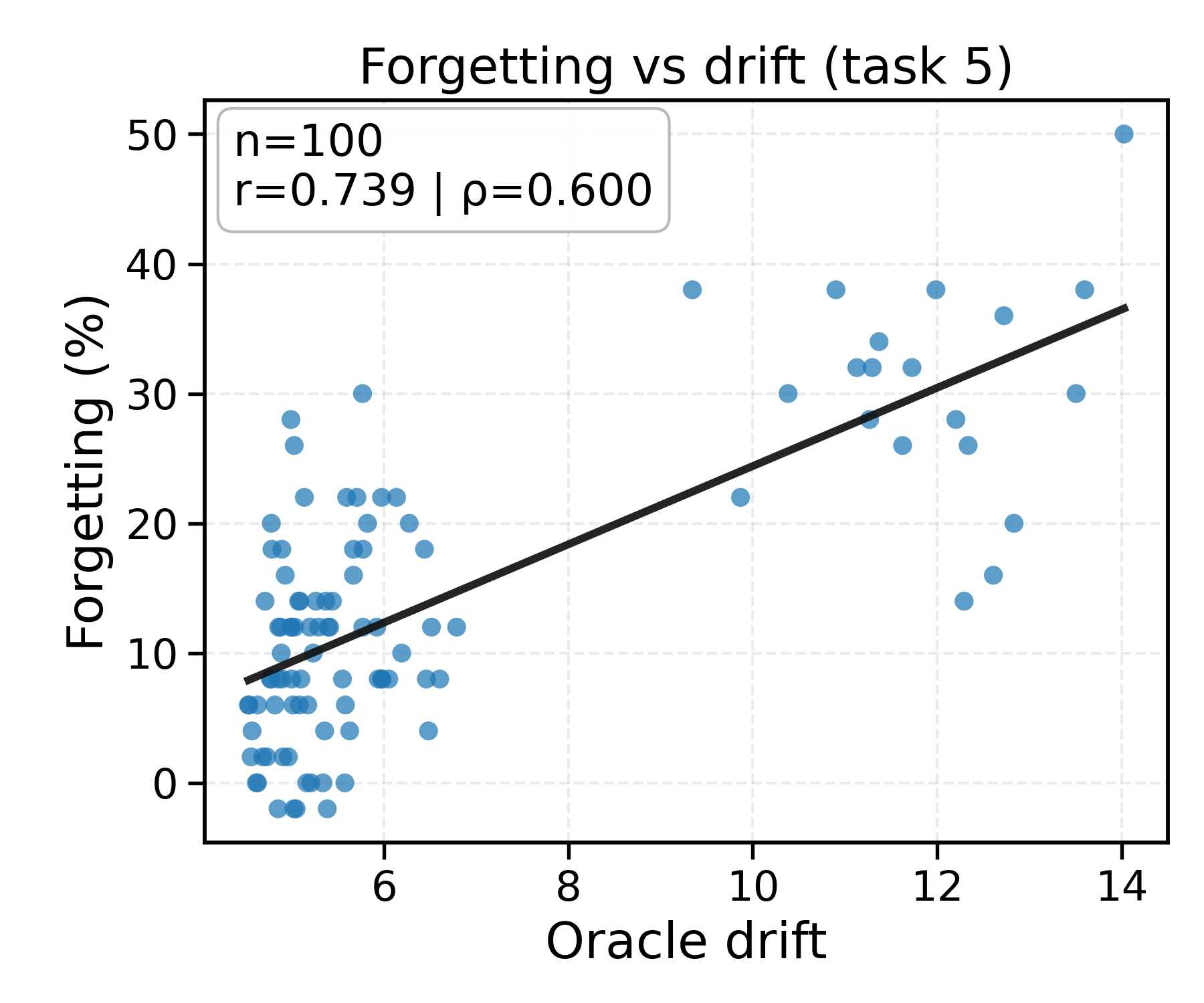}\hfill
    \includegraphics[width=0.32\textwidth]{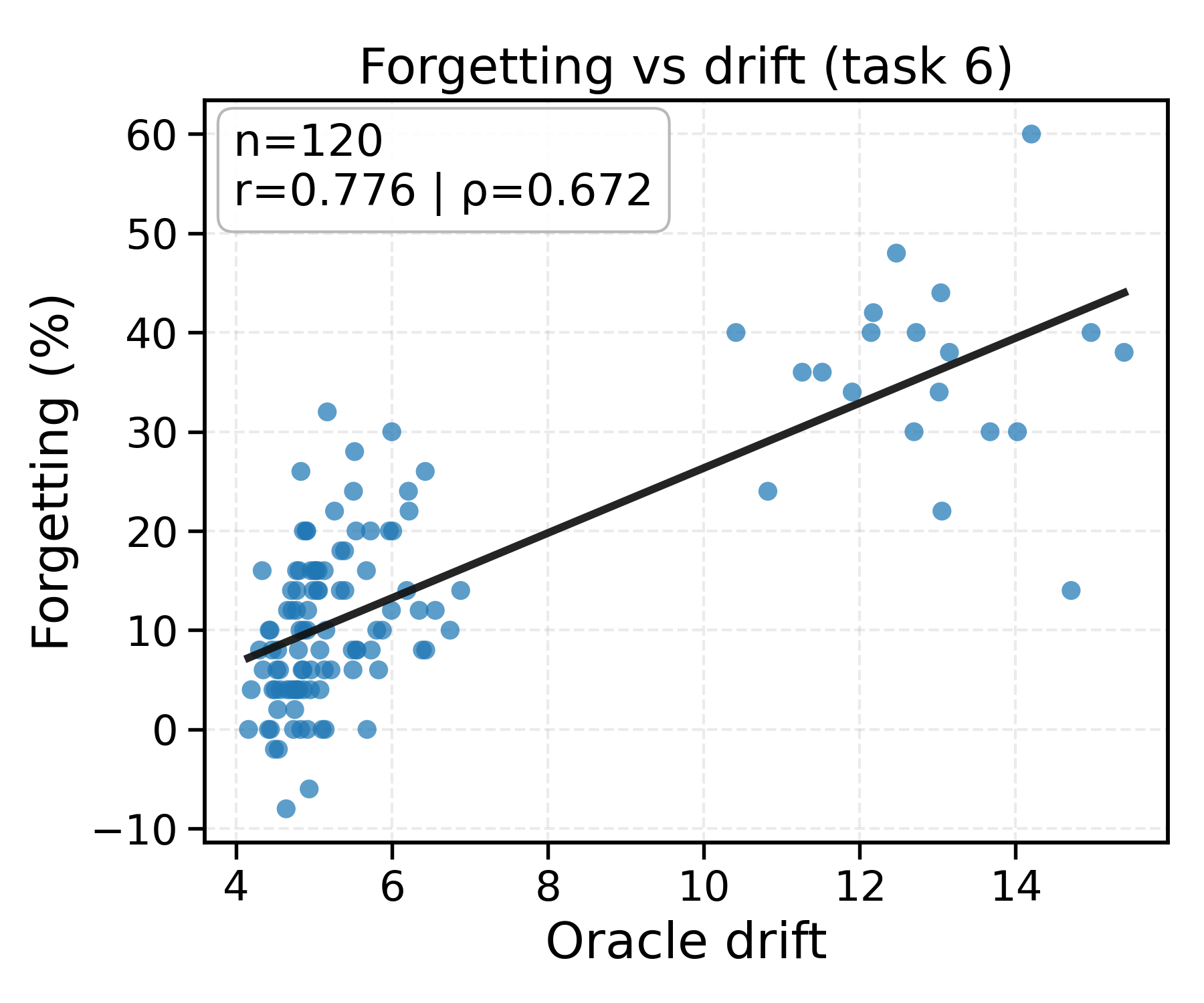}\\[-0.6ex]
    \includegraphics[width=0.32\textwidth]{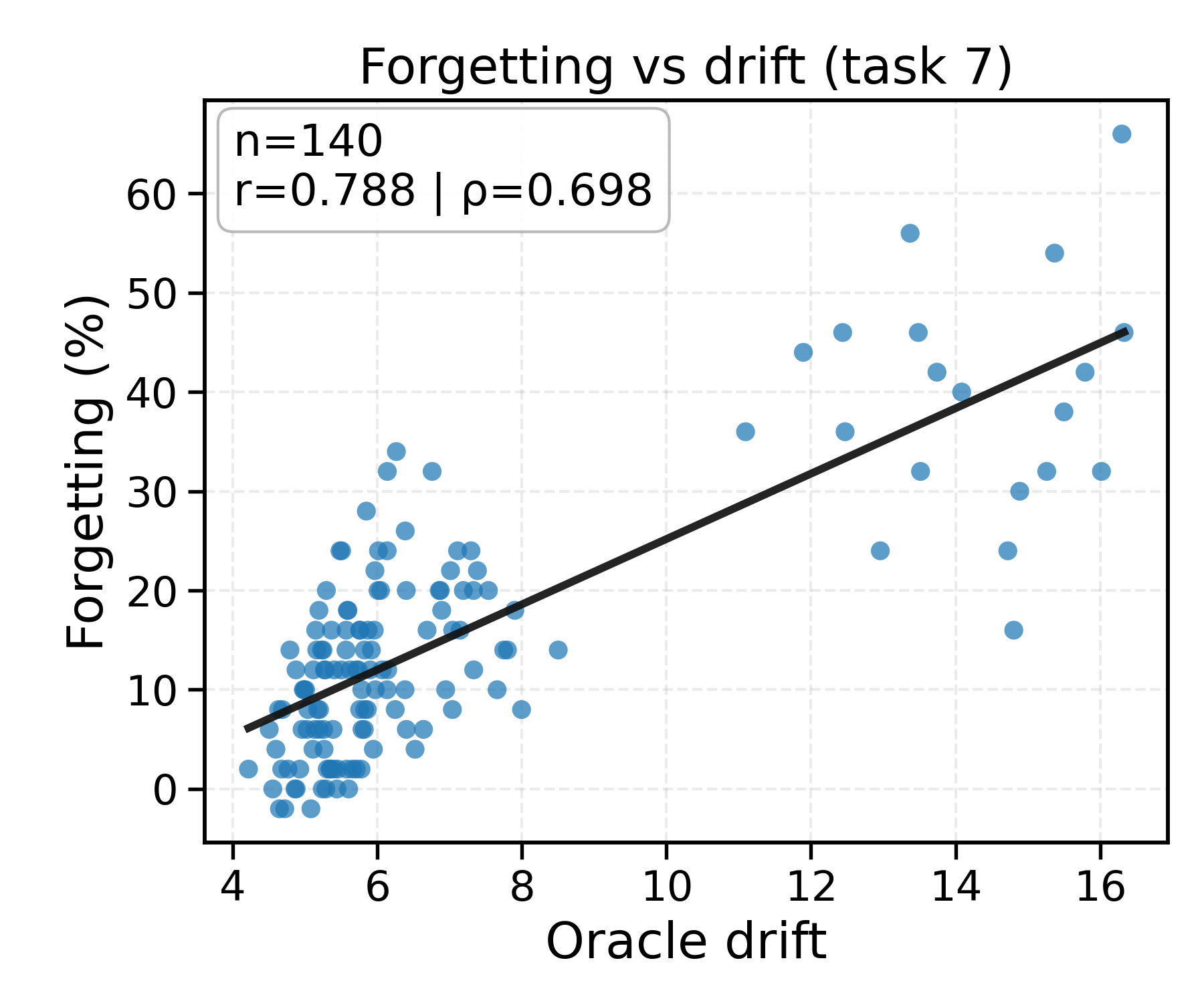}\hfill
    \includegraphics[width=0.32\textwidth]{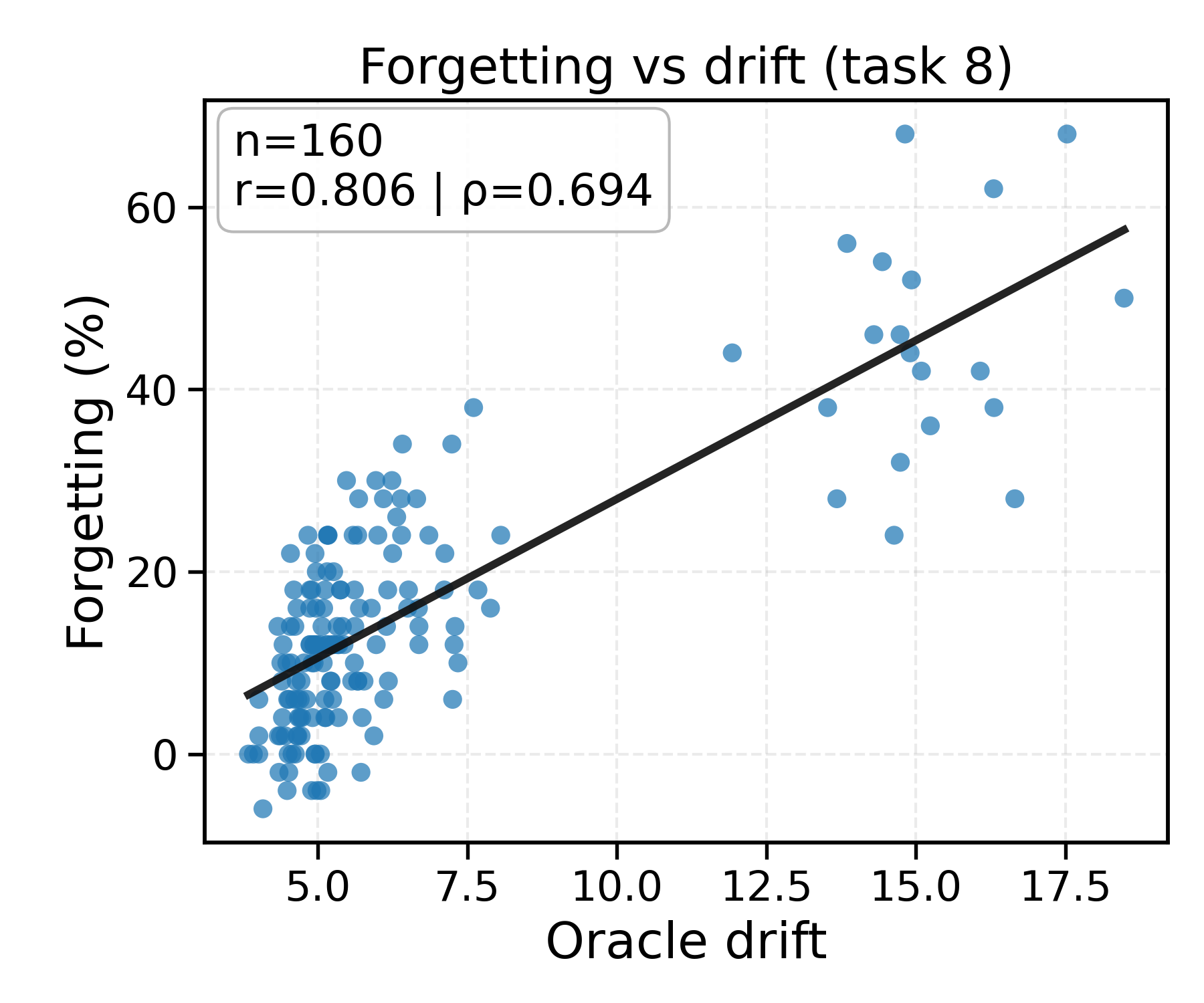}\hfill
    \includegraphics[width=0.32\textwidth]{figs/figs_sec3_tiny_v3/fig3_5_scatter_forgetting_vs_drift_task9.png}

    \caption[Forgetting versus oracle drift across incremental steps.]{\textbf{Forgetting vs.\ oracle drift across incremental steps (TinyImageNet 10-task stream).}
    Each panel shows the relationship between per-class oracle drift (x-axis) and per-class forgetting (y-axis) after learning task $t$.
    The number of points $n$ equals the number of previously seen classes at that step; each panel reports Pearson $r$ and Spearman $\rho$.
    The task-9 panel reproduces the main-paper snapshot in Fig.~\ref{fig:scatter_forgetting_drift_task9}, while tasks 1--8 visualize how the drift--forgetting association evolves over time, complementing Fig.~\ref{fig:spearman_forgetting_drift_over_steps}.}
    \label{fig:app_forget_vs_drift_all}
\end{figure*}

\section{Oracle drift is associated with class-wise forgetting}
\label{sec:Oracle_drift}

The main paper reports a last-step snapshot in Fig.~\ref{fig:scatter_forgetting_drift_task9} and a step-wise summary of rank correlation in Fig.~\ref{fig:spearman_forgetting_drift_over_steps}.
For completeness, Fig.~\ref{fig:app_forget_vs_drift_all} provides the per-step scatter plots underlying Fig.~\ref{fig:spearman_forgetting_drift_over_steps}.
Across steps, classes with larger oracle drift tend to experience larger forgetting, yielding consistently positive correlations.
This association is already visible early in the stream and becomes stronger as more tasks accumulate.
These associations motivate drift-aware weighting but do not establish that displacement causes forgetting.

\section{Regime dependence on CUB-200 under pretrained fine-tuning}
\label{sec:cub_limit}

CUB-200 uses an ImageNet-pretrained ResNet-18 with a 64-dimensional prototype
space and a lower backbone learning rate than the from-scratch benchmarks.
As shown in Table~\ref{tab:main_results2}, ODP is competitive under the
10-task protocol but trails the strongest baselines under the 20-task protocol.
We examine whether this difference coincides with a loss of surrogate--oracle
agreement or a difference in the association between drift and forgetting.
All oracle measurements use held-out old-class data for analysis only.

\paragraph{Contribution of drift weighting.}
The matched uniform-KD control in Table~\ref{tab:uniform_kd}
retains ODP's projection and distillation pipeline and replaces its
class-dependent coefficients by one.
Under the 20-task pretrained protocol, DWD improves
$A_{\mathrm{last}}/A_{\mathrm{inc}}$ by $1.03/0.34$ percentage points
in the additional single-seed comparison.
Thus, weighting benefits this pipeline even though the full method still
trails AdaGauss and EFC in Table~\ref{tab:main_results2}.

\paragraph{Surrogate ranking under the 20-task protocol.}
Table~\ref{tab:cub20_surrogate} complements the 10-task correlations in
Table~\ref{tab:cross_dataset_spearman}.
The initial task is indexed by zero; the reported stages are tasks 2--19.
Surrogate--oracle Spearman correlation remains positive throughout these
stages, with a mean of $0.679$ and a final value of $0.72$.
The mean is $0.626$ over tasks 2--9 and $0.721$ over tasks 10--19.
Thus, the lower recognition accuracy does not coincide with a collapse of
the measured drift ranking. These correlations assess class ordering rather
than exact reconstruction of old-class feature means.

\begin{table}[t]
\centering
\caption{Surrogate--oracle Spearman correlation on CUB-200 under the
20-task pretrained protocol.}
\label{tab:cub20_surrogate}
\begin{adjustbox}{max width=\linewidth}
\begin{tabular}{lrrrrrrrrr}
\toprule
Task & 2 & 3 & 4 & 5 & 6 & 7 & 8 & 9 & 10 \\
\midrule
$\rho$ & 0.54 & 0.50 & 0.58 & 0.61 & 0.65 & 0.70 & 0.72 & 0.71 & 0.77 \\
\midrule
Task & 11 & 12 & 13 & 14 & 15 & 16 & 17 & 18 & 19 \\
\midrule
$\rho$ & 0.75 & 0.73 & 0.70 & 0.74 & 0.77 & 0.69 & 0.66 & 0.68 & 0.72 \\
\bottomrule
\end{tabular}
\end{adjustbox}
\end{table}

\paragraph{Cross-regime association with forgetting.}
Table~\ref{tab:drift_regime_diagnostics} compares the pretrained CUB-200
protocol with the from-scratch CIFAR-100 and TinyImageNet protocols.
The table reports the Spearman correlation between final cumulative
displacement and forgetting, using the initial-prototype reference defined
in Eq.~\eqref{eq:cumulative_drift_diagnostic}.
This association is positive on all three datasets but weaker on CUB-200.

\begin{table}[t]
\centering
\caption[Cumulative drift--forgetting association.]{Cumulative
drift--forgetting association across representation regimes. The Spearman
coefficient is computed at the final task and measures association with
forgetting, rather than surrogate--oracle ranking agreement.}
\label{tab:drift_regime_diagnostics}
\begin{adjustbox}{max width=\linewidth}
\begin{tabular}{llc}
\toprule
Dataset & Protocol & \makecell{Final cumulative\\drift--forgetting $\rho$} \\
\midrule
CIFAR-100 & From scratch & 0.580 \\
TinyImageNet & From scratch & 0.727 \\
CUB-200 & Pretrained & 0.462 \\
\bottomrule
\end{tabular}
\end{adjustbox}
\end{table}

Taken together, the positive surrogate--oracle correlations and weaker
drift--forgetting association distinguish ranking quality from the relevance
of displacement to forgetting. Table~\ref{tab:uniform_kd} establishes
a positive incremental accuracy gain from weighting in the evaluated run;
these diagnostics do not establish the complete cause of the remaining
full-method gap or directly measure the dispersion of DWD weights.

Endpoint reconstruction is also approximate:
Table~\ref{tab:endpoint_error} reports a task-averaged normalized one-step
endpoint error of $0.696$ on CUB-200.
That diagnostic starts from oracle means under the previous encoder and
isolates current mapping error from accumulated cache transport error.
It complements the ranking analysis without equating informative class
ordering with exact recovery of old-class means.

Class-mean displacement omits covariance changes and local decision-boundary
movement. Distribution- and margin-based signals are therefore possible
extensions, rather than experimentally established explanations of the gap.
The sigmoid, linear, and softmax comparisons in
Table~\ref{tab:weight_mapping} use CIFAR-100 and TinyImageNet with ten tasks;
they do not establish an optimal mapping for pretrained CUB-200.
Calibrating the mapping in this regime remains an additional empirical question.

\section{ImageNet-1K experiment}
\label{sec:1k_limit}

The main experiments focus on CIFAR-100, TinyImageNet, ImageNet-100, and CUB-200, which together cover small-scale, medium-scale, higher-resolution, and fine-grained settings.
Extending the same cold-start protocol to full ImageNet-1K is substantially more expensive because it increases both the number of classes and the total number of incremental optimization steps.
A fully controlled ImageNet-1K benchmark would also require carefully matched hyper-parameters for all baselines, which are not consistently available in public implementations.

As a supplementary check, we ran a single-seed ImageNet-1K experiment using each method's closest public TinyImageNet/ImageNet-100 configuration.
Because this setup is not a fully tuned or multi-seed benchmark, we do not include it in the main comparison.
The result is reported only as an indicative large-scale sanity check in Table~\ref{tab:imagenet1k_single_seed}.

\begin{table}[t]
\centering
\caption{\textbf{ImageNet-1K single-seed sanity check} under a 10-task cold-start stream.
These results use each method's closest public configuration and should be interpreted as a supplementary check rather than a fully controlled benchmark.}
\label{tab:imagenet1k_single_seed}
\setlength{\tabcolsep}{7pt}
\renewcommand{\arraystretch}{1.05}
\begin{tabular}{lcc}
\toprule
\textbf{Method} & $A_{\text{last}}$ & $A_{\text{inc}}$ \\
\midrule
ADC      & 31.34 & 50.95 \\
LDC      & 35.15 & 53.88 \\
DPCR     & 35.49 & 54.22 \\
AdaGauss & 35.11 & 54.08 \\
ODP      & \textbf{36.16} & \textbf{54.62} \\
\bottomrule
\end{tabular}
\end{table}

\section{Scope of ViT experiments under the current protocol}
\label{sec:vit_scope}

Our main benchmark uses ResNet-18 trained from scratch, following the directly comparable exemplar-free CIL baselines.
Under the tested recipe, ViT-tiny obtains lower accuracy than ResNet-18. Without training-loss diagnostics and matched backbone-specific tuning, this comparison does not establish underfitting or a general limitation of ViTs.

\begin{table}[t]
\centering
\caption{\textbf{Backbone sanity check} on CIFAR-100 under the from-scratch protocol.}
\label{tab:vit_sanity}
\setlength{\tabcolsep}{7pt}
\renewcommand{\arraystretch}{1.05}
\begin{tabular}{lcc}
\toprule
\textbf{Model} & $A_{\text{last}}$ & $A_{\text{inc}}$ \\
\midrule
ODP (ResNet-18) & \textbf{51.7} & \textbf{64.4} \\
ODP (ViT-tiny)  & 26.4 & 37.6 \\
\bottomrule
\end{tabular}
\end{table}

A completely frozen effective representation has no encoder-induced drift, whereas trainable adapters or low-rank updates can change features even when the pretrained backbone weights are frozen.
Drift compensation in pretrained adapter tuning~\citep{tan2024ssiat,zhao2026rsait} therefore provides a relevant setting for extending ODP.
Replacing an existing compensation step would evaluate prototype transport; testing DWD would additionally require integrating an old-class distillation objective with the host's feature-update path and applying drift-derived class weights.
The pretrained ResNet-18 experiments on CUB-200 and the from-scratch ViT-tiny check above do not evaluate such an integration, so effectiveness under pretrained transformer adapter or LoRA tuning remains untested.

\section{Limitations and Future Work}
\label{sec:im_future}

\noindent \textbf{Limitations.} ODP relies on the assumption that prototype displacement induced by the learned projection is a meaningful surrogate for old-class representation drift. Although our mechanistic analysis shows strong agreement between surrogate and oracle drift, this relationship may weaken when the old and current feature spaces undergo highly nonlinear or class-dependent transformations that cannot be captured by the chosen projector. ODP improves over AdaGauss and DPCR on the reported from-scratch benchmarks, but does not lead all metrics or protocols; it trails EFC and AdaGauss on CUB-200 at $T{=}20$ and FeCAM/EFC under warm start. This suggests that the optimal amount of drift-weighted preservation may depend on the backbone initialization, dataset granularity, and task construction.

\noindent \textbf{Future Work.} Next, we will study more expressive yet stable projection mechanisms for estimating drift under nonlinear representation evolution, including low-rank, mixture-based, or locally adaptive transport maps. Another promising direction is to extend drift-weighted preservation beyond class means by incorporating covariance drift, boundary uncertainty, or class-wise confusion structure into the distillation weights. Since ODP currently uses a fixed weighting schedule and global hyperparameters, future variants could adapt the sharpness and strength of DWD online based on validation-free stability--plasticity indicators. 

\section{Additional drift--accuracy analysis}
\label{sec:additional_drift_accuracy}

\begin{figure}[t]
  \centering
  \includegraphics[width=0.7\linewidth]{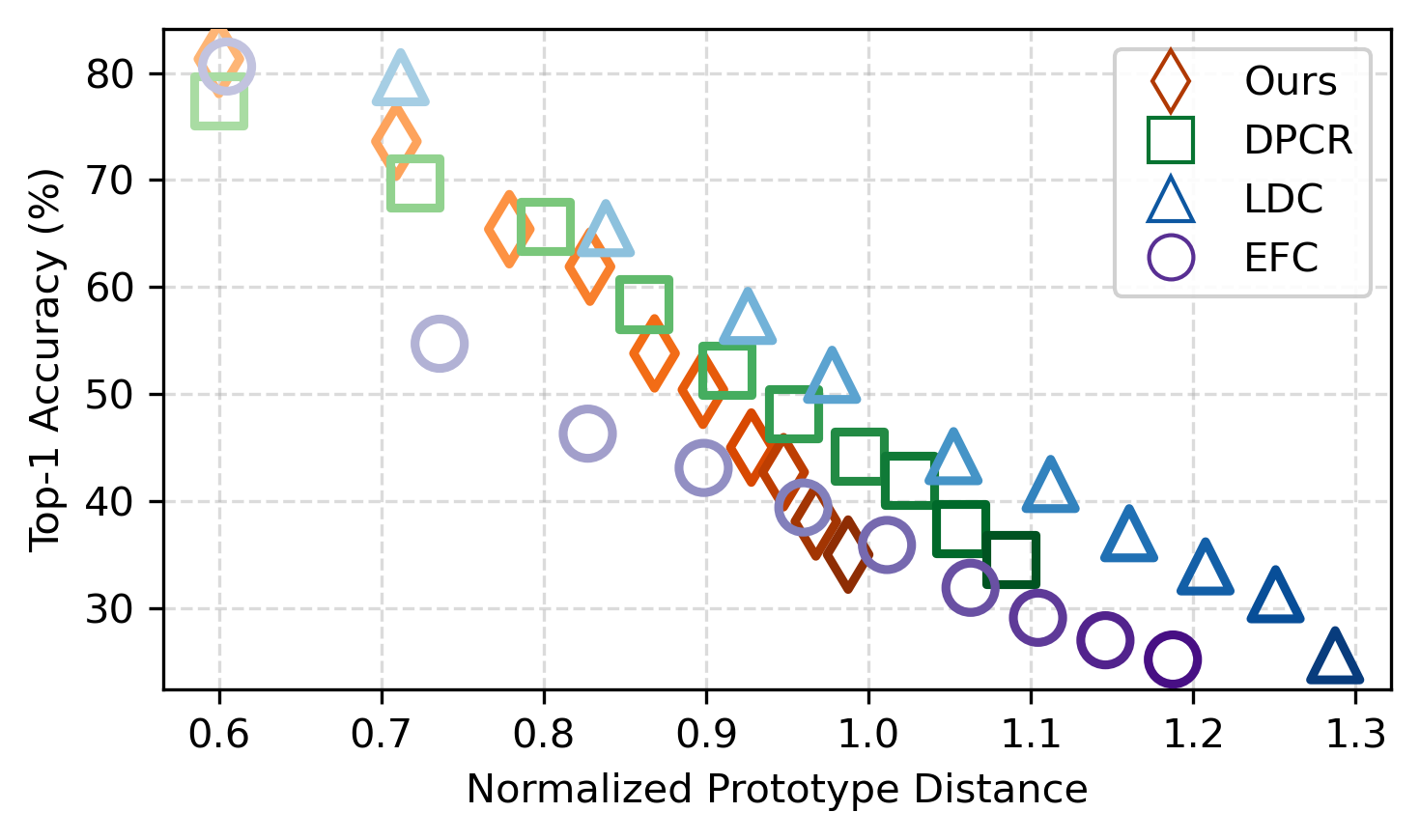}
  \caption{\textbf{Top-1 accuracy vs. normalized prototype distance} on TinyImageNet ($T{=}10$).
  Each marker denotes one incremental step, with transparency decreasing over time.}
  \label{fig:drift_acc_4methods}
\end{figure}

\noindent \textbf{Drift--Accuracy Relationship.}
To relate drift reduction to recognition performance, we further examine Top-1 accuracy versus a normalized prototype distance on TinyImageNet ($T{=}10$), computed on fixed task-0 data.
At each incremental step, we compute the mean normalized Euclidean distance between the current class means under $f_t$ and the initial task-0 prototypes, and evaluate Top-1 accuracy on the same class set.
As shown in Fig.~\ref{fig:drift_acc_4methods}, larger prototype distance is consistently associated with lower accuracy.
The displayed ODP trajectory ends at smaller distance and higher accuracy than the compared methods. This descriptive comparison is consistent with a drift-related explanation but does not isolate a causal effect.

\clearpage
\section{Warm-start evaluation}
\label{sec:warm_start}

The main experiments use a cold-start stream with equally sized tasks.
We additionally evaluate a warm-start protocol in which the initial task contains
50\% of the classes and the remaining classes are introduced in ten equal
increments. This gives eleven stages in total: $50+10\times5$ classes for
CIFAR-100 and $100+10\times10$ classes for TinyImageNet. It is therefore distinct
from the ten-task, equally partitioned protocol in Table~\ref{tab:main_results}.
All methods use their released configurations without warm-start-specific
retuning. In addition to the external baselines, we evaluate the ODP pipeline
with uniform old-class KD to isolate the contribution of drift weighting within
this setting.

\begin{table}[htbp]
  \centering
  \caption[Warm-start evaluation.]{\textbf{Warm-start evaluation} with half of
  the classes in the initial task followed by ten increments. Values are
  accuracies in percent. ODP with uniform KD retains the same projection
  pipeline and removes class-wise drift weighting. Point estimates are shown; the table does not establish statistical
  significance.}
  \label{tab:warm_start}
  \setlength{\tabcolsep}{5pt}
  \renewcommand{\arraystretch}{1.08}
  \begin{adjustbox}{max width=\linewidth}
  \begin{tabular}{lcccc}
    \toprule
    & \multicolumn{2}{c}{\textbf{CIFAR-100}}
    & \multicolumn{2}{c}{\textbf{TinyImageNet}} \\
    \cmidrule(lr){2-3}\cmidrule(lr){4-5}
    \textbf{Method} & $A_{\mathrm{last}}$ & $A_{\mathrm{inc}}$
    & $A_{\mathrm{last}}$ & $A_{\mathrm{inc}}$ \\
    \midrule
    FeCAM & \textbf{62.1} & \textbf{68.9} & \textbf{50.8} & \textbf{57.7} \\
    EFC & 60.9 & 68.2 & 50.4 & 57.5 \\
    ADC & 41.9 & 54.7 & 25.3 & 34.6 \\
    LDC & 43.8 & 55.3 & 26.1 & 35.4 \\
    AdaGauss & 55.1 & 62.0 & 45.8 & 54.1 \\
    DPCR & 45.5 & 57.0 & 24.6 & 33.5 \\
    \midrule
    ODP with uniform KD & 57.7 & 64.8 & 47.0 & 54.8 \\
    ODP & 58.6 & 65.9 & 47.5 & 55.2 \\
    \bottomrule
  \end{tabular}
  \end{adjustbox}
\end{table}

Table~\ref{tab:warm_start} shows that DWD improves over the otherwise identical
uniform-KD variant by $0.9/1.1$ percentage points in
$A_{\mathrm{last}}/A_{\mathrm{inc}}$ on CIFAR-100 and $0.5/0.4$ points on
TinyImageNet. These gains are smaller than the DWD-versus-non-DWD differences under the
cold-start protocol in Table~\ref{tab:abl_components}, although that component comparison does not by itself identify a matched uniform-KD control.
ODP outperforms ADC, LDC, AdaGauss, and DPCR on both metrics and datasets,
while FeCAM and EFC obtain higher accuracy in this regime.
Thus, the advantage of drift-aware allocation depends on initialization and
task construction. A broader initial representation is a plausible reason for
the reduced benefit, but this accuracy comparison alone does not measure
teacher stability or establish a causal relationship with drift magnitude.

\clearpage
\section{One-step projection endpoint error}
\label{sec:endpoint_error}

We evaluate how accurately the forward projector predicts old-class feature means after a single task update.
For an old class $c$, let $\mu_{c,\mathrm{ora}}^{t-1}$ and $\mu_{c,\mathrm{ora}}^t$ be oracle means estimated from held-out examples embedded by $f_{t-1}$ and $f_t$, respectively.
Both endpoints are computed strictly for analysis: these held-out examples and their statistics are not used to train the projector, construct DWD weights, or update the maintained prototypes.
For the projector $A_t$ learned during task $t$, define
\begin{align}
e_c(t)
&:= \left\|A_t\!\left(\mu_{c,\mathrm{ora}}^{t-1}\right)
             -\mu_{c,\mathrm{ora}}^t\right\|_2,
\label{eq:endpoint_error_raw}\\
\delta_c^{\mathrm{ora,orig}}(t)
&:= \left\|\mu_{c,\mathrm{ora}}^t-\mu_{c,\mathrm{ora}}^{t-1}\right\|_2,
\label{eq:endpoint_oracle_drift}\\
\delta_c^{\mathrm{sur,orig}}(t)
&:= \left\|A_t\!\left(\mu_{c,\mathrm{ora}}^{t-1}\right)
             -\mu_{c,\mathrm{ora}}^{t-1}\right\|_2.
\label{eq:endpoint_surrogate_drift}
\end{align}
The superscript $\mathrm{orig}$ distinguishes these oracle-origin quantities from the cache-origin diagnostics in Appendix~\ref{sec:drift_measure}. Here the surrogate is evaluated from the oracle origin specifically to diagnose the current map.
The normalized and symmetric errors are
\begin{equation}
r_c(t):=\frac{e_c(t)}{\delta_c^{\mathrm{ora,orig}}(t)+\varepsilon},
\qquad
s_c(t):=\frac{e_c(t)}{\delta_c^{\mathrm{sur,orig}}(t)+\delta_c^{\mathrm{ora,orig}}(t)+\varepsilon},
\label{eq:endpoint_error_normalizations}
\end{equation}
where $\varepsilon>0$ is a numerical stabilizer.
The symmetric denominator reduces sensitivity to near-zero oracle drift when the predicted displacement remains nonzero.
It does not imply exact endpoint reconstruction.

\begin{table}[t]
\centering
\caption[One-step projection endpoint error.]{\textbf{One-step projection endpoint error.}
The first two numeric columns report task-averaged normalized class statistics.
The last three columns summarize raw endpoint norms $e_c(t)$ across old classes at the final step: mean, median, and 90th percentile (P90).
All measurements use held-out old-class data for analysis only.}
\label{tab:endpoint_error}
\setlength{\tabcolsep}{6pt}
\renewcommand{\arraystretch}{1.05}
\begin{adjustbox}{max width=\linewidth}
\begin{tabular}{@{}lccrrr@{}}
\toprule
\multirow{2}{*}{Dataset} &
\multicolumn{2}{c}{Task-averaged normalized error} &
\multicolumn{3}{c}{Final-step raw $e_c(t)$} \\
\cmidrule(lr){2-3}\cmidrule(lr){4-6}
& $r_c(t)$ & $s_c(t)$ & Mean & Median & P90 \\
\midrule
CIFAR-100 & 0.470 & 0.230 & 0.827 & 0.786 & 1.006 \\
TinyImageNet & 0.600 & 0.291 & 1.008 & 0.989 & 1.183 \\
CUB-200 ($T{=}20$) & 0.696 & 0.340 & 2.561 & 2.420 & 3.398 \\
\bottomrule
\end{tabular}
\end{adjustbox}
\end{table}

Table~\ref{tab:endpoint_error} reports task-averaged normalized errors and final-step raw errors.
The nonzero errors confirm that the learned map is approximate.
Normalized errors permit comparison without equating absolute feature distances across protocols; their values depend on both endpoint error and the drift used for normalization.
The final-step raw norms document endpoint calibration within each protocol and should not be compared directly across datasets with different feature scales.

This diagnostic isolates one-step mapping error from accumulated transport error.
During ordinary incremental learning, cached prototypes may have undergone several previous transports.
Applying $A_t$ to such a maintained prototype also reflects historical approximation errors; that quantity is distinct from Eq.~\eqref{eq:endpoint_error_raw}, whose origin is recomputed under the previous encoder.

Theorem~1 is conditional on bounded projection error, rather than asserting that this error is universally small.
For the oracle-origin quantities above, the reverse triangle inequality likewise gives
$|\delta_c^{\mathrm{sur,orig}}(t)-\delta_c^{\mathrm{ora,orig}}(t)|\le e_c(t)$.
Endpoint calibration and rank agreement are complementary measurements: DWD needs an informative class ordering, which can coexist with imperfect reconstructed means.
The correlation analyses assess that ordering separately; the endpoint statistics alone do not establish it or guarantee performance in every representation regime.

\clearpage
\section{Comparison with BiCyc and GATF}
\label{sec:recent_methods}
Table~\ref{tab:recent_methods} compares ODP with
BiCyc~\citep{xu2026bicyc} and GATF~\citep{xu2026gatf} under the same training
recipe. BiCyc and GATF entries are the means reported in their main tables;
ODP entries are the means in
Tables~\ref{tab:main_results}--\ref{tab:main_results2}. These results compare
the complete methods. Table~\ref{tab:uniform_kd} separately isolates
the contribution of drift weighting within ODP.

\begin{table}[h]
\centering
\caption[Reported comparison with BiCyc and GATF.]{\textbf{Reported comparison with BiCyc and GATF.}
Entries are $A_{\text{last}}/A_{\text{inc}}$ (\%). CIFAR-100, TinyImageNet, and
ImageNet-100 use from-scratch streams; CUB-200 uses pretrained initialization.
All three methods use the same training recipe. Values are the reported
mean accuracies of the complete methods.}
\label{tab:recent_methods}
\setlength{\tabcolsep}{7pt}
\renewcommand{\arraystretch}{1.1}
\begin{tabular}{@{}lcccc@{}}
\toprule
Dataset & Tasks & BiCyc & GATF & ODP \\
\midrule
CIFAR-100 & 10 & 50.6 / 63.2 & 52.0 / 64.4 & 51.7 / 64.4 \\
CIFAR-100 & 20 & 41.5 / 56.5 & 43.0 / 56.6 & 42.3 / 56.8 \\
TinyImageNet & 10 & 35.4 / 49.1 & 37.2 / 50.6 & 38.0 / 50.8 \\
TinyImageNet & 20 & 30.2 / 44.2 & 31.5 / 45.1 & 32.5 / 45.0 \\
ImageNet-100 & 10 & 52.7 / 66.8 & 53.2 / 67.4 & 53.5 / 67.6 \\
ImageNet-100 & 20 & 43.8 / 58.2 & 44.7 / 59.1 & 44.9 / 59.4 \\
CUB-200 & 10 & 53.7 / 64.0 & 52.4 / 63.1 & 53.4 / 63.7 \\
CUB-200 & 20 & 43.7 / 55.9 & 43.7 / 55.8 & 43.1 / 55.4 \\
\bottomrule
\end{tabular}
\end{table}

\paragraph{Performance and attribution.}
ODP has higher reported means than BiCyc on both metrics in all six
from-scratch settings, while BiCyc remains stronger on pretrained CUB-200.
GATF has higher final accuracy on CIFAR-100; ODP has higher final accuracy on
TinyImageNet and ImageNet-100. At $T{=}20$ on TinyImageNet, GATF has slightly
higher incremental accuracy (45.1 versus 45.0). The CUB-200 comparison with
GATF depends on the task count. These results qualify the scope of the gains
over the baselines reproduced in the main benchmark.

\paragraph{Shared components and the additional preservation signal.}
ODP shares BiCyc's bidirectional alignment and cycle-consistency formulation
in Eqs.~\eqref{eq:l_proj_new}--\eqref{eq:l_cons_new}. GATF uses an analytic
geometric anchor and a topology-aware training objective to improve transport.
ODP uses the projector-induced displacement in Eq.~\eqref{eq:drift_new} to
construct class-dependent distillation weights during backbone training.
The matched Uniform control, the drift trajectories in
Fig.~\ref{fig:dwd_drift_timeseries}, and the random-permutation control in
Appendix~\ref{sec:permute_control} test this additional use of the projection
signal.


\begin{thebibliography}{37}
\providecommand{\natexlab}[1]{#1}
\providecommand{\url}[1]{\texttt{#1}}
\expandafter\ifx\csname urlstyle\endcsname\relax
  \providecommand{\doi}[1]{doi: #1}\else
  \providecommand{\doi}{doi: \begingroup \urlstyle{rm}\Url}\fi

\bibitem[Buzzega et~al.(2020)Buzzega, Boschini, Porrello, Abati, and
  Calderara]{buzzega2020dark}
Pietro Buzzega, Matteo Boschini, Angelo Porrello, Davide Abati, and Simone
  Calderara.
\newblock Dark experience for general continual learning: a strong, simple
  baseline.
\newblock In \emph{NeurIPS}, 2020.

\bibitem[Deng et~al.(2009)Deng, Dong, Socher, Li, Li, and
  Fei-Fei]{deng2009imagenet}
Jia Deng, Wei Dong, Richard Socher, Li-Jia Li, Kai Li, and Li~Fei-Fei.
\newblock {ImageNet}: A large-scale hierarchical image database.
\newblock In \emph{CVPR}, 2009.

\bibitem[Dhar et~al.(2019)Dhar, Singh, Peng, Wu, and Chellappa]{Dhar2019LwM}
Prithviraj Dhar, Rajat~Vikram Singh, Kuan-Chuan Peng, Ziyan Wu, and Rama
  Chellappa.
\newblock Learning without memorizing.
\newblock In \emph{CVPR}, 2019.

\bibitem[Ditzler et~al.(2015)Ditzler, Roveri, Alippi, and
  Polikar]{DitzlerRAP15}
Gregory Ditzler, Manuel Roveri, Cesare Alippi, and Robi Polikar.
\newblock Learning in nonstationary environments: A survey.
\newblock \emph{IEEE Computational Intelligence Magazine}, 10\penalty0
  (4):\penalty0 12--25, 2015.
\newblock \doi{10.1109/MCI.2015.2471196}.

\bibitem[Gama et~al.(2014)Gama, Zliobaite, Bifet, Pechenizkiy, and
  Bouchachia]{GamaZBPB14}
Joao Gama, Indre Zliobaite, Albert Bifet, Mykola Pechenizkiy, and Abdelhamid
  Bouchachia.
\newblock A survey on concept drift adaptation.
\newblock \emph{ACM Computing Surveys}, 46\penalty0 (4):\penalty0 44:1--44:37,
  2014.
\newblock \doi{10.1145/2523813}.

\bibitem[Gomez-Villa et~al.(2024)Gomez-Villa, Goswami, Wang, Bagdanov,
  Twardowski, and van~de Weijer]{GomezVillaGWBTW24}
Alex Gomez-Villa, Dipam Goswami, Kai Wang, Andrew~D. Bagdanov, Bartlomiej
  Twardowski, and Joost van~de Weijer.
\newblock Exemplar-free continual representation learning via learnable drift
  compensation.
\newblock In \emph{ECCV}, 2024.

\bibitem[Goswami et~al.(2023)Goswami, Liu, Twardowski, and van~de
  Weijer]{toldo2022fecam}
Dipam Goswami, Yuyang Liu, Bart{\l}omiej Twardowski, and Joost van~de Weijer.
\newblock {FeCAM}: Exploiting the heterogeneity of class distributions in
  exemplar-free continual learning.
\newblock In \emph{NeurIPS}, 2023.

\bibitem[Goswami et~al.(2024)Goswami, Soutif{-}Cormerais, Liu, Kamath,
  Twardowski, and van~de Weijer]{GoswamiSLKT024}
Dipam Goswami, Albin Soutif{-}Cormerais, Yuyang Liu, Sandesh Kamath, Bartlomiej
  Twardowski, and Joost van~de Weijer.
\newblock Resurrecting old classes with new data for exemplar\hyp free
  continual learning.
\newblock In \emph{CVPR}, 2024.

\bibitem[Hadsell et~al.(2020)Hadsell, Rao, Rusu, and
  Pascanu]{hadsell2020embracing}
Raia Hadsell, Dushyant Rao, Andrei~A. Rusu, and Razvan Pascanu.
\newblock Embracing change: Continual learning in deep neural networks.
\newblock \emph{Trends in Cognitive Sciences}, 2020.

\bibitem[He et~al.(2016)He, Zhang, Ren, and Sun]{he2016deep}
Kaiming He, Xiangyu Zhang, Shaoqing Ren, and Jian Sun.
\newblock Deep residual learning for image recognition.
\newblock In \emph{CVPR}, 2016.

\bibitem[He et~al.(2025)He, Fang, Xu, Cui, Li, Chen, Zeng, and
  Zhuang]{He_ICML2025_DPCR}
Run He, Di~Fang, Yicheng Xu, Yawen Cui, Ming Li, Cen Chen, Ziqian Zeng, and
  Huiping Zhuang.
\newblock Semantic shift estimation via dual-projection and classifier
  reconstruction for exemplar-free class-incremental learning.
\newblock In \emph{ICML}, 2025.

\bibitem[Hinton et~al.(2015)Hinton, Vinyals, and Dean]{hinton2015distilling}
Geoffrey Hinton, Oriol Vinyals, and Jeff Dean.
\newblock Distilling the knowledge in a neural network.
\newblock \emph{arXiv preprint arXiv:1503.02531}, 2015.

\bibitem[Kang et~al.(2022)Kang, Park, and Han]{kang2022class}
Minsoo Kang, Jaeyoo Park, and Bohyung Han.
\newblock Class-incremental learning by knowledge distillation with adaptive
  feature consolidation.
\newblock In \emph{Proceedings of the IEEE/CVF Conference on Computer Vision
  and Pattern Recognition}, pp.\  16071--16080, 2022.

\bibitem[Kim \& Han(2023)Kim and Han]{kim2023stap}
Dongwan Kim and Bohyung Han.
\newblock On the stability-plasticity dilemma of class-incremental learning.
\newblock In \emph{CVPR}, 2023.

\bibitem[Kirkpatrick et~al.(2017)Kirkpatrick, Pascanu, Rabinowitz, Veness,
  Desjardins, Rusu, Milan, Quan, Ramalho, Grabska-Barwinska, Hassabis, Clopath,
  Kumaran, and Hadsell]{kirkpatrick2017ewc}
James Kirkpatrick, Razvan Pascanu, Neil Rabinowitz, Joel Veness, Guillaume
  Desjardins, Andrei~A. Rusu, Kieran Milan, John Quan, Tiago Ramalho, Agnieszka
  Grabska-Barwinska, Demis Hassabis, Claudia Clopath, Dharshan Kumaran, and
  Raia Hadsell.
\newblock Overcoming catastrophic forgetting in neural networks.
\newblock \emph{Proceedings of the National Academy of Sciences}, 114\penalty0
  (13):\penalty0 3521--3526, 2017.

\bibitem[Krizhevsky(2009)]{krizhevsky2009learning}
Alex Krizhevsky.
\newblock Learning multiple layers of features from tiny images.
\newblock Technical report, University of Toronto, 2009.

\bibitem[Le \& Yang(2015)Le and Yang]{le2015tiny}
Ya~Le and Xuan Yang.
\newblock Tiny {ImageNet} visual recognition challenge.
\newblock Cs231n course project report, Stanford University, 2015.
\newblock URL
  \url{https://cs231n.stanford.edu/reports/2015/pdfs/yle_project.pdf}.

\bibitem[Li \& Hoiem(2016)Li and Hoiem]{LiH16}
Zhizhong Li and Derek Hoiem.
\newblock Learning without forgetting.
\newblock In \emph{ECCV}, 2016.

\bibitem[Lopez-Paz \& Ranzato(2017)Lopez-Paz and Ranzato]{lopez2017gradient}
David Lopez-Paz and Marc'Aurelio Ranzato.
\newblock Gradient episodic memory for continual learning.
\newblock \emph{NeurIPS}, 2017.

\bibitem[Magistri et~al.(2024)Magistri, Trinci, Soutif{-}Cormerais, van~de
  Weijer, and Bagdanov]{Magistri2024EFC}
Simone Magistri, Tomaso Trinci, Albin Soutif{-}Cormerais, Joost van~de Weijer,
  and Andrew~D. Bagdanov.
\newblock Elastic feature consolidation for cold start exemplar\hyp free
  incremental learning.
\newblock In \emph{ICLR}, 2024.
\newblock URL \url{https://openreview.net/forum?id=7D9X2cFnt1}.

\bibitem[Mai et~al.(2022)Mai, Li, Jeong, Quispe, Kim, and Sanner]{MAI202228}
Zheda Mai, Ruiwen Li, Jihwan Jeong, David Quispe, Hyunwoo Kim, and Scott
  Sanner.
\newblock Online continual learning in image classification: An empirical
  survey.
\newblock \emph{Neurocomputing}, 469:\penalty0 28--51, 2022.
\newblock ISSN 0925-2312.
\newblock \doi{https://doi.org/10.1016/j.neucom.2021.10.021}.
\newblock URL
  \url{https://www.sciencedirect.com/science/article/pii/S0925231221014995}.

\bibitem[Masana et~al.(2023)Masana, Liu, Twardowski, Menta, Bagdanov, and
  van~de Weijer]{masana2022class}
Marc Masana, Xialei Liu, Bart{\l}omiej Twardowski, Mikel Menta, Andrew~D.
  Bagdanov, and Joost van~de Weijer.
\newblock Class-incremental learning: Survey and performance evaluation on
  image classification.
\newblock \emph{IEEE Transactions on Pattern Analysis and Machine
  Intelligence}, 45\penalty0 (5):\penalty0 5513--5533, 2023.
\newblock \doi{10.1109/TPAMI.2022.3213473}.

\bibitem[Paszke et~al.(2019)Paszke, Gross, Massa, Lerer, Bradbury, Chanan,
  Killeen, Lin, Gimelshein, Antiga, Desmaison, Kopf, Yang, DeVito, Raison,
  Tejani, Chilamkurthy, Steiner, Fang, Bai, and Chintala]{NEURIPS2019_9015}
Adam Paszke, Sam Gross, Francisco Massa, Adam Lerer, James Bradbury, Gregory
  Chanan, Trevor Killeen, Zeming Lin, Natalia Gimelshein, Luca Antiga, Alban
  Desmaison, Andreas Kopf, Edward Yang, Zachary DeVito, Martin Raison, Alykhan
  Tejani, Sasank Chilamkurthy, Benoit Steiner, Lu~Fang, Junjie Bai, and Soumith
  Chintala.
\newblock Pytorch: An imperative style, high-performance deep learning library.
\newblock In \emph{NeurIPS}, 2019.

\bibitem[Petit et~al.(2023)Petit, Popescu, Schindler, Picard, and
  Delezoide]{petit2023fetril}
Gr\'egoire Petit, Adrian Popescu, Hugo Schindler, David Picard, and Bertrand
  Delezoide.
\newblock Fetril: Feature translation for exemplar-free class-incremental
  learning.
\newblock In \emph{WACV}, January 2023.

\bibitem[Prabhu et~al.(2020)Prabhu, Torr, and Dokania]{prabhu2020gdumb}
Ameya Prabhu, Philip H.~S. Torr, and Puneet~K. Dokania.
\newblock Gdumb: A simple approach that questions our progress in continual
  learning.
\newblock In \emph{ECCV}, 2020.

\bibitem[Rebuffi et~al.(2017)Rebuffi, Kolesnikov, Sperl, and
  Lampert]{RebuffiKSL17}
Sylvestre{-}Alvise Rebuffi, Alexander Kolesnikov, Georg Sperl, and Christoph~H.
  Lampert.
\newblock {iCaRL}: Incremental classifier and representation learning.
\newblock In \emph{CVPR}, pp.\  5533--5542, 2017.
\newblock \doi{10.1109/CVPR.2017.587}.

\bibitem[Rype{\'s}{\'c} et~al.(2024)Rype{\'s}{\'c}, Cygert, Trzci{\'n}ski, and
  Twardowski]{rypesc2024task}
Grzegorz Rype{\'s}{\'c}, Sebastian Cygert, Tomasz Trzci{\'n}ski, and
  Bart{\l}omiej Twardowski.
\newblock Task-recency bias strikes back: Adapting covariances in exemplar-free
  class incremental learning.
\newblock \emph{NeurIPS}, 2024.

\bibitem[Shi \& Ye(2024)Shi and Ye]{shi2024prospective}
Wuxuan Shi and Mang Ye.
\newblock Prospective representation learning for non-exemplar
  class-incremental learning.
\newblock \emph{Advances in Neural Information Processing Systems},
  37:\penalty0 995--1018, 2024.

\bibitem[Tan et~al.(2024)Tan, Zhou, Xiang, Wang, Wu, and Li]{tan2024ssiat}
Yuwen Tan, Qinhao Zhou, Xiang Xiang, Ke~Wang, Yuchuan Wu, and Yongbin Li.
\newblock Semantically-shifted incremental adapter-tuning is a continual
  {ViTransformer}.
\newblock In \emph{CVPR}, pp.\  23252--23262, 2024.

\bibitem[Wah et~al.(2011)Wah, Branson, Welinder, Perona, and
  Belongie]{wah2011caltech}
Catherine Wah, Steve Branson, Peter Welinder, Pietro Perona, and Serge
  Belongie.
\newblock The {Caltech-UCSD Birds-200-2011} dataset.
\newblock Technical report, California Institute of Technology, 2011.
\newblock URL \url{https://authors.library.caltech.edu/records/cvm3y-5hh21}.

\bibitem[Xu \& Krawczyk(2026{\natexlab{a}})Xu and Krawczyk]{xu2026bicyc}
Hongye Xu and Bartosz Krawczyk.
\newblock Two-way is better than one: Bidirectional alignment with cycle
  consistency for exemplar-free class-incremental learning.
\newblock In \emph{ICLR}, 2026{\natexlab{a}}.
\newblock URL \url{https://openreview.net/forum?id=7UfZAxKo5K}.

\bibitem[Xu \& Krawczyk(2026{\natexlab{b}})Xu and Krawczyk]{xu2026gatf}
Hongye Xu and Bartosz Krawczyk.
\newblock Geometry-anchored transport framework for exemplar-free
  class-incremental learning.
\newblock In \emph{ECCV}, 2026{\natexlab{b}}.

\bibitem[Yu et~al.(2020)Yu, Twardowski, Liu, Herranz, Wang, Cheng, Jui, and
  van~de Weijer]{0004TLHWCJ020}
Lu~Yu, Bartlomiej Twardowski, Xialei Liu, Luis Herranz, Kai Wang, Yongmei
  Cheng, Shangling Jui, and Joost van~de Weijer.
\newblock Semantic drift compensation for class-incremental learning.
\newblock In \emph{CVPR}, 2020.

\bibitem[Zhao et~al.(2026)Zhao, Huang, Li, An, Yang, Wang, Diao, and
  Xu]{zhao2026rsait}
Jiarui Zhao, Libo Huang, Xiangqi Li, Zhulin An, Chuanguang Yang, Yu~Wang, Boyu
  Diao, and Yongjun Xu.
\newblock Representation-steered incremental adapter-tuning for
  class-incremental learning with pre-trained models.
\newblock In \emph{CVPR}, pp.\  18010--18020, 2026.

\bibitem[Zhou et~al.(2023)Zhou, Wang, Ye, and Zhan]{zhou2023pycil}
Da-Wei Zhou, Fu-Yun Wang, Han-Jia Ye, and De-Chuan Zhan.
\newblock Pycil: a python toolbox for class-incremental learning.
\newblock \emph{SCIENCE CHINA Information Sciences}, 66\penalty0 (9):\penalty0
  197101, 2023.
\newblock \doi{https://doi.org/10.1007/s11432-022-3600-y}.

\bibitem[Zhu et~al.(2021)Zhu, Zhang, Wang, Yin, and Liu]{zhu2021pass}
Fei Zhu, Xu-Yao Zhang, Chuang Wang, Fei Yin, and Cheng-Lin Liu.
\newblock Prototype augmentation and self-supervision for incremental learning.
\newblock In \emph{CVPR}, 2021.

\bibitem[Zhu et~al.(2022)Zhu, Zhai, Cao, Luo, and Zha]{zhu2022self}
Kai Zhu, Wei Zhai, Yang Cao, Jiebo Luo, and Zheng-Jun Zha.
\newblock Self-sustaining representation expansion for non-exemplar
  class-incremental learning.
\newblock In \emph{Proceedings of the IEEE/CVF Conference on Computer Vision
  and Pattern Recognition}, pp.\  9296--9305, 2022.

\end{thebibliography}
\end{document}